\pdfoutput=1
\documentclass[lettersize,journal]{IEEEtran}
\usepackage[T1]{fontenc}
\usepackage[utf8]{inputenc}
\usepackage{amsmath,amsfonts,amssymb}
\usepackage{array}
\usepackage[caption=false,font=footnotesize,labelfont=rm,textfont=rm]{subfig}
\usepackage{textcomp}
\usepackage{stfloats}
\usepackage{url}
\usepackage{graphicx}
\usepackage{cite}
\usepackage{booktabs,multirow}
\usepackage[table]{xcolor}
\definecolor{headgray}{gray}{0.92}
\usepackage{hyperref}
\usepackage[all]{hypcap}

\newcommand{\ie}{\textit{i.e.}}
\newcommand{\eg}{\textit{e.g.}}
\newcommand{\answerprob}{\pi}
\newcommand{\promptbox}[1]{\par\smallskip\noindent\fbox{\parbox{\dimexpr\linewidth-2\fboxsep-2\fboxrule\relax}{\raggedright\footnotesize\ttfamily #1}}\par\smallskip}
\hypersetup{pdftitle={Understanding and Predicting Majority Voting Scaling Dynamics: A Probabilistic Perspective},pdfauthor={Yexiang Liu, Jie Cao, Zekun Li, Zhi Fang, Huaibo Huang, Ran He}}
\makeatletter
\@namedef{r@app:geometry-proofs}{{A}{1}{}{}{}}
\@namedef{r@app:shape-proofs}{{B}{1}{}{}{}}
\@namedef{r@app:dirip-foundations}{{C}{1}{}{}{}}
\@namedef{r@app:prompts}{{D}{1}{}{}{}}
\makeatother

\newtheorem{theorem}{Theorem}
\newtheorem{lemma}{Lemma}
\newtheorem{corollary}{Corollary}
\newtheorem{proposition}{Proposition}
\newtheorem{definition}{Definition}

\makeatletter
\let\IEEE@orig@begintheorem\@begintheorem
\let\IEEE@orig@opargbegintheorem\@opargbegintheorem
\def\@begintheorem#1#2{%
  \Hy@MakeCurrentHrefAuto{ieee@thm}%
  \IEEE@orig@begintheorem{\Hy@raisedlink{\hyper@anchorstart{\@currentHref}\hyper@anchorend}#1}{#2}%
}
\def\@opargbegintheorem#1#2#3{%
  \Hy@MakeCurrentHrefAuto{ieee@thm}%
  \IEEE@orig@opargbegintheorem{\Hy@raisedlink{\hyper@anchorstart{\@currentHref}\hyper@anchorend}#1}{#2}{#3}%
}
\makeatother

\newcommand{\config}{\mathbf{c}}
\newcommand{\model}{\mathbf{m}}
\newcommand{\prompt}{\mathbf{p}}
\newcommand{\parm}{\mathbf{s}}
\newcommand{\Model}{\mathcal{M}}
\newcommand{\Prompt}{\mathcal{P}}
\newcommand{\Parm}{\mathcal{S}}
\newcommand{\Config}{\mathcal{C}}
\newcommand{\functionone}{F}
\newcommand{\answer}{a}
\newcommand{\outputy}{y}
\newcommand{\outputys}{Y}
\newcommand{\numbersample}{N}
\newcommand{\dataset}{\mathfrak{D}}
\newcommand{\extractor}{\phi}
\newcommand{\bpi}{\boldsymbol{\pi}}
\newcommand{\bq}{\boldsymbol{q}}
\newcommand{\bz}{\mathbf{z}}
\newcommand{\bZ}{\mathbf{Z}}
\newcommand{\cnt}{\mathbf{n}}
\newcommand{\simplex}{\mathbb{S}_K}
\newcommand{\ind}{\mathbb{I}}
\newcommand{\E}{\mathbb{E}}

\newcommand{\Prob}{\Pr}
\DeclareMathOperator*{\argmax}{arg\,max}

\DeclareMathOperator{\Bin}{Bin}
\DeclareMathOperator{\Mult}{Multinomial}
\DeclareMathOperator{\Var}{Var}

\begin{document}

\bstctlcite{IEEEexample:BSTcontrol}

\title{Understanding and Predicting Majority Voting Scaling Dynamics: A Probabilistic Perspective}

\author{Yexiang~Liu,
        Jie~Cao,
        Zekun~Li,
        Zhi~Fang,
        Huaibo~Huang,
        and~Ran~He, \IEEEmembership{Fellow,~IEEE}%
\thanks{This work was supported by the National Natural Science Foundation of China (Grant No. 62576338, 62550062, and 62425606), Beijing Natural Science Foundation (Grant No. L252145 and L257008), Beijing Nova Program (Grant No. 202604841296), and New Generation Artificial Intelligence-National Science and Technology Major Project 2025ZD0123505.}
\thanks{Yexiang Liu, Jie Cao, Zhi Fang, Huaibo Huang, and Ran He are with the State Key Laboratory of Multimodal Artificial Intelligence Systems (MAIS), Institute of Automation, Chinese Academy of Sciences, Beijing 100190, China, and with the School of Artificial Intelligence, University of Chinese Academy of Sciences, Beijing 100049, China (e-mail: \mbox{liuyexiang2023@ia.ac.cn}; jie.cao@cripac.ia.ac.cn; fangzhi2023@ia.ac.cn; huaibo.huang@cripac.ia.ac.cn; ran.he@ia.ac.cn). }
\thanks{Zekun Li is with the Institute of Artificial Intelligence and the Key Laboratory of Ethnic Language Intelligent Analysis and Security Governance of MOE, Minzu University of China, Beijing 100081, China (e-mail: \mbox{lizekunlee@gmail.com).}}
\thanks{Corresponding author: Ran He.}
}

\markboth{}{}
\IEEEpubid{\phantom{0000--0000/00\$00.00~\copyright~2026 IEEE}}

\maketitle

\begin{abstract}
Test-time scaling has been widely used to improve reasoning in large language models (LLMs) and multimodal LLMs. Existing studies mostly focus on scaling paradigms, whereas the effect of scaling configurations remains underexplored. In this paper, we systematically investigate majority voting scaling across 20 models, 5 prompting strategies, and 6 sampling parameter settings on 9 text-only benchmarks and 4 multimodal tasks. Our experiments reveal two counterintuitive phenomena: (1) configurations favored at small sample budgets can become suboptimal at larger budgets, and (2) under a fixed configuration, voting accuracy can exhibit non-monotonic or declining trends as the number of samples increases. We characterize these phenomena as Majority Voting Scaling Dynamics and develop a unified probabilistic framework to explain them. By modeling voting through the configuration-induced answer distribution, we show how its modal structure determines the asymptotic ceiling and long-run scaling behavior. We further derive exact exponential convergence rates and prove that uniformly distributing probability mass among erroneous answers maximizes voting accuracy at every sample budget. These results explain why early leaders can be overtaken and how questions converging at different speeds produce the non-monotonic majority voting accuracy curve on the full dataset. Furthermore, we propose Dirichlet-Inferred Prediction (DirIP) to forecast voting performance at scale from a small pilot run. DirIP estimates the underlying answer distribution using a conjugate Dirichlet prior and evaluates voting accuracy via multinomial Monte Carlo simulation with exact tie averaging. Our method reduces the overall mean absolute error from 0.713 to 0.390 percentage points compared with the strongest baseline. 

\end{abstract}


\section{Introduction}

\IEEEPARstart{T}{est-time} scaling has emerged as a powerful paradigm for enhancing the reasoning capabilities of large language models (LLMs) and multimodal LLMs (MLLMs)~\cite{self-consistency,chen2025provable,snell2025scaling,guo2025deepseek,yang2025towards,vlogreward,hariri2026regimes}. Rather than updating model parameters, test-time scaling allocates extra computation during inference so that a model can generate, search, refine, or aggregate multiple candidate solutions before committing to a final answer. Building a test-time scaling system involves two fundamental elements. The first is the \emph{scaling paradigm}, which specifies how inference computation is organized, such as majority voting~\cite{self-consistency}, tree search~\cite{yao2023tot}, iterative refinement~\cite{madaan2023selfrefine}, verifier-guided selection~\cite{cobbe2021verifiers,lightman2024verify}, or multi-agent debate~\cite{du2024debate}. The second is the \emph{scaling configuration}, which specifies the concrete generation setup: the model, the prompting strategy~\cite{cot,kojima2022zeroshot,least-to-most,zheng2024stepback,yasunaga2024analogical}, and sampling parameters such as temperature~\cite{temperature} and top-$p$~\cite{holtzman2020degeneration}. Existing studies have predominantly focused on designing or comparing different scaling paradigms under a fixed scaling configuration, while the role of scaling configurations has received less attention.

\begin{figure*}[!t]
    \centering
    \includegraphics[width=1\textwidth]{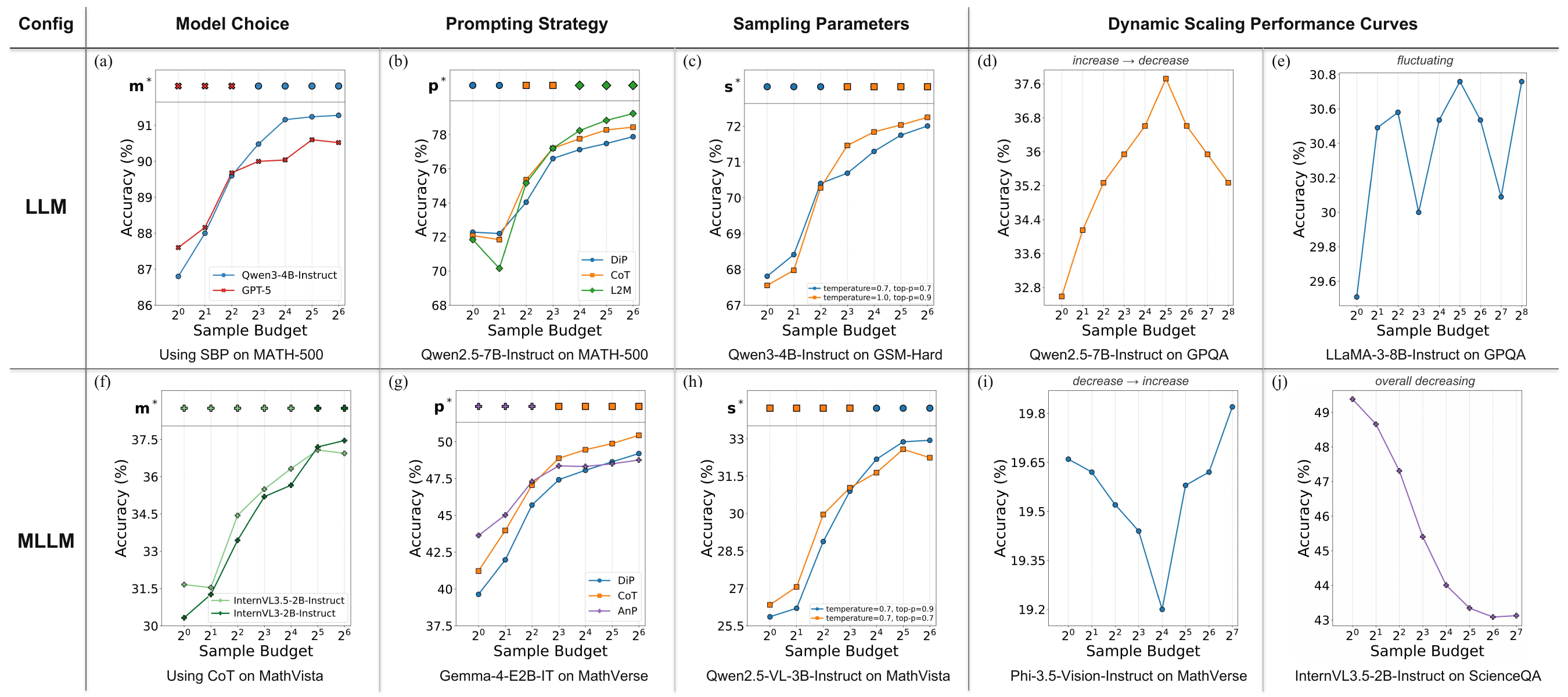}
    \caption{Majority Voting Scaling Dynamics (MVSD) for text LLMs (top, a--e) and MLLMs (bottom, f--j). Each panel plots majority voting accuracy against the sample budget $\numbersample$ for one or more configurations $\config=(\model,\prompt,\parm)$ of model $\model$, prompting strategy $\prompt$ (DiP, CoT, L2M, SBP, and AnP; Section~\ref{subsubsec:prompting-strategies}), and sampling parameters $\parm$. Top markers $\model^{*}(\numbersample)$, $\prompt^{*}(\numbersample)$, and $\parm^{*}(\numbersample)$ indicate the best choice at each budget. Panels~(a--c) and~(f--h) show that configurations leading at Pass@1 or small budgets can be overtaken as $\numbersample$ grows. Panels~(d, e, i, j) show that accuracy under a fixed configuration can rise and fall, fluctuate, fall and
    recover, or decline overall.}
    \label{fig:fig1}
\end{figure*}

In this paper, we fix the scaling paradigm to majority voting~\cite{self-consistency} and examine how performance varies across configurations. Majority voting is one of the simplest and most widely used test-time scaling paradigms. It generates multiple responses and selects the most frequent answer as the final prediction. It requires no external verifier, no additional training, and no iterative structure, making it a simple and practical setting for investigating isolated configuration effects. 

\IEEEpubidadjcol
Across $20$ models spanning diverse LLM and MLLM families, $5$ prompting strategies, and $6$ sampling parameter settings on $9$ text-only benchmarks and $4$ multimodal tasks, our experiments uncover two counterintuitive phenomena. First, \emph{the optimal configuration can shift dynamically with the sample budget}, as shown in Fig.~\ref{fig:fig1}(a--c, f--h). For example, in Fig.~\ref{fig:fig1}(a), Qwen3-4B-Instruct~\cite{yang2025qwen3} trails GPT-5~\cite{gpt-5} at Pass@1 and Majority@$\numbersample$ at $\numbersample\le 4$ on MATH-500~\cite{MATH,lightman2024verify}, seemingly suggesting that GPT-5 is stronger than Qwen even with more voting scaling. However, Qwen3-4B-Instruct overtakes GPT-5 from $\numbersample=8$ onward. This crossover also occurs with different choices of prompting strategies and sampling parameters. Therefore, comparing configurations based solely on small-budget performance is insufficient. Second, \emph{under a fixed configuration, voting accuracy is not necessarily increasing as the sample budget increases}. Scaling curves can rise and then fall, fluctuate repeatedly, dip before recovering, or decline overall (Fig.~\ref{fig:fig1}(d, e, i, j)). Therefore, blindly spending more inference budget can be wasteful or even deleterious. 

We refer to these behaviors as \emph{Majority Voting Scaling Dynamics} (MVSD) and model majority voting as multinomial sampling from each question's answer distribution. First, the relative probability of the correct answer determines the asymptotic ceiling and scaling direction. When the correct answer is the unique or tied mode,  voting raises accuracy monotonically toward $1$ or $1/r$ among $r$ tied modes. When a wrong answer is more probable, voting reinforces that error and drives accuracy toward $0$. Second, the dispersion of wrong answers controls  convergence speed. Using large deviation theory and Schur concavity, we derive exact exponential convergence rates and prove that more evenly distributed erroneous answers yield higher or equal voting accuracy at every finite budget and accelerate convergence on easy questions.

Aggregating these single-question dynamics across a benchmark explains both phenomena. For configurations applied to a benchmark, an early leader can be overtaken when it has a higher Pass@1 but a lower ceiling and slower growth than another one. Furthermore, benchmarks mix improving and deteriorating questions that converge at different speeds. As fast questions saturate early, slower questions moving in the opposite direction dominate the slope and reverse the curve.

Since MVSD makes Pass@1 unreliable, but direct evaluation at large budgets is costly, we aim to predict scaling performance from a small pilot run. Existing predictors~\cite{liu2025rethinking,feng2026optimalsc,mckechniecompute} either rely on sparse pilot frequencies or use Gaussian and pairwise approximations that struggle with competing answers and ties. To address this, we propose \emph{Dirichlet-Inferred Prediction} (DirIP). DirIP places a conjugate Dirichlet prior~\cite{diaconis1979conjugate} over the answer probabilities to obtain a smoothed answer distribution and groups unseen errors into one conservative category. It then estimates voting accuracy via multinomial Monte Carlo simulation with exact tie averaging~\cite{blackwell1947conditional}. Across four text and multimodal benchmarks up to $\numbersample=1024$, DirIP reduces the mean absolute error from $0.713$ to $0.390$ percentage points compared with the strongest baseline. DirIP also exhibits low sensitivity to its hyperparameters.

A preliminary version of this work was published at ACL 2025 and honored with the \textbf{Outstanding Paper Award}. It focused on the scaling behavior of prompting strategies in text-only LLMs~\cite{liu2025rethinking}. This journal article extends the conference version in the following five aspects:
\begin{itemize}
    \item \textbf{Broader and unified configuration analysis.} We expand the investigation from prompting strategies alone to the full
    configuration space of model choice, prompting strategies, and sampling parameters, revealing pervasive optimal-configuration
    crossovers across all three axes.
    \item \textbf{Extension to multimodal reasoning and
     additional LLM experiments.} We expand our empirical study from 6 models in the conference version to 20 distinct models across 9 text-only and 4 multimodal benchmarks, demonstrating that MVSD is a general property of voting scaling across modalities.
    \item \textbf{Characterization of non-monotonic scaling curves.} We further analyze the counterintuitive phenomenon of dynamic scaling accuracy curves: rise-then-dip, dip-then-rise, fluctuating, and overall declining.
    \item \textbf{Richer asymptotics and convergence rate theory.} We establish exact exponential convergence rates, dataset growth slopes, and a majorization-based Schur-concavity theorem proving that uniform error dispersion maximizes voting accuracy at every finite budget.
    \item \textbf{Improved majority voting performance prediction method.} We introduce the Dirichlet-Inferred Prediction, replacing the earlier Gaussian approximation. Extended experiments and ablation studies demonstrate the superiority and robustness of DirIP, cutting the mean absolute error nearly in half from 0.713 to 0.390.
\end{itemize}

\section{Related Work}
\label{sec:related_work}

\subsection{Test-Time Scaling Paradigms}
Parallel paradigms generate multiple candidates and aggregate them by voting~\cite{self-consistency} or by verifier-based selection~\cite{cobbe2021verifiers,lightman2024verify}, where process and outcome supervision provide different training signals for the verifier~\cite{uesato2022feedback}. Sequential paradigms spend computation on revising or extending a single solution. Self-Refine~\cite{madaan2023selfrefine} iteratively revises an output using model-generated feedback, and Reflexion~\cite{shinn2023reflexion} stores verbal reflections that guide later attempts. DeepSeek-R1~\cite{guo2025deepseek} and the OpenAI o-series~\cite{o1,o3} use reinforcement learning to encourage longer reasoning before answering, and budget forcing in s1~\cite{muennighoff2025s1} controls the length of an individual reasoning trace directly. Search-based paradigms explore alternative intermediate states. Tree of Thoughts~\cite{yao2023tot} organizes reasoning as a tree search, and Graph of Thoughts~\cite{besta2024got} allows intermediate thoughts to be merged and reused. RAP~\cite{hao2023rap} uses the LLM as a world model for Monte Carlo tree search, and Language Agent Tree Search~\cite{zhou2024lats} adds reflection and environmental feedback to the search. ReST-MCTS*~\cite{zhang2024restmcts} and rStar-Math~\cite{guan2025rstarmath} couple process-reward-guided search with iterative self-training. Multi-agent paradigms distribute computation across model instances, either through debate~\cite{du2024debate,DMAD,liang2023encouraging} or through layered aggregation as in Mixture-of-Agents~\cite{wang2025moa}. Adaptive and hybrid paradigms combine these ideas. Snell et al.~\cite{snell2025scaling} allocate computation according to the estimated question difficulty. Zeng et al.~\cite{zeng2026deepsearch} combine sequential and parallel scaling for deep-search agents by exploiting the fact that verification is cheaper than generation. Our work differs in that we hold the paradigm fixed at standard majority voting and study how different configurations behave as the sample budget increases.

\subsection{Test-Time Scaling Configurations}
\label{sec:related_configuration}

\subsubsection{Model Selection}
Advances in scale, architecture, training data, and reasoning supervision keep enlarging the pool of candidate models~\cite{grattafiori2024llama3,yang2024qwen25,abdin2024phi4,yang2025qwen3}, and multimodal models extend these capabilities to visual inputs and joint visual-textual reasoning~\cite{li2024onevision,bai2025qwen3vl,wang2025internvl35,gemma2026gemma4}. 
Model cascades and learned routing policies choose a model per query to balance quality against cost~\cite{chen2024frugalgpt,ong2025routellm}.

\subsubsection{Prompting Strategies}
Prompting research addresses reasoning elicitation, problem structuring, and automatic prompt construction. Reasoning elicitation uses demonstrations or instructions to produce intermediate steps~\cite{cot,kojima2022zeroshot}. Structured prompting guides generation through decomposition, planning, abstraction, or analogical examples~\cite{least-to-most,wang2023plansolve,zheng2024stepback,yasunaga2024analogical}. Other methods construct demonstrations automatically or search for effective instructions using task feedback~\cite{zhang2023autocot,zhou2023ape,yang2024opro}. The benefit of explicit reasoning has also been shown to depend on task characteristics~\cite{sprague2025cot}.

\subsubsection{Sampling Parameters}
Sampling methods regulate generation by reshaping token probabilities or restricting the candidate token set. Temperature controls the concentration of the next-token distribution, while top-$k$ and nucleus (top-$p$) sampling restrict candidates by rank or by cumulative mass~\cite{fan2018story,holtzman2020degeneration}. Adaptive methods use information content, model confidence, or perplexity feedback to control token selection~\cite{meister2023typical,hewitt2022desmoothing,nguyen2025minp,basu2021mirostat}. Comparative studies examine how these choices affect generation quality, diversity, and sampling risk~\cite{shi2024decoding,zhou2025samplingrisk}. 

These studies focus on individual response quality and rarely explore how accuracy changes with test-time scaling.

\subsection{Majority Voting and Self-Consistency}
Self-Consistency~\cite{self-consistency} aggregates sampled reasoning paths by voting over their extracted answers. Later work extends the answer representation, aggregation rule, or sampling policy. Universal Self-Consistency~\cite{chen2023universal} asks an LLM to pick the most consistent response when exact matching is unsuitable, and Soft Self-Consistency~\cite{wang2024soft} scores candidates by model likelihood instead of discrete counts. Semantic Self-Consistency~\cite{knappe2024semantic} weights answers by the semantic content of their reasoning paths, and ranked voting~\cite{wang2025ranked} aggregates ordered candidate lists instead of a single top answer per response. Another line of work reduces unnecessary sampling. Adaptive-Consistency~\cite{aggarwal2023adaptive} and Early-Stopping Self-Consistency~\cite{li2024esc} stop once sufficient agreement emerges, and Difficulty-Adaptive Self-Consistency~\cite{wang2025dsc} assigns budgets according to estimated difficulty. Other methods use confidence signals. Confidence-Informed Self-Consistency~\cite{taubenfeld2025confidence} weights votes by confidence, and ReASC~\cite{kim2026reasc} combines confidence with answer frequency to adapt the number of samples. DeepConf~\cite{fu2026deepconf} filters low-quality traces using internal confidence, and Shortest Majority Vote~\cite{zeng2025revisiting} favors shorter reasoning paths. These methods improve aggregation quality, sampling cost, or sample diversity. Different from them, we keep the standard equal-weight vote and study how configuration rankings and accuracy curves vary with the sample budgets.

\subsection{Mechanisms and Analysis of Test-Time Scaling}
Several empirical and theoretical studies investigate the gains and limits of test-time scaling. Brown et al.~\cite{brown2024monkeys} show that answer selection can saturate even as repeated sampling finds more correct solutions, while Wu et al.~\cite{wu2025inference} analyze inference cost across models and decoding strategies. Other works derive power laws for sampling at least one correct answer~\cite{schaeffer2025power} or establish guarantees for tournament selection~\cite{chen2025provable}, both differing from standard majority voting. Closer to our work, probabilistic analyses of Self-Consistency link voting to confidence estimation~\cite{zhou2025internalprob}, characterize asymptotic limits including model ensembles~\cite{komiyama2026bestofinfinity}, and establish mode estimation, scaling laws, and recovery guarantees for the most probable answer~\cite{feng2026optimalsc,cordero2025certified,huang2026distribution}. Another line of work studies scaling failures as computation grows, including excessive sequential reasoning~\cite{ghosal2025mirage}, ceilings from modes and sample correlation~\cite{bay2026ceilings}, and voting degradation on hard science questions~\cite{bahuguna2026backfires}. Our conference version~\cite{liu2025rethinking} analyzed crossovers across prompting strategies and predicted voting performance using Gaussian approximations. In this article, we develop a more complete theory covering voting limits, convergence speed, and non-monotonic scaling. We also extend the study to models, sampling parameters, and multimodal reasoning and introduce a more accurate predictor for majority voting scaling performance.

\section{Majority Voting Scaling System}
\label{sec:system}
We focus on a standard and straightforward setting of test-time scaling, majority voting, \ie, Self-Consistency~\cite{self-consistency}, which selects the most consistent answer among several samples. Our goal is to study the behaviors of different configuration settings in the majority voting scaling, including the model choice, prompting strategy, and sampling parameters. In this section, we will elaborate on the evaluation benchmarks, candidate configurations, and problem formulation.

\subsection{Evaluation Benchmarks}
\subsubsection{Text-Only Tasks}
We evaluate on reasoning benchmarks spanning several subjects and difficulty levels: GSM8K~\cite{cobbe2021verifiers}, GSM-Hard~\cite{GSM-Hard}, MATH-500~\cite{MATH,lightman2024verify}, the high-school biology, chemistry, and physics subsets of MMLU~\cite{MMLU}, GPQA~\cite{GPQA}, AIME 2024~\cite{MAA_AIME2024}, and AIME 2025~\cite{MAA_AIME2025}.

\subsubsection{Multimodal Tasks}
We evaluate on four multimodal reasoning benchmarks: MathVista-testmini~\cite{lu2024mathvista}, MathVerse~\cite{zhang2024mathverse}, MathVision~\cite{wang2024mathvision}, and ScienceQA~\cite{lu2022learn}.

\subsection{Configurations}
\subsubsection{Models}
\paragraph{LLMs} For text-only tasks, we use LLMs of different sizes and families. The open-source models come from the Qwen~\cite{yang2025qwen3,yang2024qwen25}, LLaMA~\cite{grattafiori2024llama3}, and Phi~\cite{abdin2024phi3} families together with GLM-4-9B-Chat~\cite{glm2024chatglm}, and the closed-source models come from the Gemini~\cite{gemini1.5} and GPT~\cite{gpt-4o-mini,gpt-5} families. 

\paragraph{MLLMs}For multimodal tasks, we use open-source MLLMs from the Qwen-VL~\cite{bai2502qwen2}, InternVL~\cite{wang2025internvl35}, Phi-Vision~\cite{abdin2024phi3}, LLaVA-OneVision~\cite{li2024onevision}, and Gemma~\cite{gemma2026gemma4} families, as well as closed-source GPT models.

\subsubsection{Prompting Strategies}
\label{subsubsec:prompting-strategies}

We mainly focus on generalizable reasoning prompting strategies, excluding those individually designed for specific tasks or involving fine-tuning, training auxiliary models, or incorporating other models, tools, or human assistance, making it fair to compare the scaling performance of these prompting strategies. Appendix~\ref*{app:prompts} lists the details about the prompting strategies.

\paragraph{Direct Prompting (DiP)} Directly input the question to the model with only the answer-format instruction and no guidance on how to reason.
\paragraph{Chain-of-Thought (CoT)~\cite{kojima2022zeroshot}} The instruction ``Let's think step by step.'' is appended so that the model reasons step by step before answering.
\paragraph{Least-to-Most (L2M)~\cite{least-to-most}} Break down the question into progressive sub-questions. Answer the sub-questions and get the final result according to them and their answers.
\paragraph{Step-Back Prompting (SBP)~\cite{zheng2024stepback}} First, extract the discipline concepts and principles involved in solving the problem. Then, solve the problem step by step by following the principles.
\paragraph{Analogous Prompting (AnP)~\cite{yasunaga2024analogical}} Recall relevant problems as examples. Afterward, solve the analogous problems and proceed to solve the initial problem according to them.

\subsubsection{Sampling Parameters}

\paragraph{Temperature ~\cite{temperature}}
The temperature parameter $T \in (0, \infty)$ controls the randomness of the model's output generation by scaling the logits before applying the softmax function. 

\paragraph{Top-$p$ ~\cite{holtzman2020degeneration}} Top-$p$ (nucleus) sampling dynamically restricts the candidate token pool to the smallest set of highest-probability tokens whose cumulative probability is at least $p \in (0, 1]$. 

\subsection{Problem Formulation}
\label{subsec:formal}
To compare scaling configurations, a natural way is to check which one performs best under the same sample budget, \ie, the number of majority voting samples. A configuration $\config$ includes the model $\model$, prompting strategy $\prompt$, and sampling parameters $\parm$. Let $\Model$, $\Prompt$, and $\Parm$ denote the candidate pools of models, prompting strategies, and sampling parameters. The configuration space is the Cartesian product $\Config=\Model\times\Prompt\times\Parm$, and a configuration is a triple
\begin{equation*}
    \config=(\model,\prompt,\parm),\qquad \model\in\Model,\ \prompt\in\Prompt,\ \parm\in\Parm.
\end{equation*}
Let $x$ be a question from a benchmark $\dataset$ with the ground-truth answer $\answer^*(x)$. Under configuration $\config$, the model produces a raw text output $\outputy\sim P(\cdot\mid x,\config)$. An extractor $\extractor$ maps the raw output to a parsed answer $\answer=\extractor(\outputy)$ using regular expressions.

With a sample budget of $\numbersample$ independent samples, we obtain outputs $\outputys=(\outputy_1,\ldots,\outputy_{\numbersample})$ with $\outputy_i\sim P(\cdot\mid x,\config)$, and majority voting returns the most frequent extracted answer,
\begin{equation*}
    \hat{\answer}(\outputys)=\argmax_{\answer}\sum_{i=1}^{\numbersample}\ind\{\extractor(\outputy_i)=\answer\},
\end{equation*}
where $\ind\{\cdot\}$ is the indicator function. If several answers share the highest count, one of them is selected uniformly at random, which we call \textit{uniform tie-breaking}. Consequently, the overall accuracy of configuration $\config$ over the entire evaluation dataset $\dataset{}$ under a sample budget of $\numbersample$ is formulated as
\begin{equation}
    \functionone(\config, \numbersample) = \frac{1}{|\dataset{}|} \sum_{x \in \dataset{}} \mathbb{E}_{\outputys \sim P(\cdot \mid x, \config)^{\numbersample}} \left[ \mathbb{I}\left(\hat{\answer}(\outputys)= \answer^*(x) \right) \right],
\label{eq:F-definition}
\end{equation}
and the best configuration at that budget is
\begin{equation*}
    \config^*(\numbersample)=\argmax_{\config\in\Config}\functionone(\config,\numbersample).
\end{equation*}

We systematically investigate the scaling behaviors of majority voting under various configurations by employing a control variable approach. To isolate the effect of the selected model $\model$ on majority voting performance, we first fix the prompting strategy $\prompt$ and sampling parameters $\parm$, and then compare the scaling behaviors across the candidate model pool $\Model$. Under this controlled setting, the performance of a model $\model \in \Model$ with a sample budget of $\numbersample$ is given by $F\bigl((\model, \prompt, \parm), \numbersample\bigr)$. The optimal model $\model^*$ under the fixed $(\prompt, \parm)$ is therefore identified as
\begin{equation*}
    \model^*(\numbersample\mid\prompt,\parm)=\argmax_{\model\in\Model}\functionone\bigl((\model,\prompt,\parm),\numbersample\bigr),
\end{equation*}
and the optimal prompting strategy and optimal sampling parameters are defined in the same way,
\begin{align*}
    \prompt^*(\numbersample\mid\model,\parm)&=\argmax_{\prompt\in\Prompt}\functionone\bigl((\model,\prompt,\parm),\numbersample\bigr),
\\
    \parm^*(\numbersample\mid\model,\prompt)&=\argmax_{\parm\in\Parm}\functionone\bigl((\model,\prompt,\parm),\numbersample\bigr).
\end{align*}

\begin{figure}[!t]
    \centering
    \includegraphics[width=\linewidth]{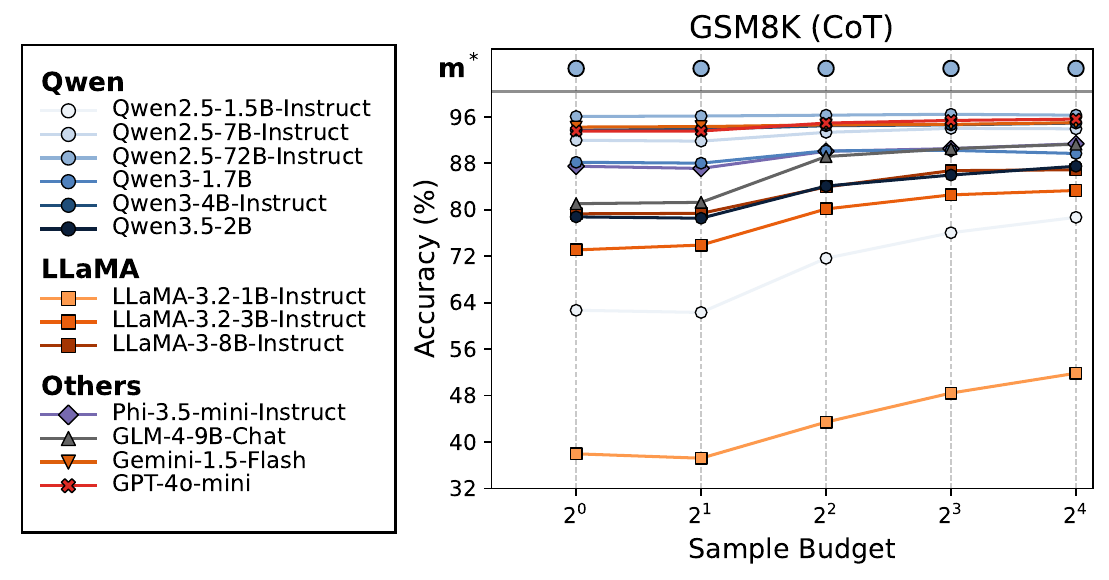}
    \caption{Accuracy of different models with CoT on GSM8K. Qwen2.5-72B-Instruct leads at every sample budget, so the optimal model $\model^{*}$ does not change.}
    \label{fig_best_model_always_one}
\end{figure}

The sample budgets in our experiments are exponentially spaced, $\numbersample_i=2^i$ for $i=0,1,\ldots,I$, and are displayed on a base-2 logarithmic axis for ease of visualization. 
To keep the evaluation stable, we repeat every experiment 5 times and report the mean majority voting accuracy.

\subsection{Overview of the Empirical Study}
Typically, researchers may observe that the optimal model remains unchanged across sample budgets. For example, as shown in Fig.~\ref{fig_best_model_always_one}, the best model on GSM8K across all sample budgets is Qwen2.5-72B-Instruct.
This may lead to cognitive inertia, fostering the assumption that the initially preferred model remains optimal even as majority voting scales up. However, throughout our experiments, we observe a counterintuitive phenomenon that challenges conventional wisdom: a configuration that consistently leads at small sample budgets may eventually be surpassed by alternative configurations as the number of samples increases. 

Moreover, we observe another counterintuitive phenomenon: even under a fixed configuration $\config$, the performance does not necessarily increase monotonically with $\numbersample$. The scaling curve may continuously increase, continuously decrease, first increase and then decrease, first decrease and then increase, or fluctuate repeatedly across different sample budgets. These phenomena appear on both text-only and multimodal tasks and models. This reveals the dynamic nature of majority voting test-time scaling, including budget-dependent shifts in the optimal configuration and diverse, potentially non-monotonic performance changes under a fixed configuration. We collectively refer to these scaling behaviors as \textit{Majority Voting Scaling Dynamics} (MVSD).

It is crucial to emphasize that the primary objective of this study is not to benchmark or advocate a specific model, prompting strategy, sampling parameter, or any particular combination thereof as the overall optimal choice. Instead, we aim to remind researchers that configurations optimized for single-pass sampling or low-budget sampling may lose their optimality at scale, and that increased test-time computation does not always yield better performance, while also providing a theoretical understanding of these behaviors.

\section{Majority Voting Scaling Experiments}
\label{sec:experiments}

\subsection{Experiments on Dynamic Optimal Configurations}

\subsubsection{Dynamic Optimal Model \texorpdfstring{$\model^{*}$}{m*}}
\begin{figure}[!t]
    \centering
    \setlength{\tabcolsep}{2pt}
    \renewcommand{\arraystretch}{1.0}
    \begin{tabular}{c|c}
        \begin{tabular}{@{}c@{}}
            \includegraphics[width=0.45\columnwidth]{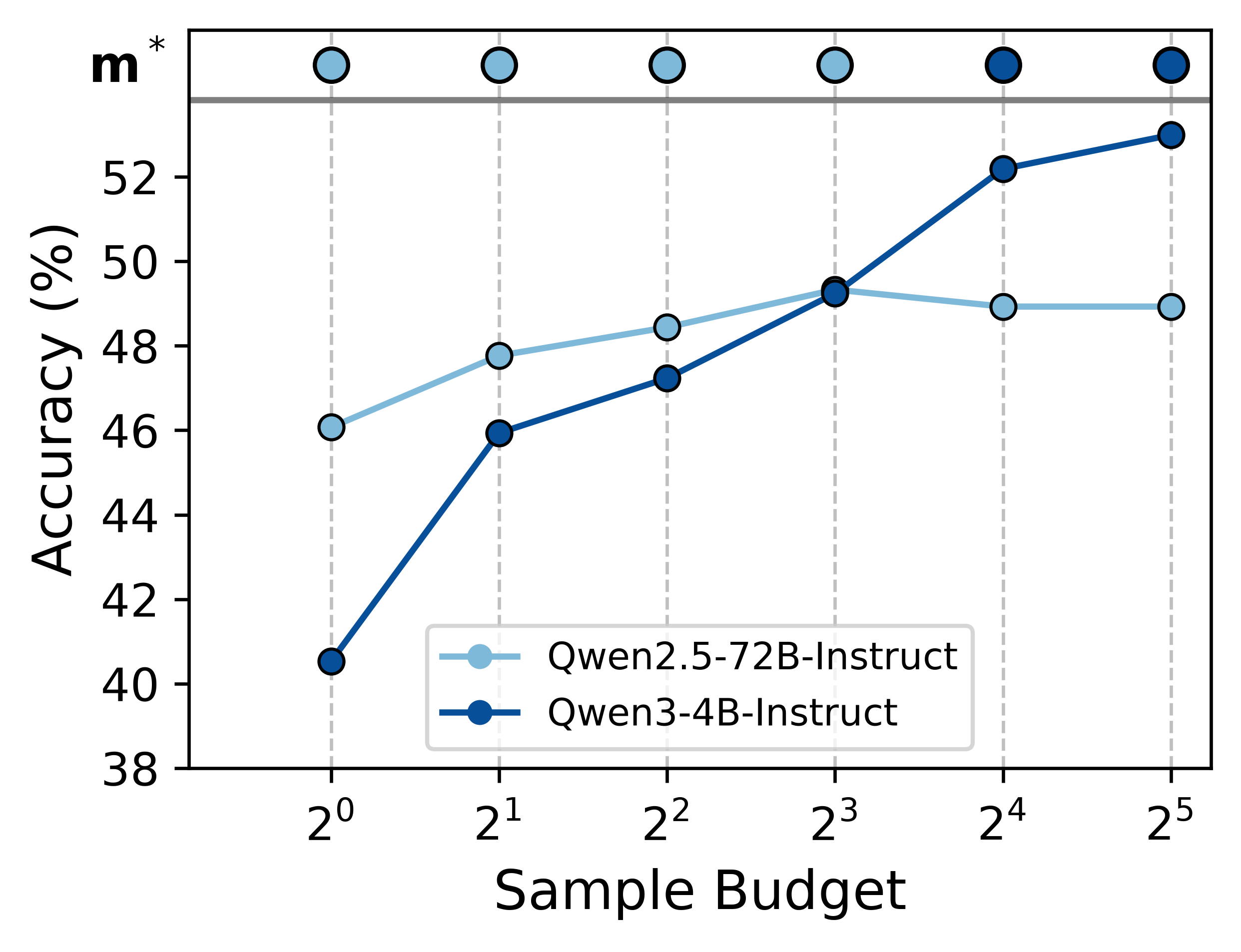}\\[-2mm]
            {\scriptsize (a)~GPQA}
        \end{tabular}
        &
        \begin{tabular}{@{}c@{}}
            \includegraphics[width=0.45\columnwidth]{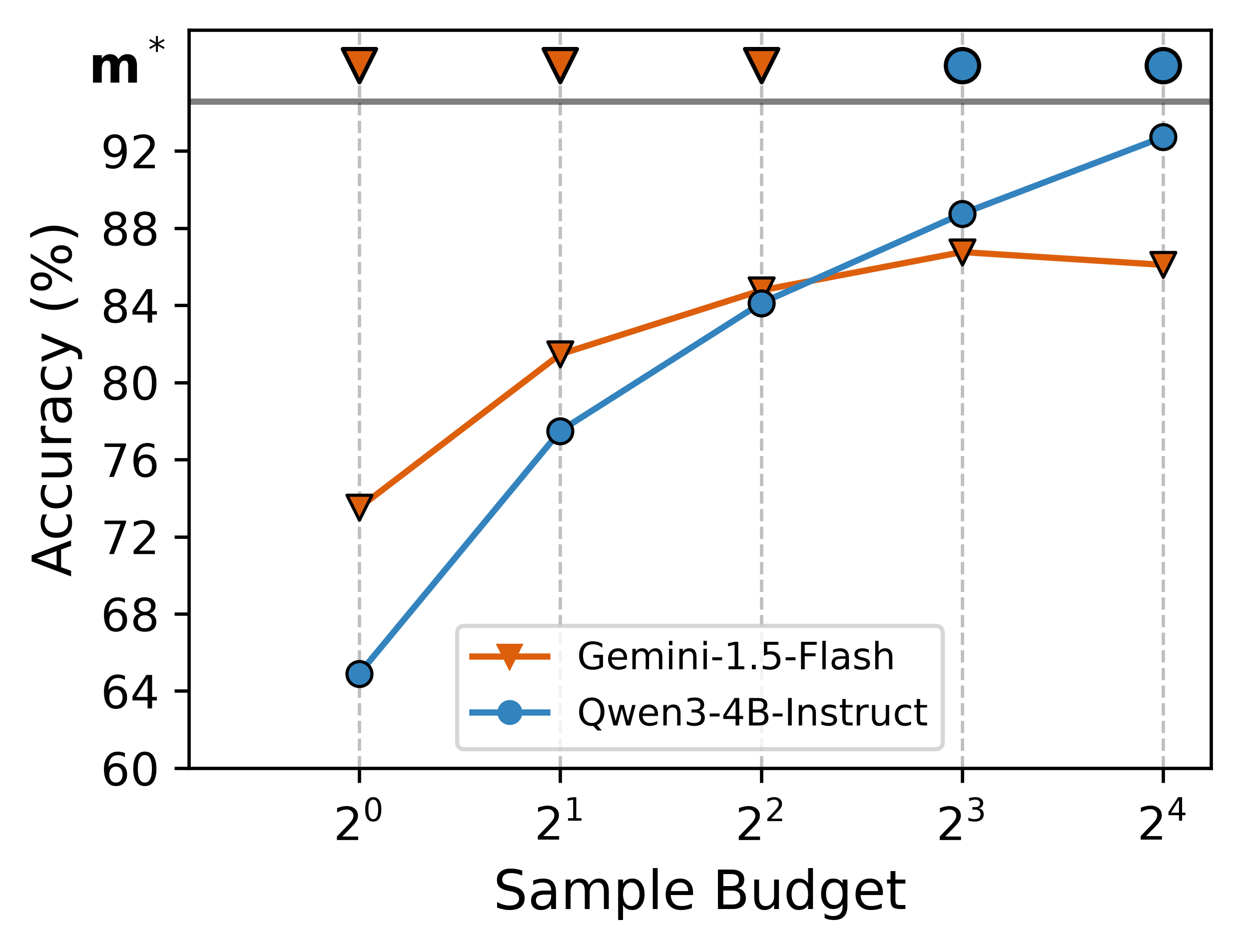}\\[-2mm]
            {\scriptsize (b)~MMLU Physics}
        \end{tabular}
        \\\hline
        \begin{tabular}{@{}c@{}}
            \includegraphics[width=0.45\columnwidth]{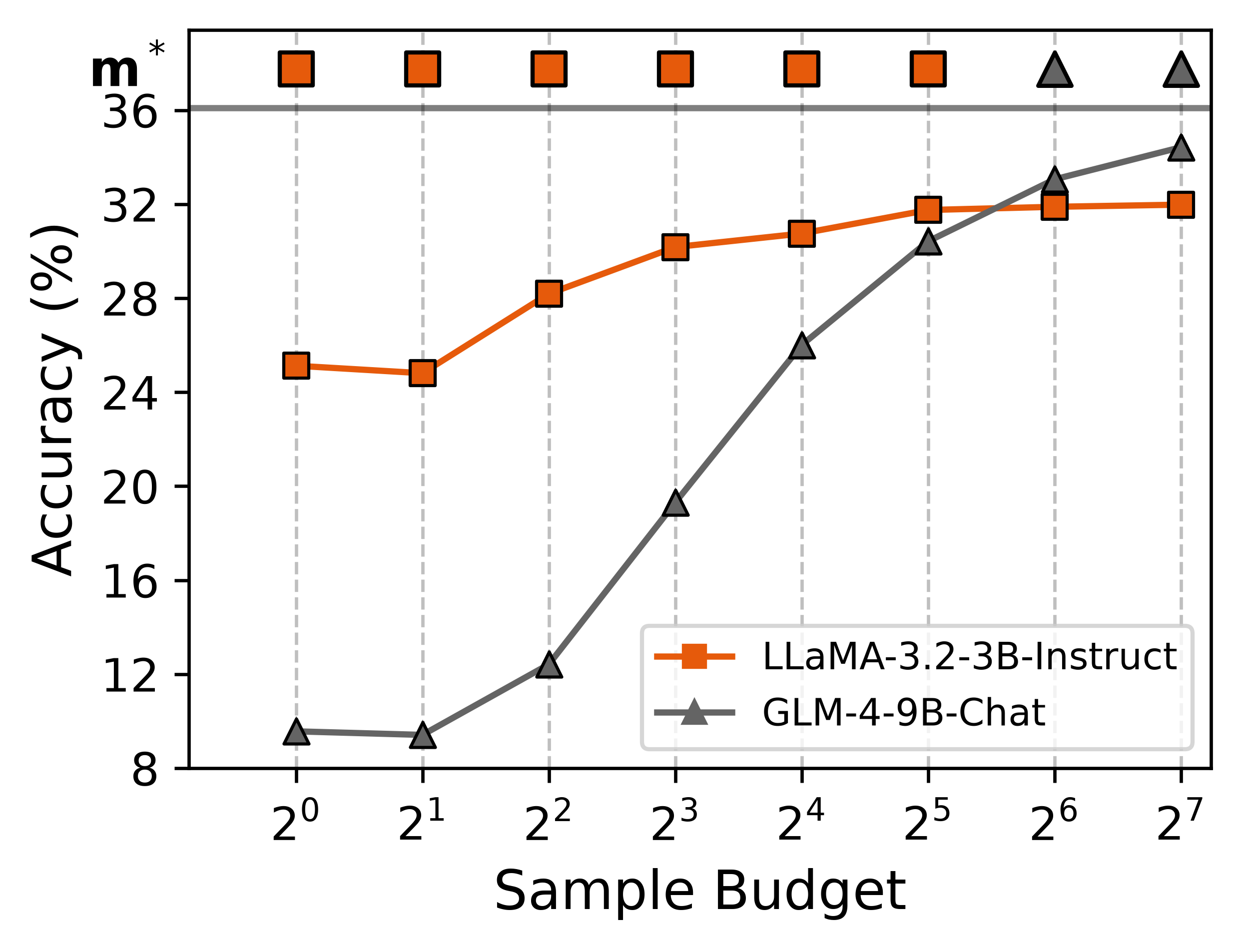}\\[-2mm]
            {\scriptsize (c)~GSM-Hard}
        \end{tabular}
        &
        \begin{tabular}{@{}c@{}}
            \includegraphics[width=0.45\columnwidth]{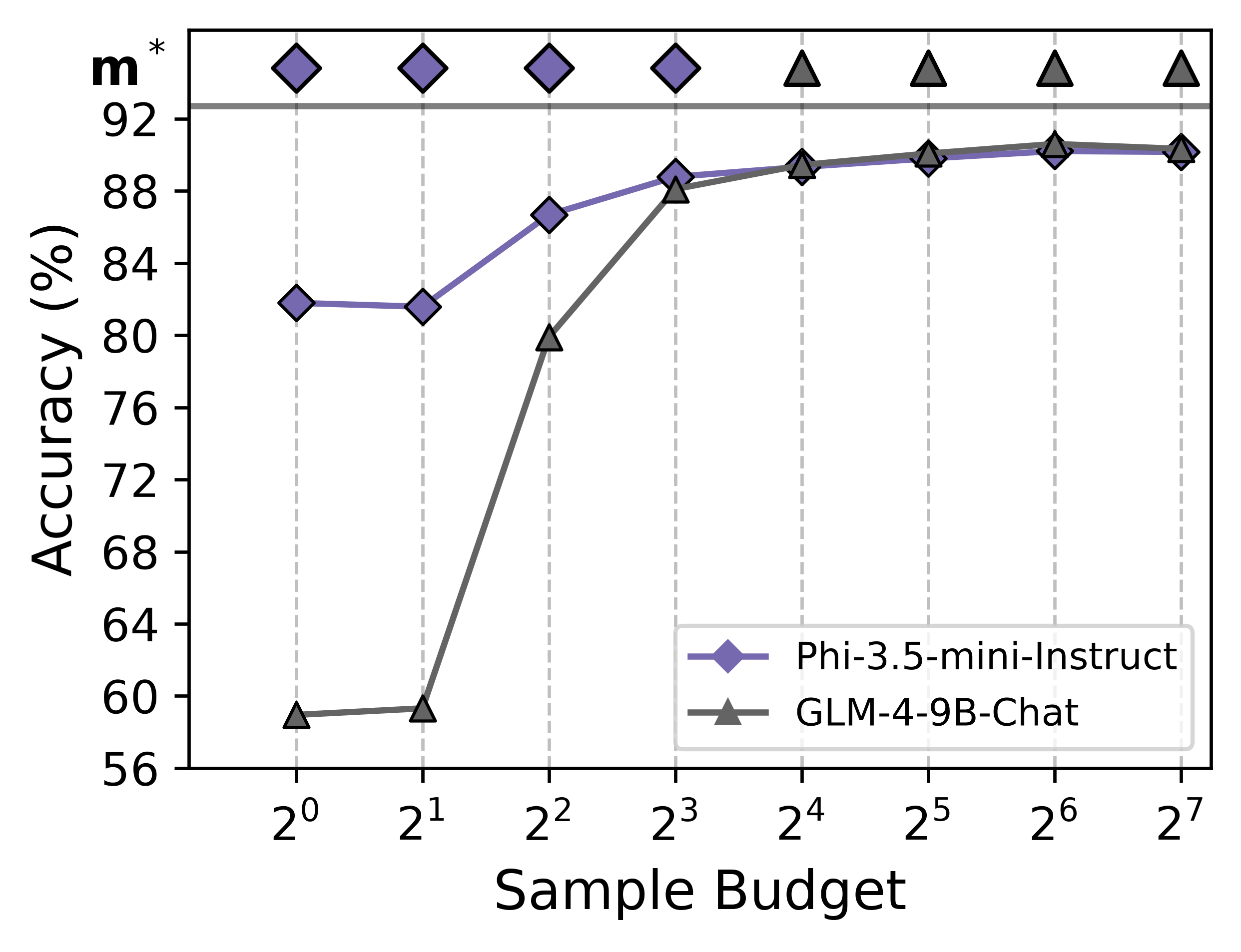}\\[-2mm]
            {\scriptsize (d)~GSM8K}
        \end{tabular}
    \end{tabular}
    \caption{Examples of the dynamic optimal model $\model^{*}$ on LLMs. Within each panel, the prompt and sampling parameters are shared.}
    \label{fig:llm model comparison}
\end{figure}

\begin{figure}[!t]
    \centering
    \setlength{\tabcolsep}{2pt}
    \renewcommand{\arraystretch}{1.0}
    \begin{tabular}{c|c}
        \begin{tabular}{@{}c@{}}
            \includegraphics[width=0.45\columnwidth]{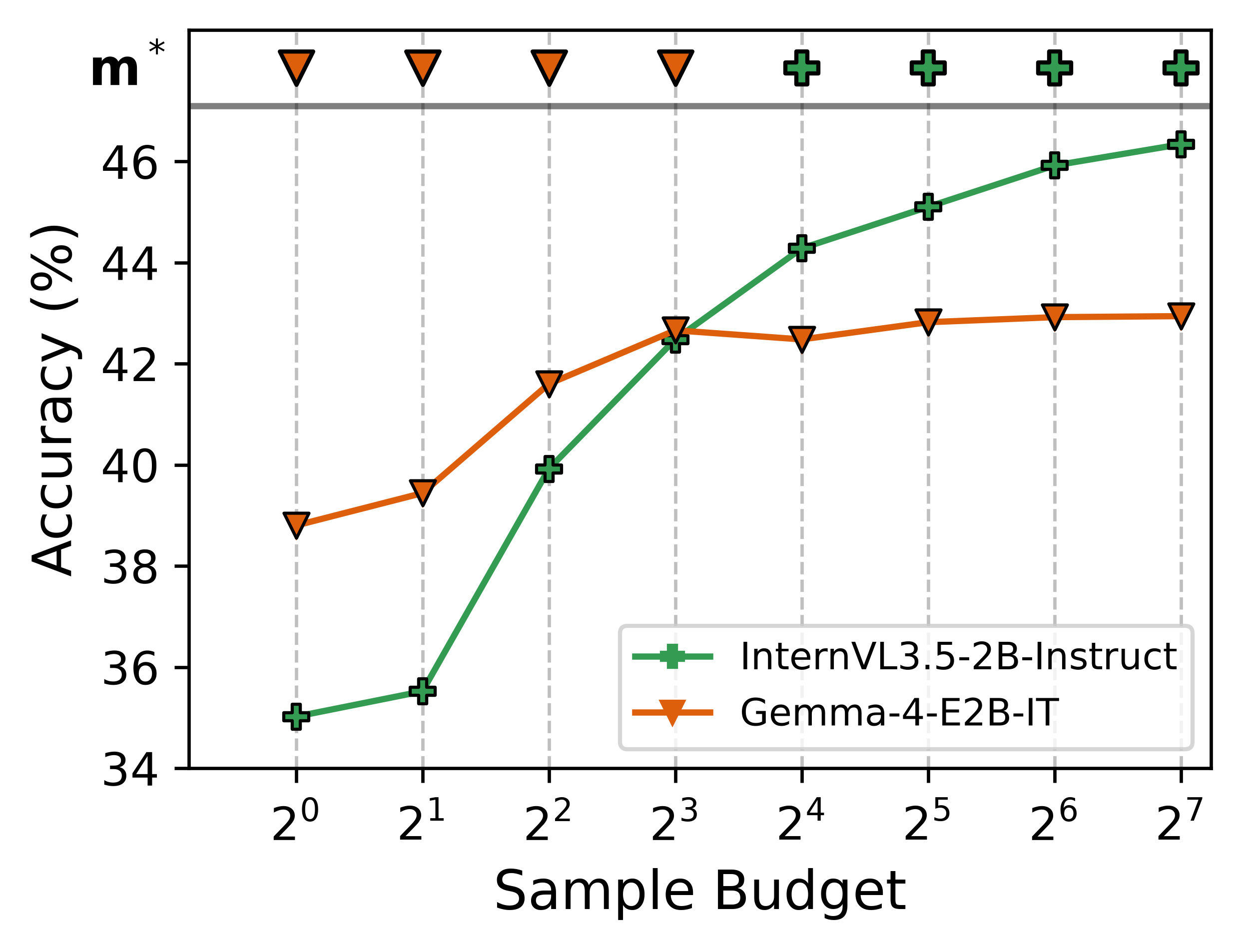}\\[-2mm]
            {\scriptsize (a)~MathVerse}
        \end{tabular}
        &
        \begin{tabular}{@{}c@{}}
            \includegraphics[width=0.45\columnwidth]{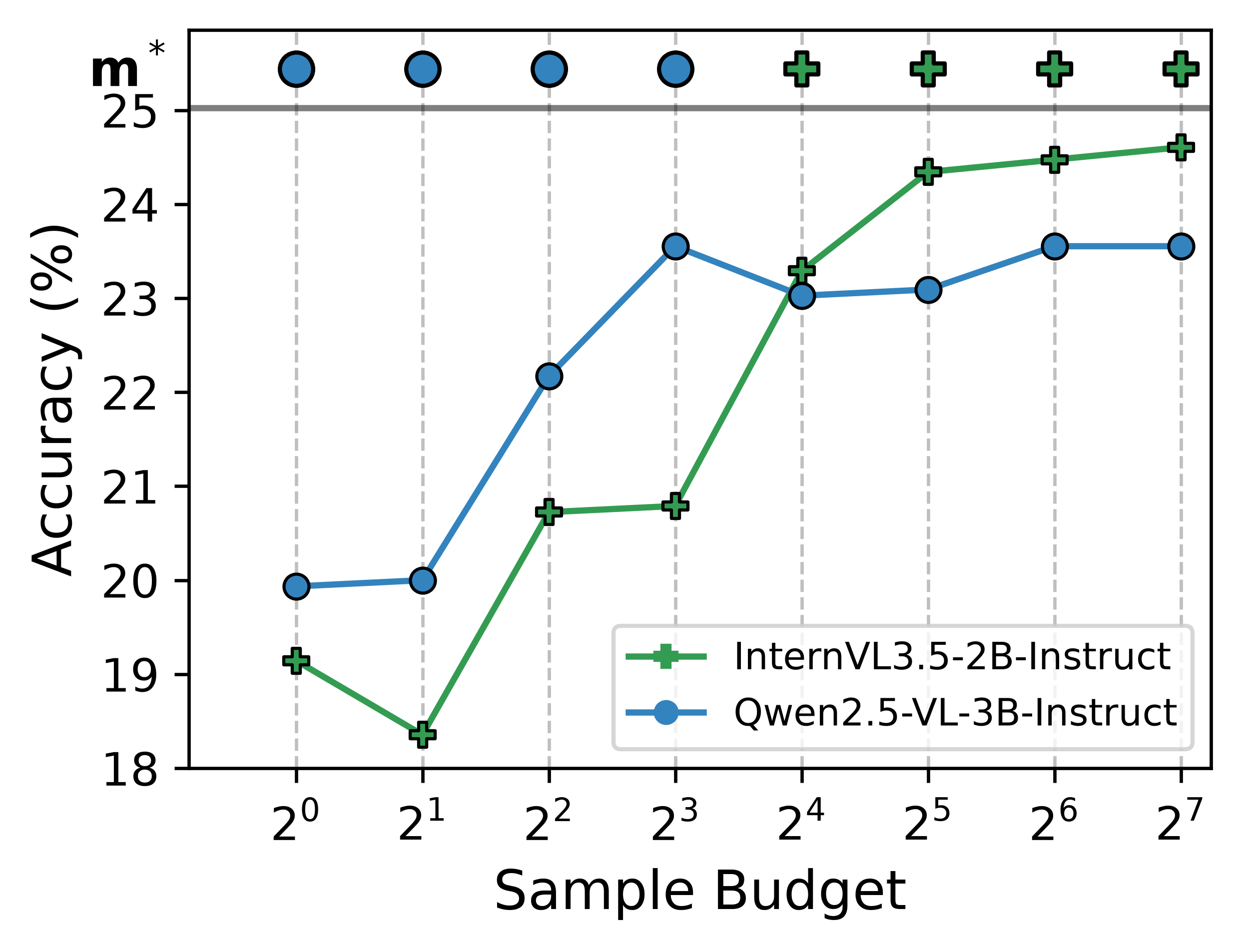}\\[-2mm]
            {\scriptsize (b)~MathVision}
        \end{tabular}
        \\\hline
        \begin{tabular}{@{}c@{}}
            \includegraphics[width=0.45\columnwidth]{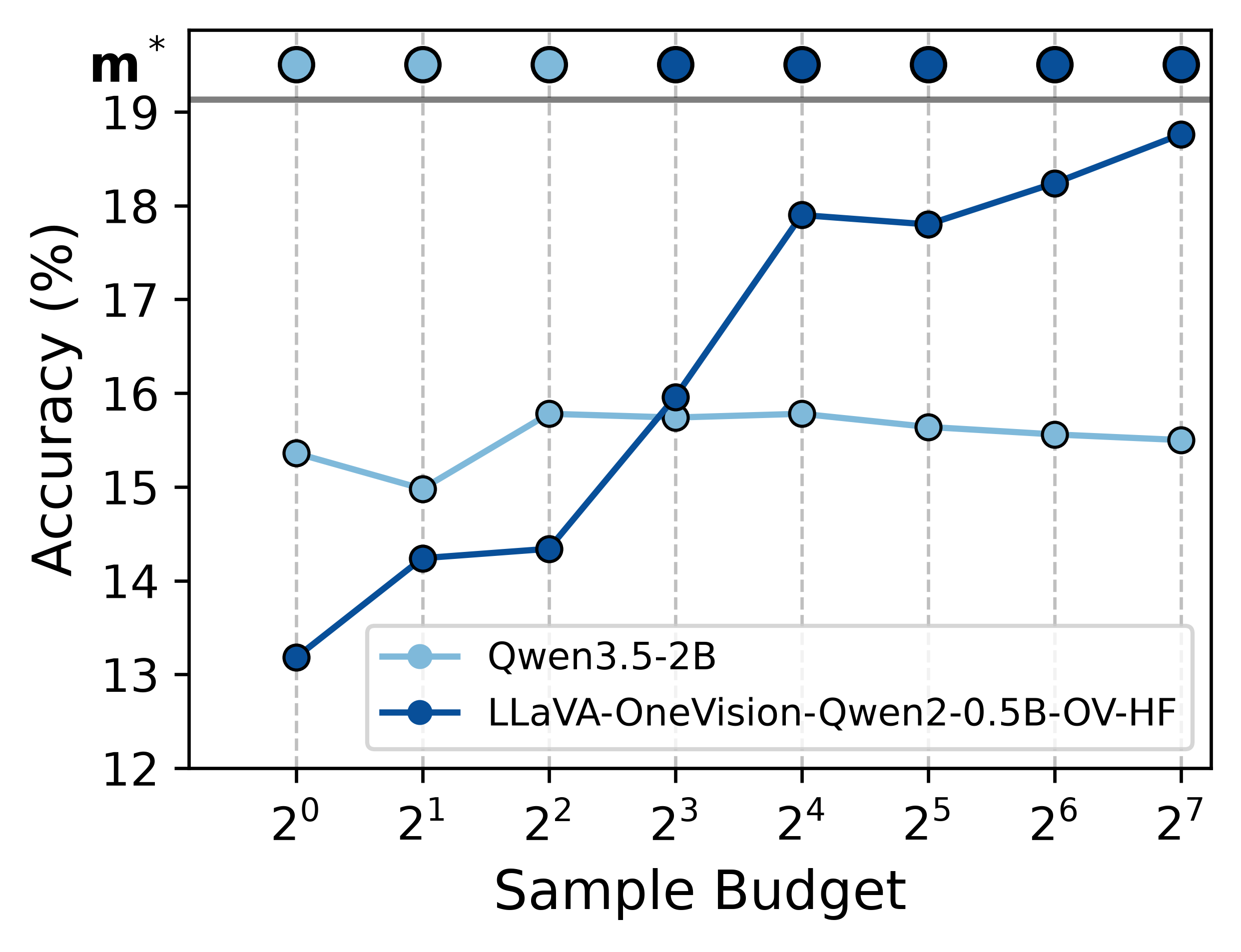}\\[-2mm]
            {\scriptsize (c)~MathVista}
        \end{tabular}
        &
        \begin{tabular}{@{}c@{}}
            \includegraphics[width=0.45\columnwidth]{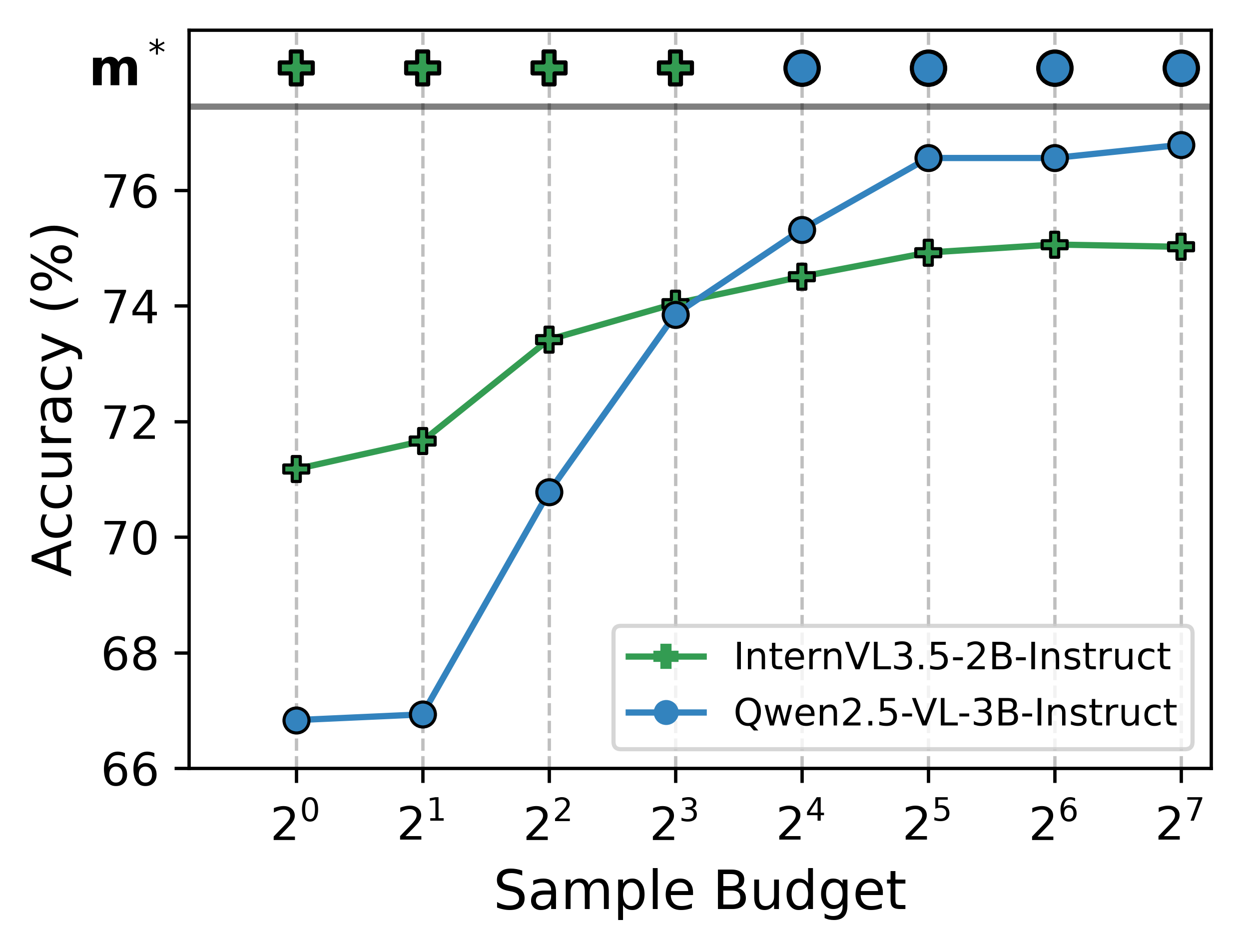}\\[-2mm]
            {\scriptsize (d)~ScienceQA}
        \end{tabular}
    \end{tabular}
    \caption{Examples of the dynamic optimal model $\model^{*}$ on MLLMs. Within each panel, the prompt and sampling parameters are shared.}
    \label{fig:mllm model comparison}
\end{figure}

We observe that the optimal model sometimes varies dynamically across different sample budgets. Given the stark performance disparities among certain models (\eg, LLaMA-3.2-1B-Instruct and Qwen2.5-72B-Instruct on GSM8K in Fig.~\ref{fig_best_model_always_one}), plotting all models from the candidate pool in a single figure would result in cluttered and overlapping curves across multiple performance regimes. To enhance visual clarity, we omit secondary models in the visualization, thereby highlighting the dynamic shifts of the optimal model $\model^*$.

Figs.~\ref{fig:llm model comparison} and~\ref{fig:mllm model comparison} show examples in which the LLMs and MLLMs share the same prompt and sampling parameters within each panel. We observe that the optimal model $\model^{*}$ can change with the sample budget. On GPQA (Fig.~\ref{fig:llm model comparison}(a)), Qwen2.5-72B-Instruct is better than Qwen3-4B-Instruct at $\numbersample\in\{1,2,4,8\}$, but Qwen3-4B-Instruct wins at $\numbersample\in\{16,32\}$. Looking only at budgets up to 8, one would conclude that the larger model is the better choice, but this conclusion does not hold for larger budgets. On GSM-Hard (Fig.~\ref{fig:llm model comparison}(c)), LLaMA-3.2-3B-Instruct leads up to $\numbersample=32$, but GLM-4-9B-Chat overtakes it at $\numbersample\in\{64,128\}$. The same happens for MLLMs. On MathVerse (Fig.~\ref{fig:mllm model comparison}(a)), Gemma-4-E2B-IT is ahead of InternVL3.5-2B-Instruct up to $\numbersample=8$, and InternVL3.5-2B-Instruct is ahead from 16 to 128. 

Our experiments demonstrate that this dynamic shift of the optimal model $\model^*$ under majority voting scaling is pervasive across diverse datasets, spanning various subjects (\eg, mathematics, physics, and biology) and difficulty levels. Furthermore, this phenomenon also manifests across different model families (\eg, Qwen vs Gemini/GPT, GLM vs LLaMA/Phi, InternVL vs Gemma/Qwen, Qwen vs LLaVA) and parameter sizes (\eg, Qwen2.5-72B-Instruct vs Qwen3-4B-Instruct).

\subsubsection{Dynamic Optimal Prompting Strategy \texorpdfstring{$\prompt^{*}$}{p*}}
\begin{figure}[!t]
    \centering
    \setlength{\tabcolsep}{2pt}
    \renewcommand{\arraystretch}{1.0}
    \begin{tabular}{c|c}
        \begin{tabular}{@{}c@{}}
            \includegraphics[width=0.45\columnwidth]{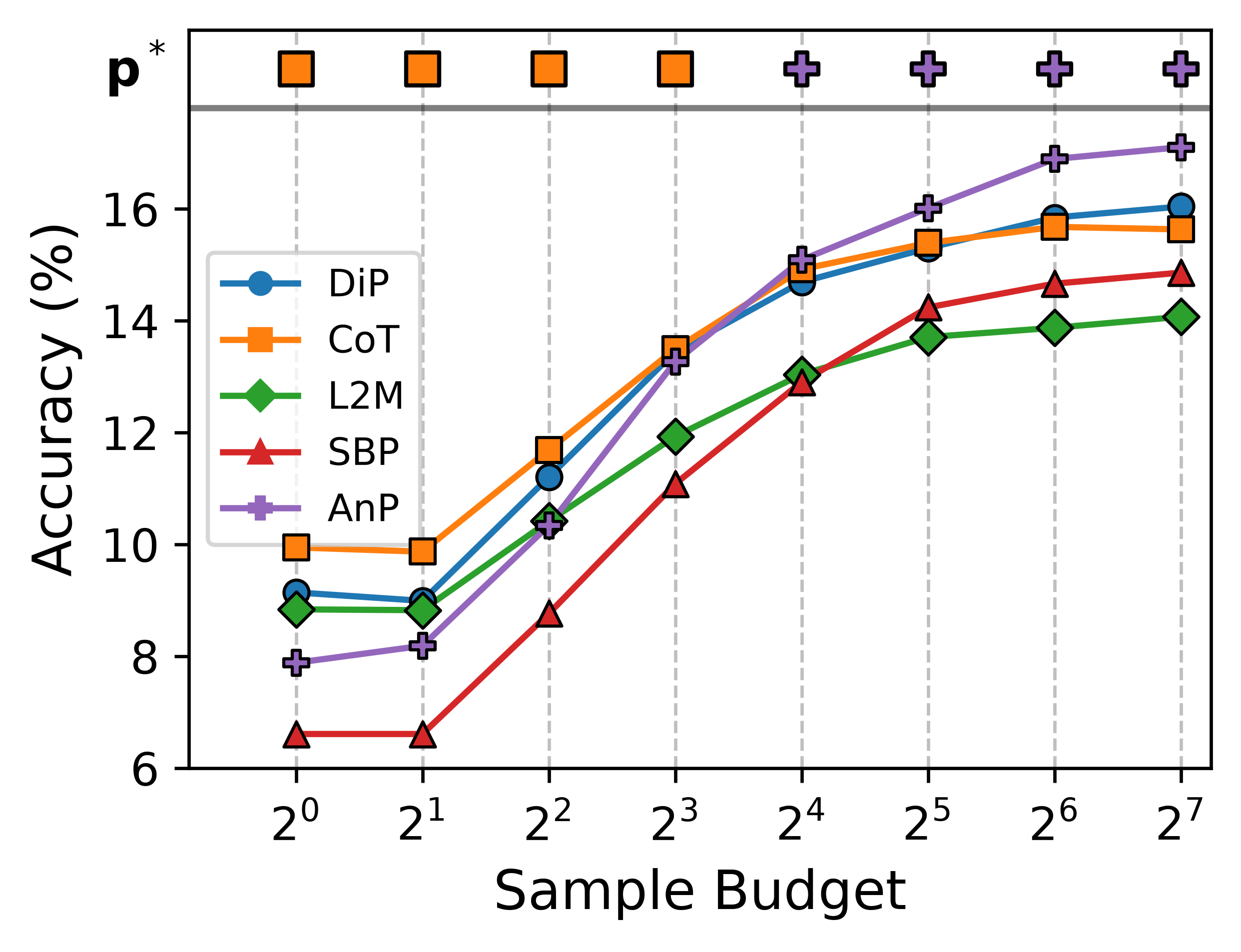}\\[-2mm]
            {\scriptsize (a)~LLaMA-3.2-1B-Instruct on GSM-Hard}
        \end{tabular}
        &
        \begin{tabular}{@{}c@{}}
            \includegraphics[width=0.45\columnwidth]{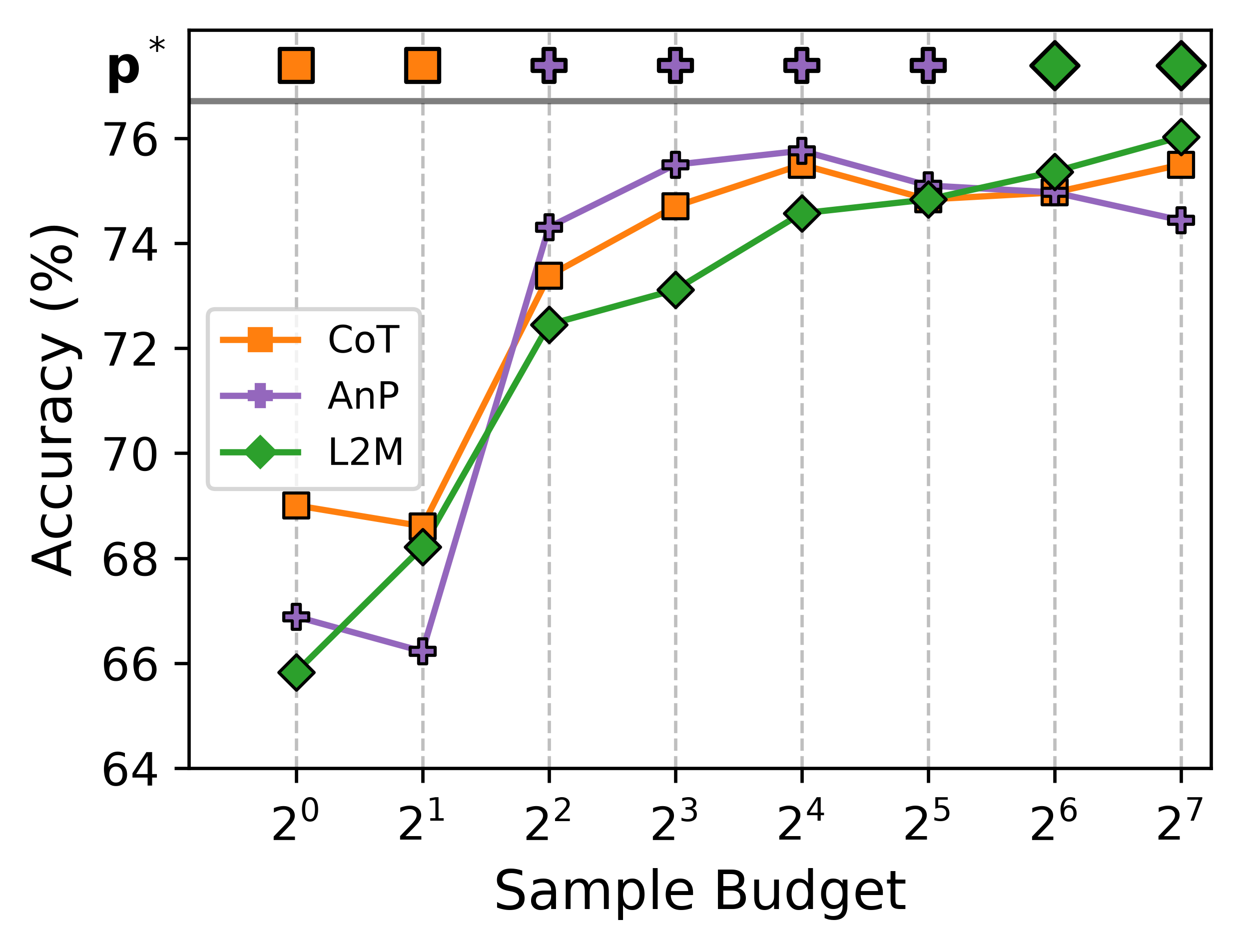}\\[-2mm]
            {\fontsize{6.8pt}{7.2pt}\selectfont (b)~GLM-4-9B-Chat on MMLU Physics}
        \end{tabular}
        \\\hline
        \begin{tabular}{@{}c@{}}
            \includegraphics[width=0.45\columnwidth]{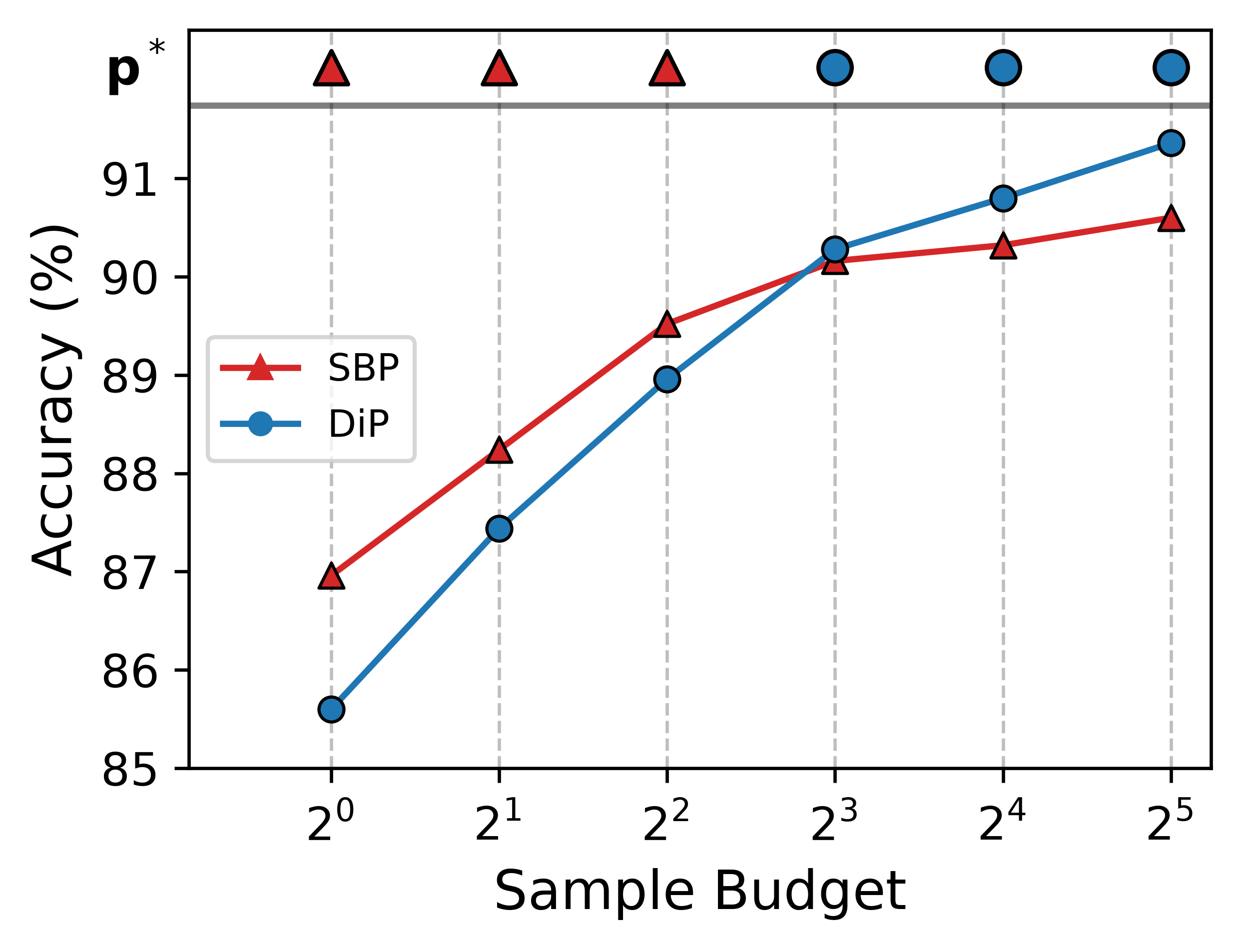}\\[-2mm]
            {\scriptsize (c)~GPT-5 on MATH-500}
        \end{tabular}
        &
        \begin{tabular}{@{}c@{}}
            \includegraphics[width=0.45\columnwidth]{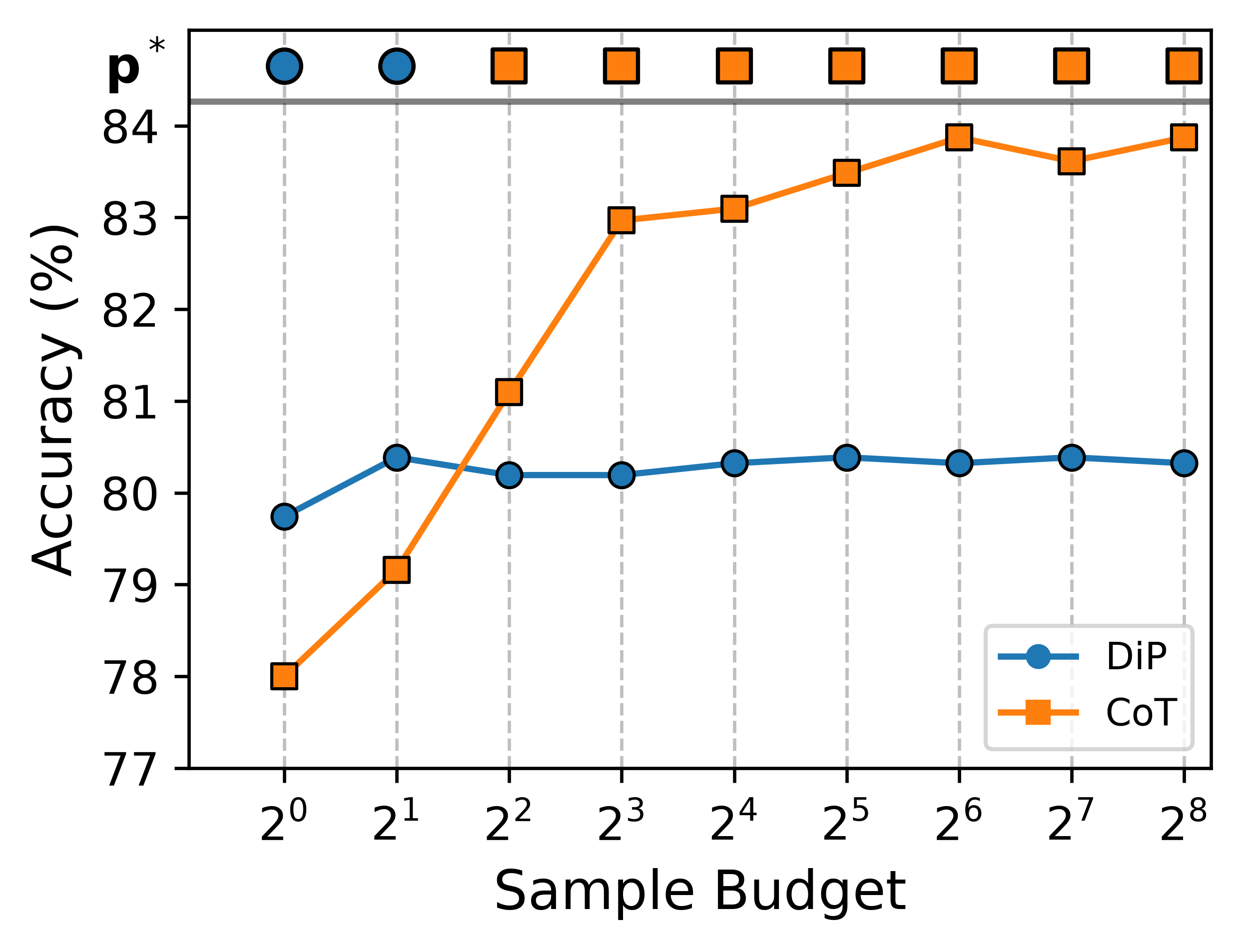}\\[-2mm]
            {\fontsize{6pt}{7.2pt}\selectfont (d)~LLaMA-3-8B-Instruct on MMLU Biology}
        \end{tabular}
    \end{tabular}
    \caption{Examples of the dynamic optimal prompting strategy $\prompt^{*}$ on LLMs. Within each panel, the model and sampling parameters are fixed.}
    \label{fig:llm prompt comparison}
\end{figure}

\begin{figure}[!t]
    \centering
    \setlength{\tabcolsep}{2pt}
    \renewcommand{\arraystretch}{1.0}
    \begin{tabular}{c|c}
        \begin{tabular}{@{}c@{}}
            \includegraphics[width=0.45\columnwidth]{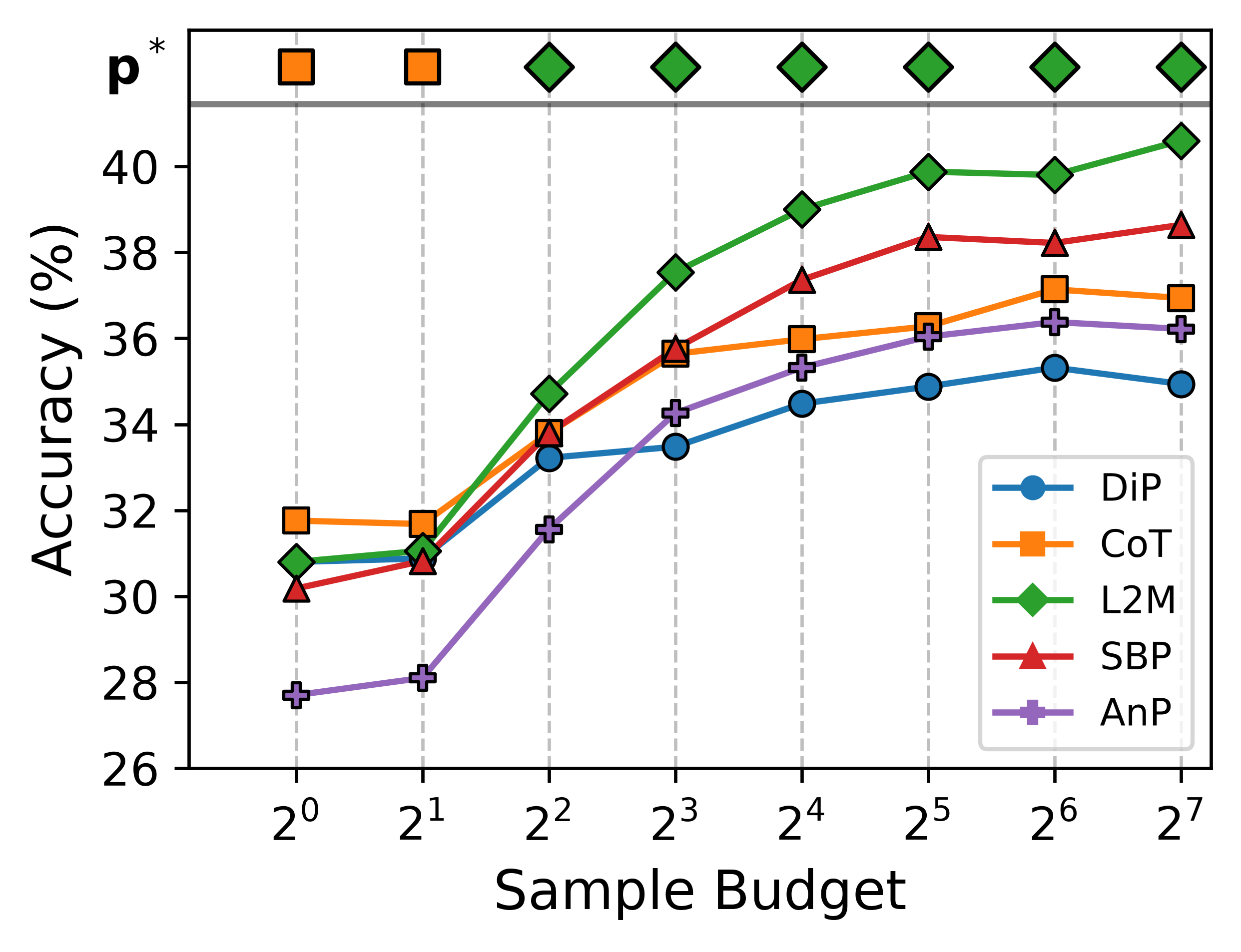}\\[-2mm]
            {\scriptsize (a)~InternVL3.5-2B-Instruct on MathVista}
        \end{tabular}
        &
        \begin{tabular}{@{}c@{}}
            \includegraphics[width=0.45\columnwidth]{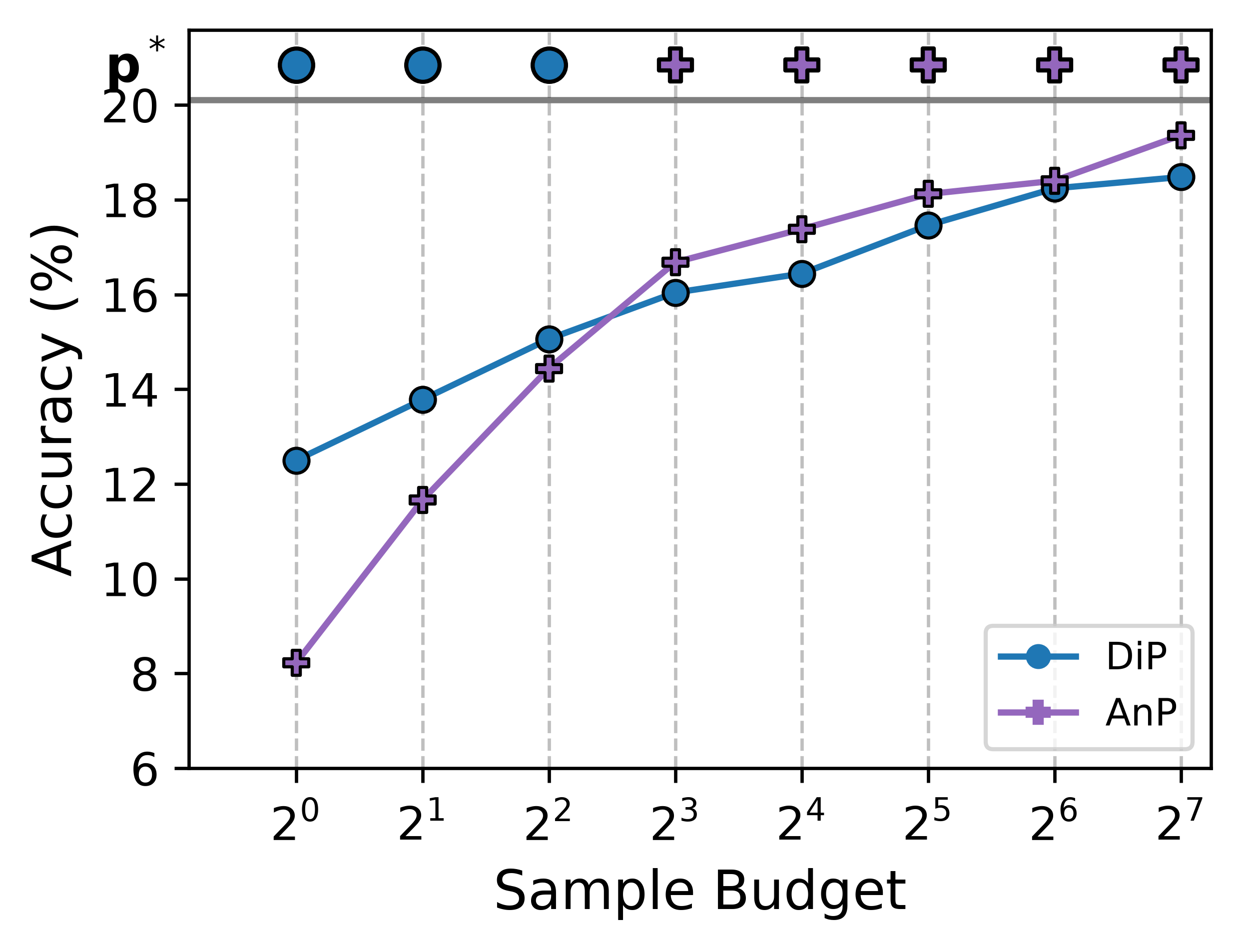}\\[-2mm]
            {\fontsize{5.5pt}{7.2pt}\selectfont (b)~LLaVA-OneVision-Qwen2-0.5B on MathVerse}
        \end{tabular}
        \\\hline
        \begin{tabular}{@{}c@{}}
            \includegraphics[width=0.45\columnwidth]{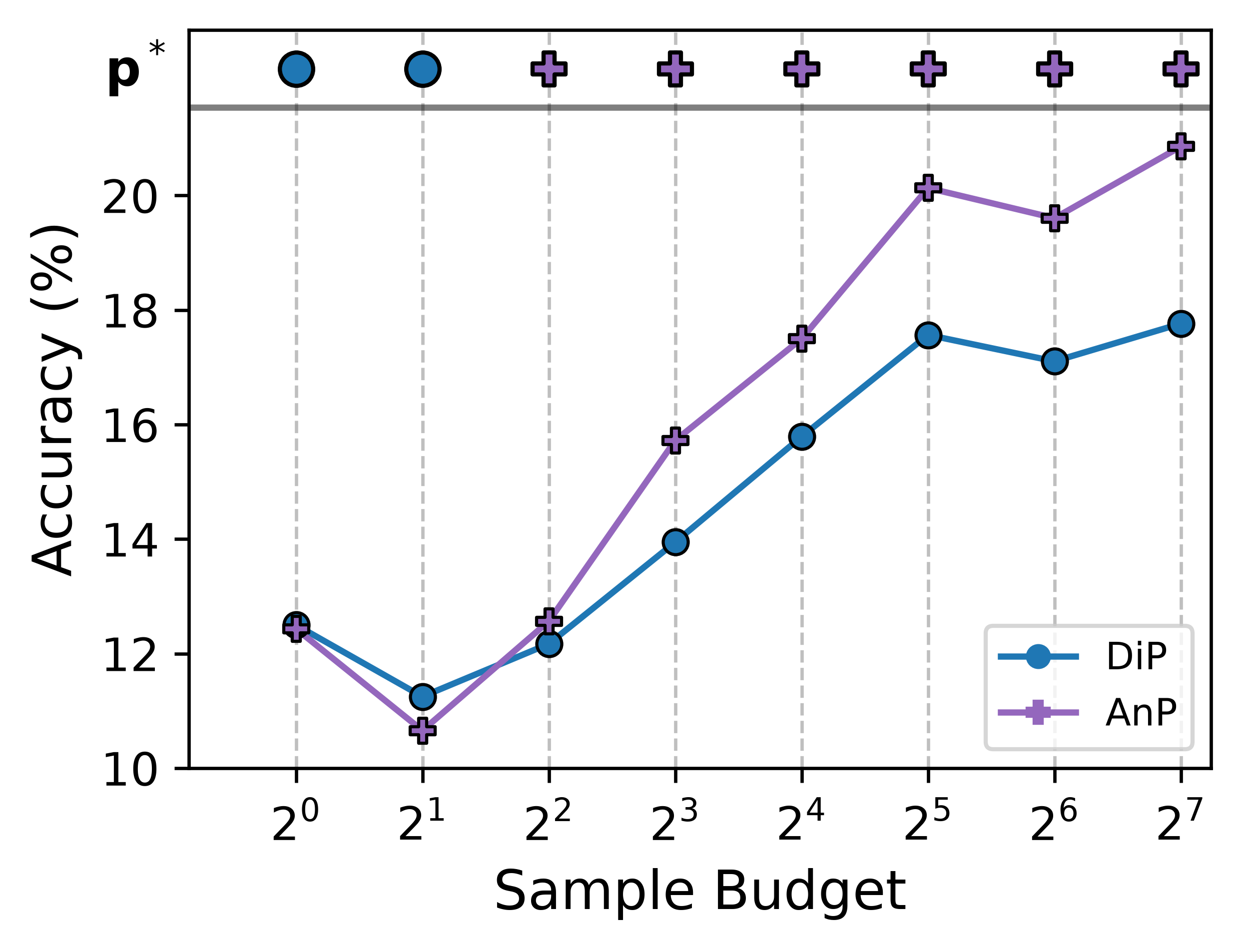}\\[-2mm]
            {\scriptsize (c)~Qwen3.5-2B on MathVision}
        \end{tabular}
        &
        \begin{tabular}{@{}c@{}}
            \includegraphics[width=0.45\columnwidth]{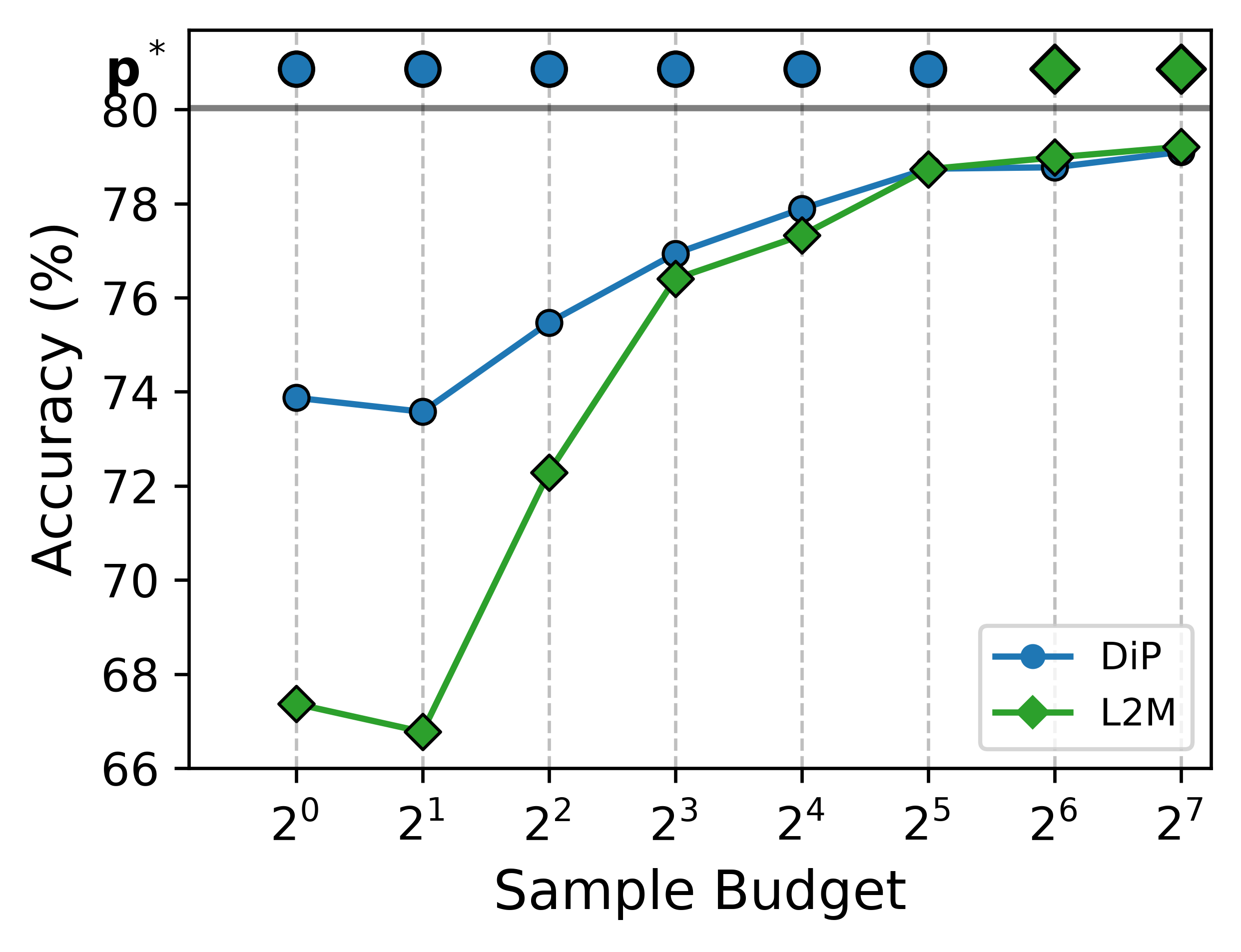}\\[-2mm]
            {\fontsize{6pt}{7.2pt}\selectfont (d)~Qwen2.5-VL-3B-Instruct on ScienceQA}
        \end{tabular}
    \end{tabular}
    \caption{Examples of the dynamic optimal prompting strategy $\prompt^{*}$ on MLLMs. Within each panel, the model and sampling parameters are fixed.}
    \label{fig:mllm prompt comparison}
\end{figure}

The optimal prompting strategy $\prompt^{*}$ can also change as the budget grows, even when the model and sampling parameters are fixed. A prompt that looks weaker at Pass@1 or with a few samples may scale better and overtake the initially stronger one. Figs.~\ref{fig:llm prompt comparison} and~\ref{fig:mllm prompt comparison} give some representative examples on LLMs and MLLMs, respectively. For LLaMA-3.2-1B-Instruct on GSM-Hard (Fig.~\ref{fig:llm prompt comparison}(a)), CoT leads up to $\numbersample=8$ and AnP leads from 16 to 128. For GLM-4-9B-Chat on MMLU Physics (Fig.~\ref{fig:llm prompt comparison}(b)), CoT is the best at $\numbersample\in\{1,2\}$, AnP at $\numbersample\in\{4,8,16,32\}$, and L2M at $\numbersample\in\{64,128\}$, so the best prompt changes twice. For InternVL3.5-2B-Instruct on MathVista (Fig.~\ref{fig:mllm prompt comparison}(a)), CoT leads at $\numbersample\in\{1,2\}$ and L2M leads from 4 to 128. Similarly, on MathVerse with LLaVA-OneVision-Qwen2-0.5B (Fig.~\ref{fig:mllm prompt comparison}(b)), DiP performs better than AnP at $\numbersample\in\{1,2,4\}$, but falls behind at larger sample budgets. These results display the majority voting dynamics on the optimal prompting strategy.

\subsubsection{Dynamic Optimal Sampling Parameters \texorpdfstring{$\parm^{*}$}{s*}}
\begin{figure}[!t]
    \centering
    \setlength{\tabcolsep}{2pt}
    \renewcommand{\arraystretch}{1.0}
    \begin{tabular}{cc}
        \begin{tabular}{@{}c@{}}
            \includegraphics[width=0.45\columnwidth]{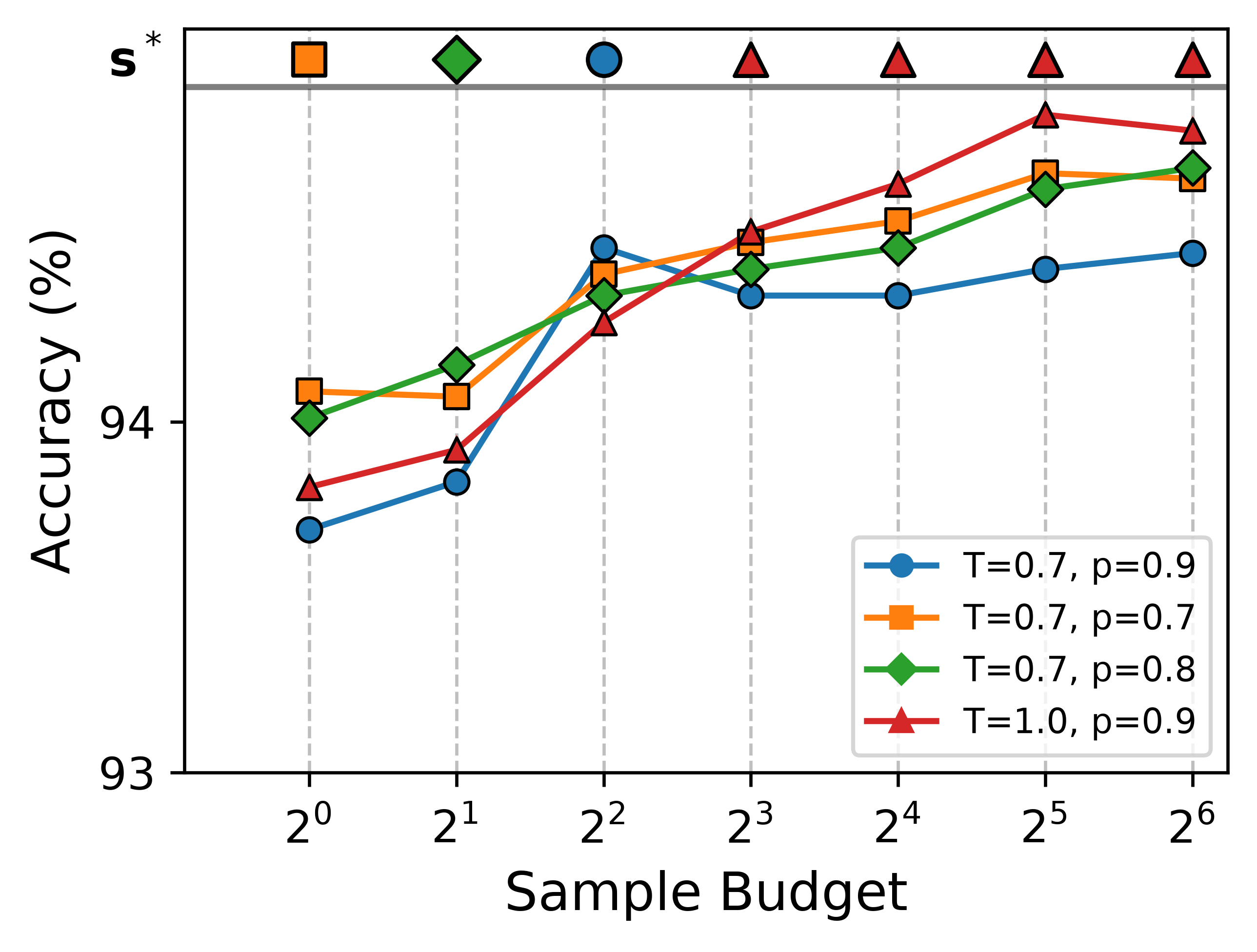 }\\[-2mm]
            {\scriptsize (a)~GSM8K}
        \end{tabular}
        &
        \begin{tabular}{@{}c@{}}
            \includegraphics[width=0.45\columnwidth]{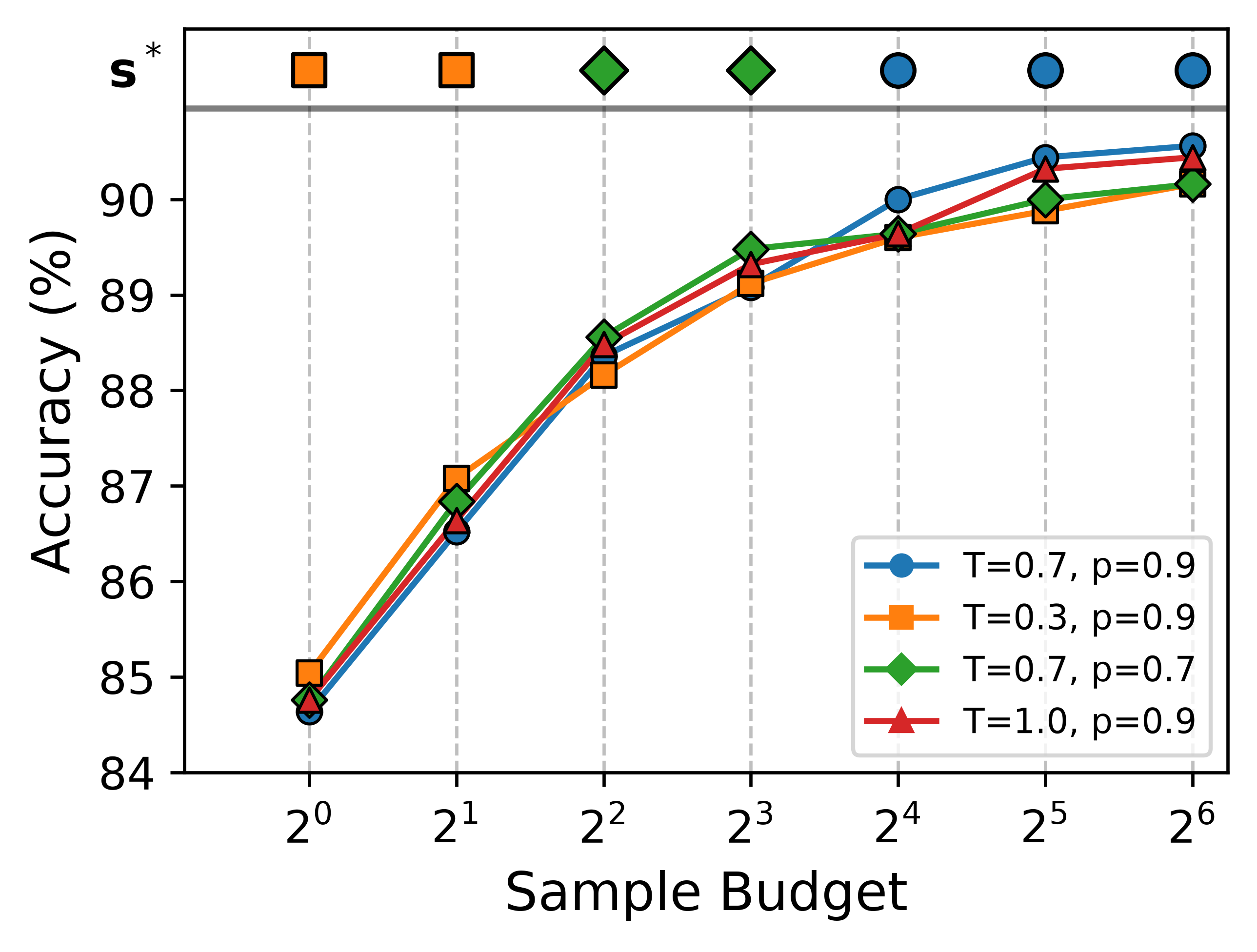}\\[-2mm]
            {\scriptsize (b)~MATH-500}
        \end{tabular}
    \end{tabular}
    \caption{Examples of the dynamic optimal sampling parameters $\parm^{*}$ for Qwen3-4B-Instruct on (a)~GSM8K and (b)~MATH-500. $T$ denotes the temperature and $p$ the top-$p$ threshold.}
    \label{fig:llm parms comparison}
\end{figure}

\begin{figure}[!t]
    \centering
    \setlength{\tabcolsep}{2pt}
    \renewcommand{\arraystretch}{1.0}
    \begin{tabular}{cc}
        \begin{tabular}{@{}c@{}}
            \includegraphics[width=0.45\columnwidth]{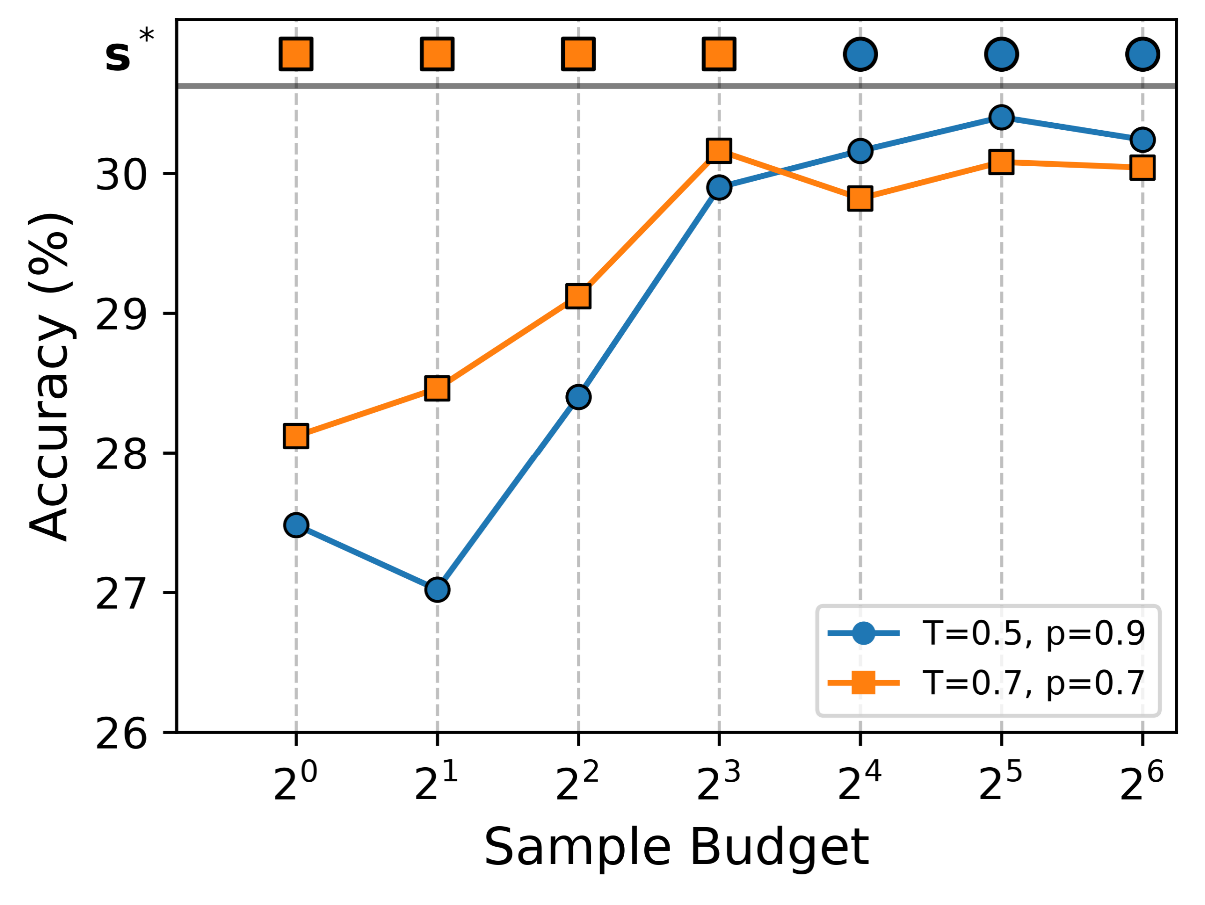}\\[-2mm]
            {\scriptsize (a)~Using DiP on MathVista}
        \end{tabular}
        &
        \begin{tabular}{@{}c@{}}
            \includegraphics[width=0.45\columnwidth]{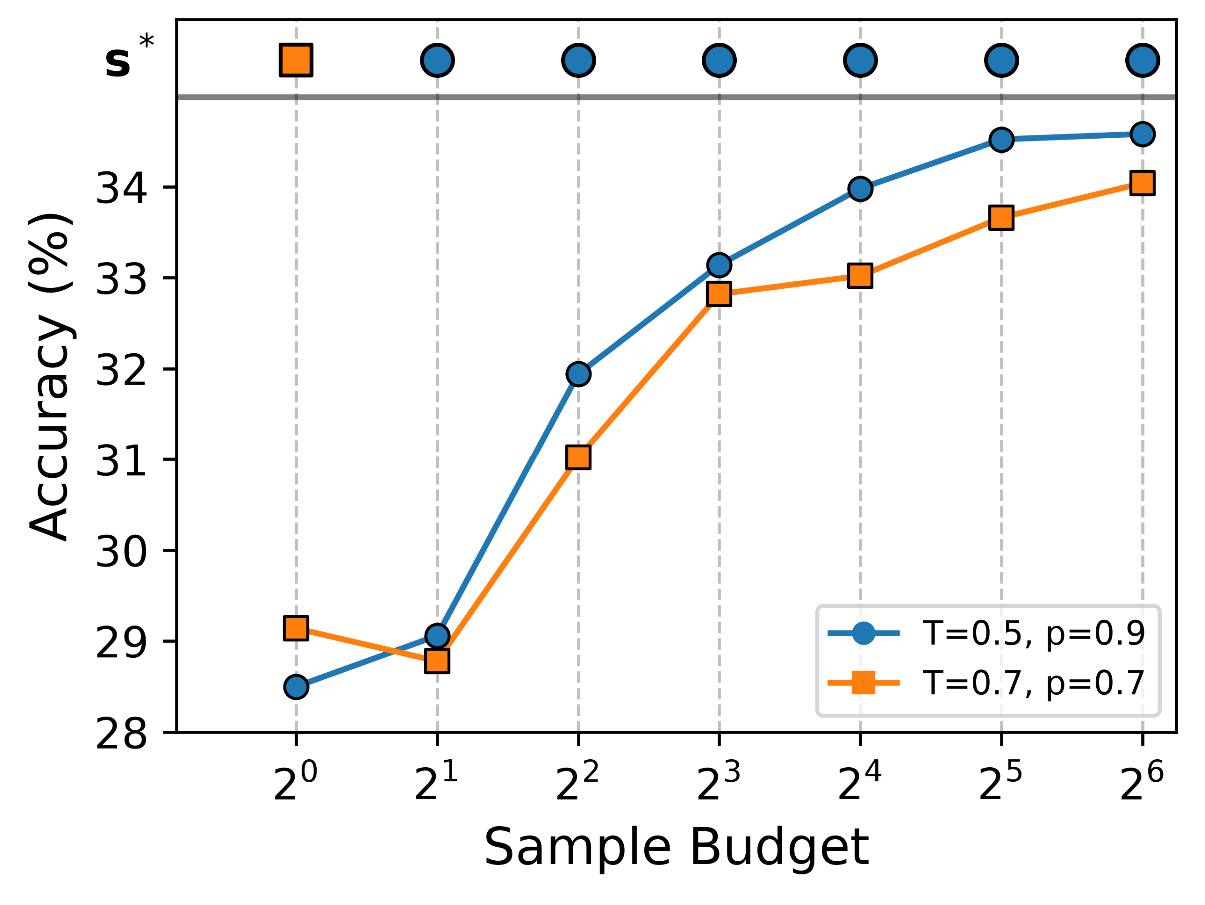}\\[-2mm]
            {\scriptsize (b)~Using CoT on MathVista}
        \end{tabular}
    \end{tabular}
    \caption{Examples of the dynamic optimal sampling parameters $\parm^{*}$ for Qwen2.5-VL-3B-Instruct on MathVista with (a)~DiP and (b)~CoT.}
    \label{fig:mllm parms comparison}
\end{figure}

The optimal sampling parameters $\parm^{*}$ also change with the budget, as shown in Figs.~\ref{fig:llm parms comparison} and~\ref{fig:mllm parms comparison}. For Qwen3-4B-Instruct on MATH-500 (Fig.~\ref{fig:llm parms comparison}(b)), the setting $(T,p)=(0.3,0.9)$ is the best at $\numbersample\in\{1,2\}$, $(0.7,0.7)$ at $\numbersample\in\{4,8\}$, and $(0.7,0.9)$ at $\numbersample\in\{16,32,64\}$. For Qwen2.5-VL-3B-Instruct with DiP on MathVista (Fig.~\ref{fig:mllm parms comparison}(a)), $(0.7,0.7)$ leads up to $\numbersample=8$ and $(0.5,0.9)$ leads from 16 to 64, whereas with CoT on the same benchmark (Fig.~\ref{fig:mllm parms comparison}(b)), $(0.5,0.9)$ already leads from $\numbersample=2$. This suggests that sampling parameters affect not only response diversity but also the answer distributions aggregated by majority voting. A configuration that performs poorly under a small sample budget may surpass initially stronger configurations as the sample budget increases. Therefore, it should not be assumed that the optimal setting identified with only a few samples remains optimal across different sample budgets.

\subsection{Experiments on Dynamic Scaling Performance Curves}
\begin{figure}[!t]
    \centering
    \setlength{\tabcolsep}{2pt}
    \renewcommand{\arraystretch}{1.0}
    \begin{tabular}{cc}
        \begin{tabular}{@{}c@{}}
            \includegraphics[width=0.45\columnwidth]{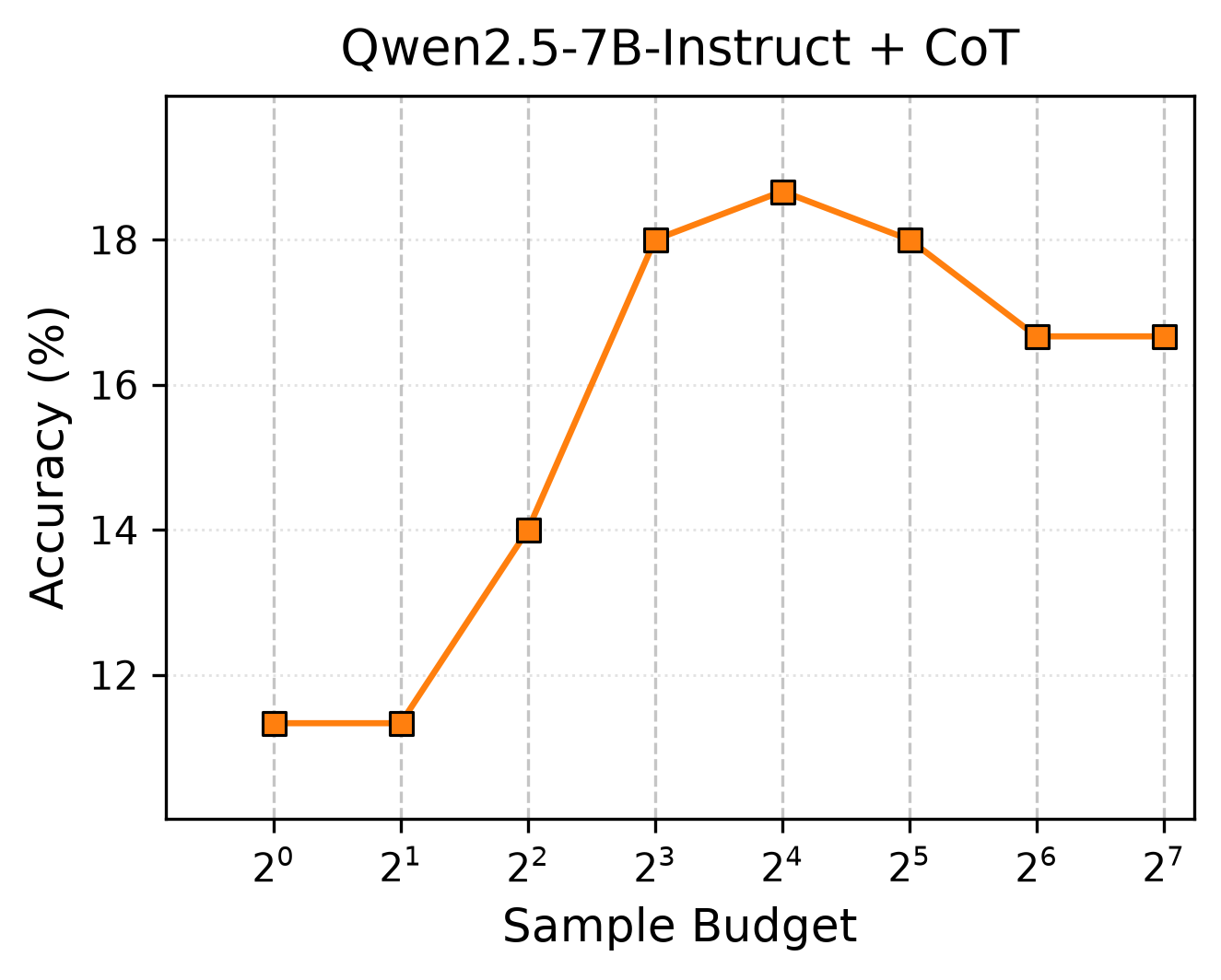}\\[-2mm]
        {\scriptsize (a)~Qwen2.5-7B-Instruct with CoT}
        \end{tabular}
        &
        \begin{tabular}{@{}c@{}}
            \includegraphics[width=0.45\columnwidth]{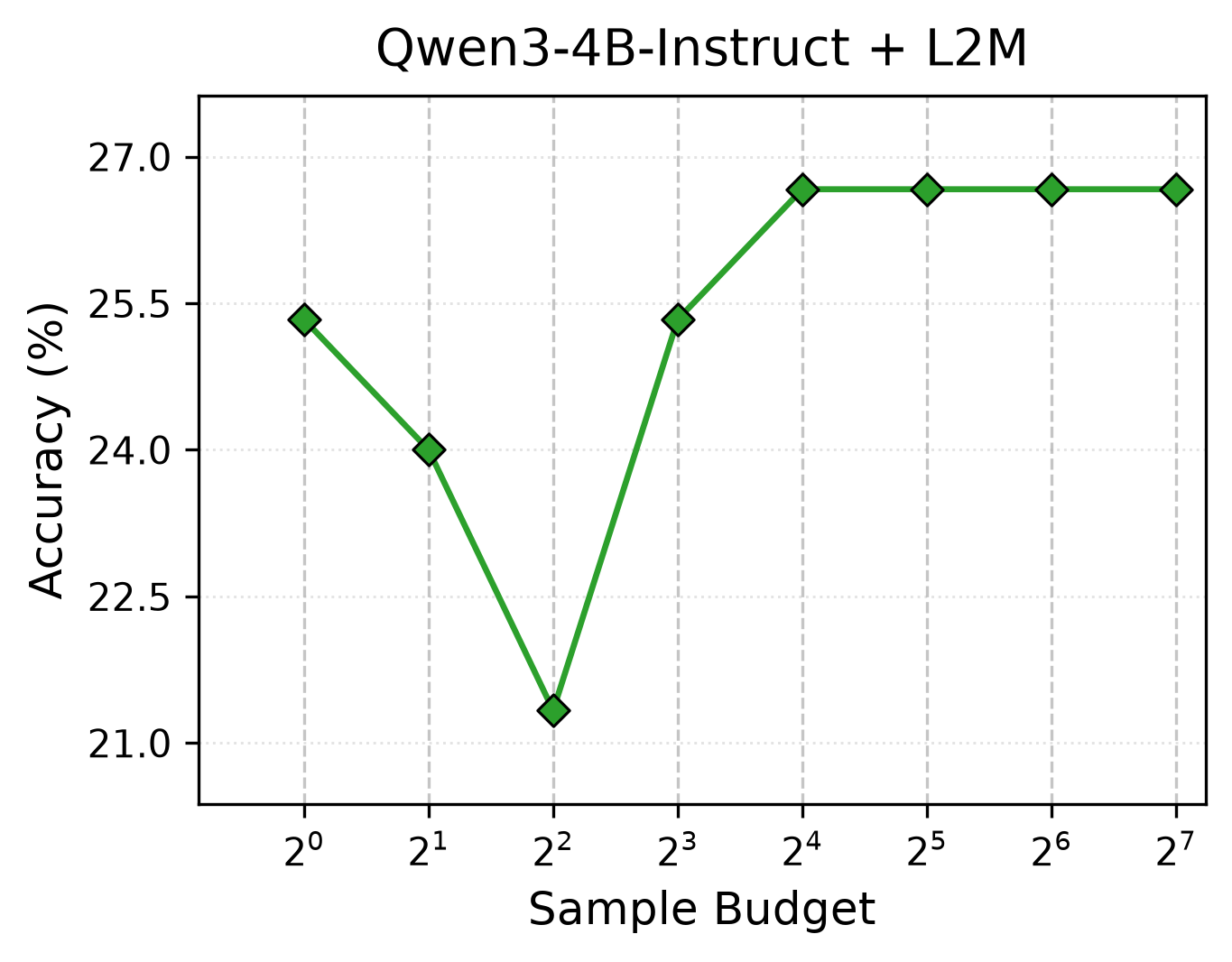}\\[-2mm]
        {\scriptsize (b)~Qwen3-4B-Instruct with L2M}
        \end{tabular}
    \end{tabular}
    \caption{Majority voting accuracy on AIME 2024 with temperature $0.7$ and top-$p$ threshold $0.9$. (a)~Qwen2.5-7B-Instruct with CoT peaks at $\numbersample=16$ and then declines, whereas (b)~Qwen3-4B-Instruct with L2M first declines and then recovers.}
    \label{fig:llm local performance}
\end{figure}

\begin{figure}[!t]
    \centering
    \setlength{\tabcolsep}{2pt}
    \renewcommand{\arraystretch}{1.0}
    \begin{tabular}{cc}
        \begin{tabular}{@{}c@{}}
            \includegraphics[width=0.45\columnwidth]{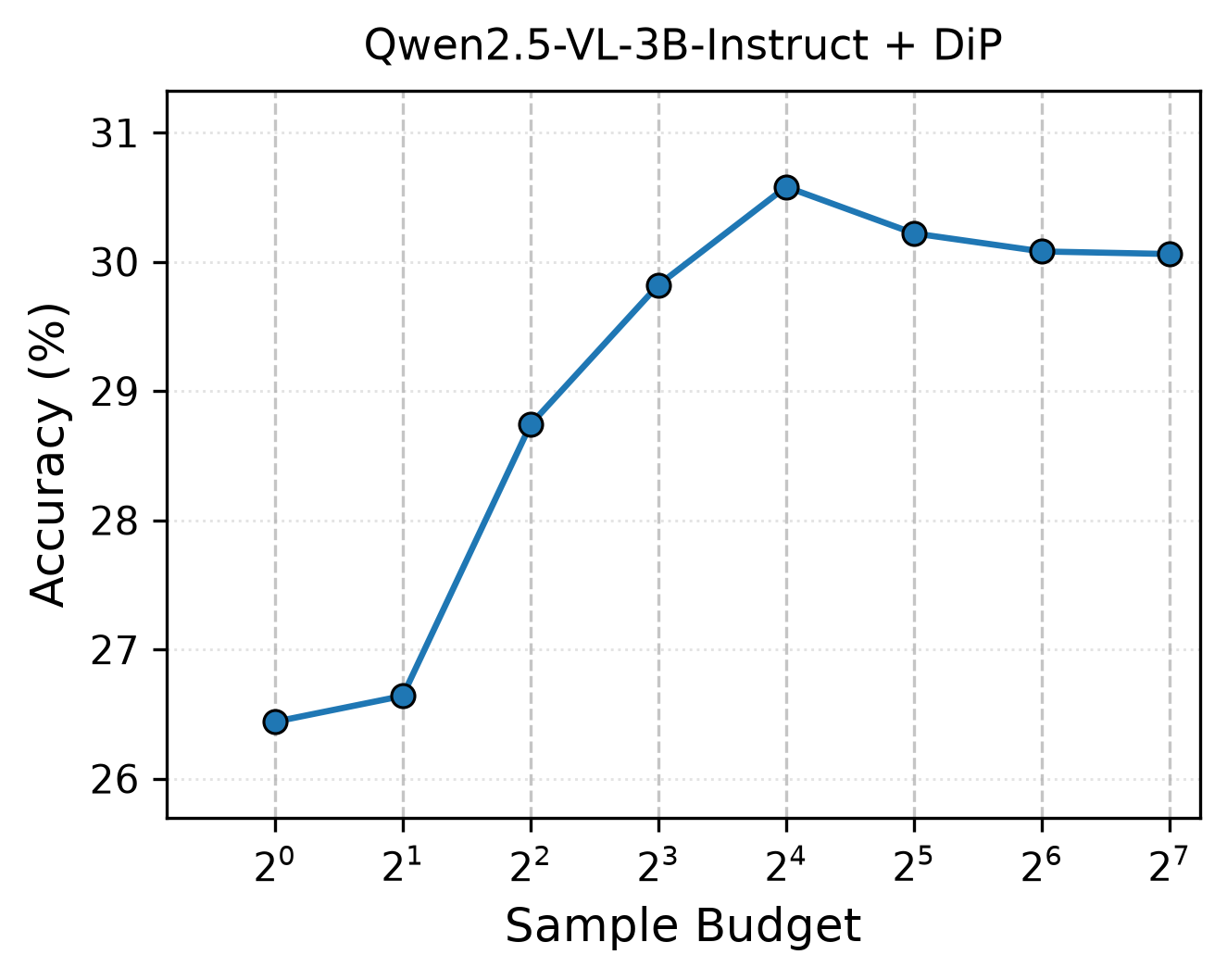}\\[-2mm]
            {\scriptsize (a)~MathVista}
        \end{tabular}
        &
        \begin{tabular}{@{}c@{}}
            \includegraphics[width=0.45\columnwidth]{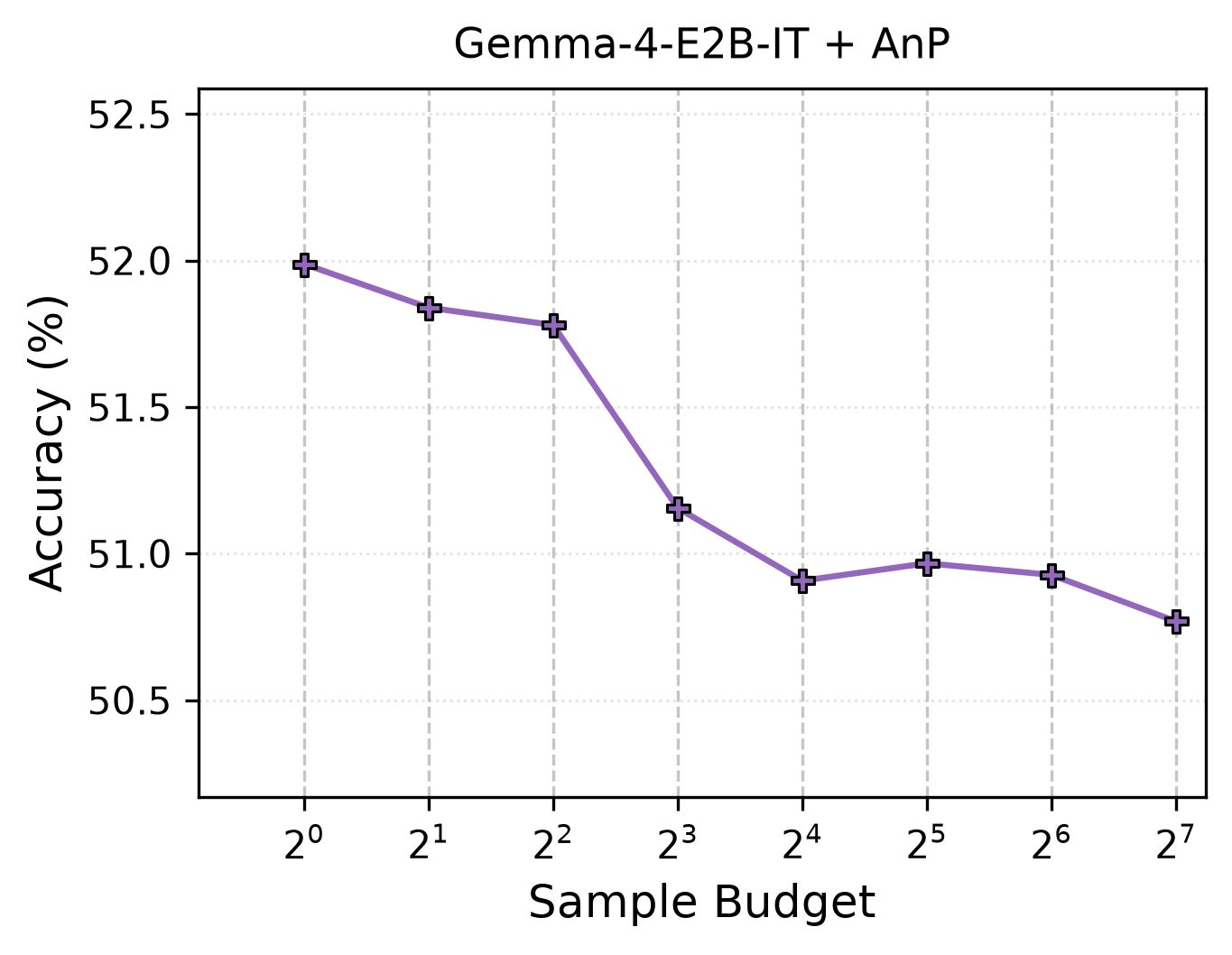}\\[-2mm]
            {\scriptsize (b)~ScienceQA}
        \end{tabular}
    \end{tabular}
    \caption{Majority voting accuracy of two MLLM configurations with temperature $0.7$ and top-$p$ threshold $0.9$. (a)~Qwen2.5-VL-3B-Instruct with DiP peaks at $\numbersample=16$, and (b)~Gemma-4-E2B-IT with AnP declines overall with a small intermediate rebound.}
    \label{fig:mllm local performance}
\end{figure}

We observe a second counterintuitive phenomenon: for a fixed configuration, more samples do not always bring higher accuracy. The performance curve may first increase and then decrease, first decrease and then recover, decline overall, or fluctuate repeatedly as the sample budget grows. In Fig.~\ref{fig:llm local performance}(a), Qwen2.5-7B-Instruct with CoT reaches its best accuracy at $\numbersample=16$ and then declines. Qwen3-4B-Instruct with L2M in Fig.~\ref{fig:llm local performance}(b) behaves in the opposite way. Its accuracy drops up to $\numbersample=4$, recovers by $\numbersample=16$, and then stays level. In Fig.~\ref{fig:mllm local performance}, Qwen2.5-VL-3B-Instruct with DiP also peaks at $\numbersample=16$ (panel~(a)), and Gemma-4-E2B-IT with AnP declines overall with a small rebound in the middle (panel~(b)). These examples show that increasing the sample budget can improve, preserve, or reduce voting accuracy. 

\section{Theoretical Analysis}
\label{sec:analysis}

\begin{figure*}[!t]
    \centering
    \includegraphics[width=0.92\linewidth]{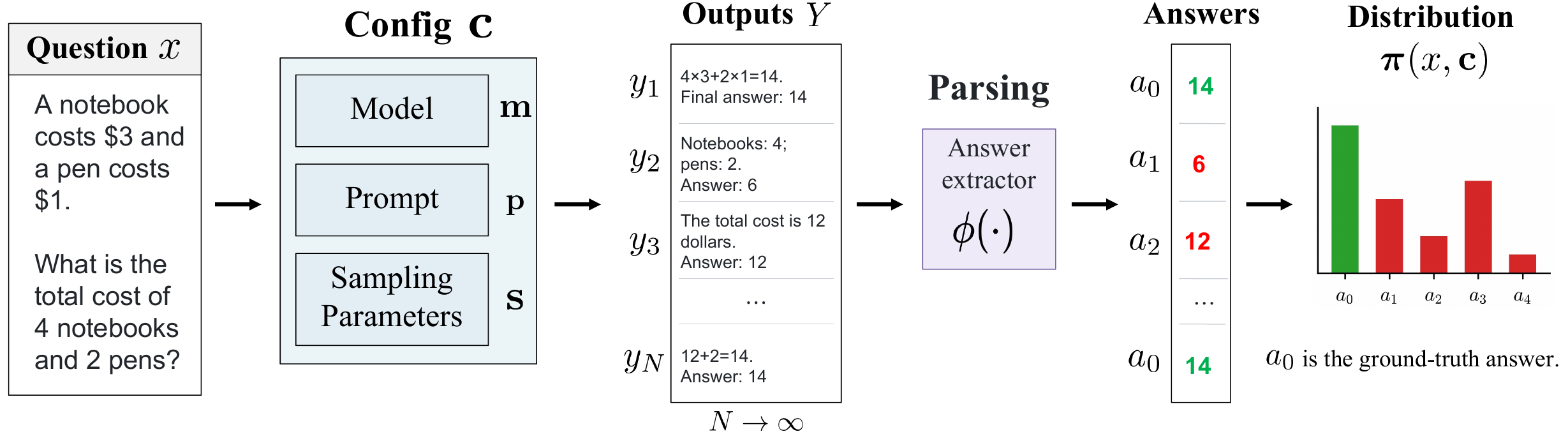}
    \caption{From a question $x$ and a configuration $\config$ to an answer distribution $\bpi(x,\config)$. The configuration $\config=(\model,\prompt,\parm)$ specifies the model, the prompt, and the sampling parameters. Applying the extractor $\extractor$ to the generated outputs yields categorical answers with population distribution $\bpi(x,\config)$, where $a_0$ is the ground-truth answer. Generating a response from the model to extract its answer is equivalent to drawing a sample from the discrete distribution $\bpi(x,\config)$.}
    \label{fig analysis1}
\end{figure*}

\begin{figure*}[!t]
    \centering
    \includegraphics[width=0.92\linewidth]{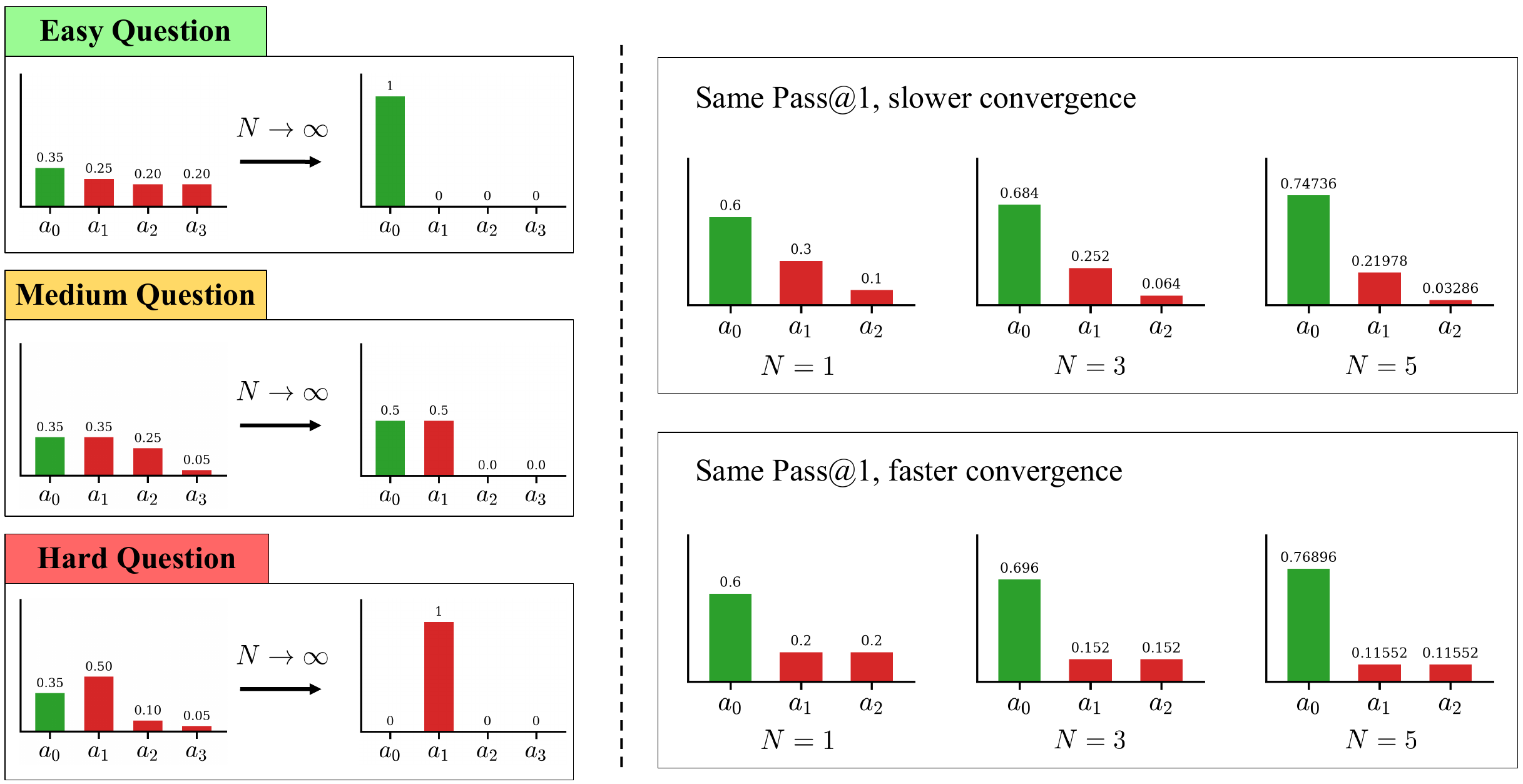}
    \caption{Question difficulty determines the scaling direction, while the distribution of erroneous answers governs the convergence speed. \textit{Left:} the position of the correct answer in the population distribution determines the easy, medium, and hard regimes of Definition~\ref{def:question-difficulty}. The examples show a unique correct mode, two tied modes that include the correct answer, and a unique erroneous mode, with limiting accuracies $1$, $1/2$, and $0$. In general, easy and medium questions exhibit an upward scaling direction, while hard questions show a downward trend. \textit{Right:} the bars give the distribution of the answer selected by voting at $\numbersample=1,3,5$ under uniform tie-breaking. Both configurations have Pass@1 equal to $0.6$. Redistributing the erroneous probabilities from $(0.3,0.1)$ to $(0.2,0.2)$ raises accuracy from $0.684$ to $0.696$ at $\numbersample=3$ and from $0.74736$ to $0.76896$ at $\numbersample=5$, showing that a flatter distribution over erroneous answers leads to faster scaling. Theorem~\ref{thm:schur_concavity} formalizes this finite-budget ordering, and Theorem~\ref{thm:scaling-rates} quantifies the asymptotic speed through the convergence rate.}
    \label{fig analysis2}
\end{figure*}

The experiments in Section~\ref{sec:experiments} show that the best configuration can change with the sample budget and that more samples can even lower the accuracy. In this section, we explain both effects from a probability-theoretic perspective. As shown in Fig.~\ref{fig analysis1}, given a fixed configuration, the model-generated answers can be formalized as a discrete probability distribution. Fig.~\ref{fig analysis2} shows that two properties of the answer distribution govern majority voting scaling: 1) the relative probability of the correct answer determines the long-run direction of scaling, and 2) the distribution of erroneous answers determines the rate at which the performance approaches its limit as the sample budget increases. In the following, we first formalize majority voting under categorical sampling in Section~\ref{subsec:prob-formulation} and define the easy, medium, and hard question regimes in Section~\ref{sec:modal-alignment}. Next, we establish the limiting accuracy and scaling direction in Section~\ref{subsec:limiting-accuracy}, and derive the exponential convergence rates and dataset slopes in Section~\ref{sec:information-projections}. We then analyze how the dispersion of erroneous answers governs the voting accuracy in Section~\ref{subsec:error-majorization}, and characterize direction changes of dataset-level performance curves in Section~\ref{subsec:direction-changes}. Finally, we present concrete examples in Section~\ref{subsec:worked-example} to intuitively illustrate these theorems. All proofs are given in Appendices~\ref*{app:geometry-proofs} and~\ref*{app:shape-proofs}.

\subsection{Probabilistic Formulation of Majority Voting}
\label{subsec:prob-formulation}
Fix a question $x$ and a configuration $\config$. The extractor induces a finite answer alphabet $\mathcal A(x,\config)=\{a_0,a_1,\ldots,a_K|K\in\mathbb{Z}_{\geq 0} \}$, where $a_0=\answer^*(x)$ is the ground-truth answer and is included even when its probability is zero. The alphabet is finite because the token vocabulary is finite and the output length is bounded, although it may be far too large to enumerate. Let
\begin{equation*}
    \pi_j(x,\config)=\Prob\{\extractor(\outputy)=a_j\mid x,\config\},\qquad \sum_{j=0}^{K}\pi_j(x,\config)=1,
\end{equation*}
and the answer distribution for $(x,\config)$ on all answers is
\begin{equation*}
\!\!\!\boldsymbol{\pi}(x,\config)\!=\!\{\answer_0\!\!:\pi_0(x,\config), \answer_1\!\!:\pi_1(x,\config),\dots,\answer_K\!\!:\pi_K(x,\config)\}.
\end{equation*}
We omit $(x,\config)$ from $\pi_j(x,\config)$ below for brevity. For ease of unification, we allow $\pi_j=0$ for some impossible answers.
Majority voting can then be formalized as $\numbersample$ independent draws from this finite categorical distribution. Let $J_t$ denote the answer index obtained from the $t$-th generation:
\begin{equation*}
    J_t
    \overset{\mathrm{i.i.d.}}{\sim}
    \operatorname{Categorical}
    (\answerprob_0,\answerprob_1,\ldots,\answerprob_K),
    \qquad t=1,\ldots,\numbersample,
\end{equation*}
where $J_t=j$ means that the extracted answer is $\answer_j$. The occurrence count of each answer is
\begin{equation*}
    Z_j^{(\numbersample)}
    =
    \sum_{t=1}^{\numbersample}
    \mathbb{I}(J_t=j),
    \qquad j=0,\ldots,K.
\end{equation*}
Therefore, the joint occurrence vector
\begin{equation*}
    \mathbf{Z}^{(\numbersample)}
    =
    \left(
        Z_0^{(\numbersample)},\ldots,Z_K^{(\numbersample)}
    \right)
\end{equation*}
follows a multinomial distribution:
\begin{equation*}
    \mathbf{Z}^{(\numbersample)}
    \sim
    \operatorname{Multinomial}
    \left(
        \numbersample;
        \answerprob_0,\ldots,\answerprob_K
    \right).
\end{equation*}
For a realization $\mathbf{z}=(z_0,\ldots,z_K)\in\mathbb{N}_0^{K+1}$ satisfying $\sum_{j=0}^{K}z_j=\numbersample$, its probability is
\begin{equation}
    \Pr\left(
        \mathbf{Z}^{(\numbersample)}=\mathbf{z}
    \right)
    =
    \frac{\numbersample!}
    {\prod_{j=0}^{K}z_j!}
    \prod_{j=0}^{K}\answerprob_j^{z_j}.
\end{equation}
Define the set of maximizers and the tie-aware correctness payoff by
\begin{equation}
    \mathcal W(\bz)=\argmax_{0\le j\le K}z_j,\qquad
    h(\bz)=\frac{\ind\{0\in\mathcal W(\bz)\}}{|\mathcal W(\bz)|}.
    \label{equation: M(z)}
\end{equation}
The payoff $h$ already accounts for uniform tie-breaking, since a tie among $|\mathcal W(\bz)|$ answers that includes the correct one is resolved correctly with probability $1/|\mathcal W(\bz)|$. The question-level voting accuracy is therefore
\begin{equation*}
    \begin{split}
    g(x,\config,\numbersample)&=\E_{\bpi}[h(\bZ)]\\
    &=\sum_{\substack{\bz\in\mathbb N_0^{K+1}\\ \sum_j z_j=\numbersample}}
    \frac{\numbersample!}{\prod_j z_j!}\prod_{j=0}^{K}\pi_j^{z_j}\,h(\bz),
    \end{split}
\end{equation*}
with the convention $0^0=1$, and the dataset-level accuracy in \eqref{eq:F-definition} is the average
\begin{equation}
    \functionone(\config,\numbersample)=\frac{1}{|\dataset|}\sum_{x\in\dataset}g(x,\config,\numbersample).
    \label{eq:dataset_accuracy_decomposition}
\end{equation}
Below, we first study how voting behaves on a single question, and then look at what happens when questions of different difficulty are averaged on the whole dataset.

\subsection{Question Difficulty}
\label{sec:modal-alignment}
For a fixed question $x$ and configuration $\config$, we abbreviate the accuracy by $g_{\numbersample}(\bpi)$ and write
\begin{equation*}
    \begin{split}
    q&=\max_{1\le j\le K}\pi_j,\qquad \Delta=\pi_0-q,\\
    \mathcal T&=\argmax_{0\le j\le K}\pi_j,\qquad r=|\mathcal T|,
    \end{split}
\end{equation*}
with the convention $q=0$ when $K=0$. Here $q$ is the probability of the strongest erroneous answer, $\Delta$ is the margin of the correct answer over it, and $\mathcal T$ is the set of population modes, \ie, the most probable answers. We also call the erroneous answers the rivals of the correct answer.

\begin{definition}[Configuration-dependent question difficulty]
\label{def:question-difficulty}
A question $x$ is \emph{easy} under $\config$ when $\Delta>0$, \emph{medium} when $\Delta=0$, and \emph{hard} when $\Delta<0$:
\begin{equation*}
    \operatorname{Diff}(x,\config)=
    \begin{cases}
        \mathrm{easy}, & \pi_0>q,\\
        \mathrm{medium}, & \pi_0=q,\\
        \mathrm{hard}, & \pi_0<q.
    \end{cases}
\end{equation*}
\end{definition}

On an easy question, the correct answer is the unique population mode. On a medium question, it shares the maximum probability with $r-1\ge1$ erroneous answers. On a hard question, some erroneous answers are strictly more probable than the correct one. For example, in the left part of Fig.~\ref{fig analysis2}, the distributions all have Pass@1 equal to $0.35$, but they correspond to an easy, medium, and hard question.

\subsection{Limiting Accuracy and Scaling Direction}
\label{subsec:limiting-accuracy}

\begin{lemma}[One-sample increment]
\label{lem:increment}
For every $\bpi$ and every $\numbersample\ge1$, with $\bZ\sim\Mult(\numbersample,\bpi)$,
\begin{equation}
    g_{\numbersample+1}(\bpi)-g_{\numbersample}(\bpi)
    =\E_{\bpi}\Biggl[h(\bZ)\sum_{j\in\mathcal W(\bZ)\setminus\{0\}}(\pi_0-\pi_j)\Biggr].
    \label{eq:general-increment}
\end{equation}
\end{lemma}

In \eqref{eq:general-increment}, only the count vectors in which the correct answer ties for the lead contribute, and each erroneous answer $j$ in the tie contributes with the sign of $\pi_0-\pi_j$. From this, we obtain the following limits and monotonicity properties.

\begin{theorem}[Limiting accuracy and scaling direction]
\label{thm:modal-alignment}
For every finite answer distribution $\bpi$,
\begin{equation}
    \lim_{\numbersample\to\infty}g_{\numbersample}(\bpi)=\frac{\ind\{0\in\mathcal T\}}{r}.
    \label{eq:modal-limit}
\end{equation}
If $0\in\mathcal T$, then $g_{\numbersample+1}(\bpi)\ge g_{\numbersample}(\bpi)$ for every $\numbersample\ge1$, \ie, the scaling direction is upward. If $K\ge1$ and $\pi_0\le\min_{1\le j\le K}\pi_j$, then $g_{\numbersample+1}(\bpi)\le g_{\numbersample}(\bpi)$ for every $\numbersample\ge1$, \ie, the scaling direction is downward.
\end{theorem}

By Theorem~\ref{thm:modal-alignment}, easy and medium questions converge monotonically to $1$ and to $1/r$, respectively, while hard questions converge to zero, and the decline is monotone when the correct answer is the least probable one. If a hard question has erroneous answers both more and less probable than the correct one, the signs in \eqref{eq:general-increment} can differ, and the accuracy can rise at small budgets before it falls. For example, $\bpi=(0.35,0.45,0.20)$ gives $g_3=0.34475$ and $g_4=0.34790$ (Appendix~\ref*{app:geometry-proofs}), although its accuracy still tends to zero. Theorem~\ref{thm:scaling-rates} below gives the speed of the eventual decline.

Let $\mathcal D_+(\config)$, $\mathcal D_0(\config)$, and $\mathcal D_-(\config)$ be the easy, medium, and hard subsets of a finite benchmark $\dataset$ under $\config$. Averaging \eqref{eq:modal-limit} over the benchmark gives the ceiling performance
\begin{equation}
    \functionone_\infty(\config)
    =\frac{|\mathcal D_+(\config)|+\sum_{x\in\mathcal D_0(\config)}r(x,\config)^{-1}}{|\dataset|}.
    \label{eq:configuration_limit}
\end{equation}
Here, the asymptotic ceiling refers to the limiting voting accuracy of the whole dataset rather than an upper bound at every finite sample budget. The ceiling only counts the questions on which the correct answer is the most probable answer. A configuration with a lower Pass@1 can have a higher ceiling if it makes the correct answer the most probable one on more questions. Since $\functionone(\config,\numbersample)\to\functionone_\infty(\config)$, a configuration with a higher ceiling must overtake one with a lower ceiling once the budget is large enough, whatever their Pass@1 accuracy. Section~\ref{subsec:ceiling} shows that this is what happens in our experiments.

\subsection{Convergence Rates and Dataset Slopes}
\label{sec:information-projections}
The ceiling gives the endpoint of a curve. Now we study how fast the curve approaches its limit. 

\subsubsection{For a Single Question}\mbox{}\\
We measure the remaining gap by the distance to the limit classified by the question difficulty as
\begin{equation}
    \varepsilon_{\numbersample}(\bpi)=\bigl|g_{\numbersample}(\bpi)-g_\infty(\bpi)\bigr|=
    \begin{cases}
        1-g_{\numbersample}(\bpi), & \text{easy},\\
        1/r-g_{\numbersample}(\bpi), & \text{medium},\\
        g_{\numbersample}(\bpi), & \text{hard}.
    \end{cases}
    \label{eq:distance-to-limit}
\end{equation}
On an easy question, $\varepsilon_{\numbersample}$ is the probability that voting fails. On a hard question, it is the probability that voting succeeds. Both are probabilities of rare events. To state their convergence rates, define the probability simplex, the winning region of the correct answer, and the relative entropy by
\begin{align*}
    \simplex&=\Bigl\{u\in[0,1]^{K+1}:\textstyle\sum_{j=0}^{K}u_j=1\Bigr\},
\\
    \mathcal C_0&=\{u\in\simplex:u_0\ge u_j\ \text{for every}\ j\ge1\},
\\
     D(u\|\bpi)&=\sum_{j=0}^{K}u_j\log\frac{u_j}{\pi_j},
\end{align*}
with $0\log0=0$ and natural logarithms. 
Sanov’s theorem characterizes the exponential decay of the probability that the empirical distribution deviates from its population distribution. For the regions considered here, the decay exponent is given by the infimum of the relative entropy over the region~\cite{dembo1998,cover2006elements}. 
For hard questions, the exponent is an information projection onto the convex set $\mathcal C_0$ in the sense of Csisz\'ar~\cite{csiszar1975}. The upper bounds follow from Chernoff bounds and the matching lower bounds from a method-of-types estimate (Appendix~\ref*{app:geometry-proofs}). Before stating the rates, we remove erroneous answers with zero probability, which affect neither the counts nor the vote. The cases $\pi_0=0$ and $\pi_0=1$ give constant accuracies $0$ and $1$, so the rate statements assume $K\ge1$ and $\pi_j>0$ for every $j$.

\begin{theorem}[Convergence rates]
\label{thm:scaling-rates}
In each nonconstant case, there is a rate $I(\bpi)>0$ and a constant $\kappa(\bpi)$ such that
\begin{equation}
    \lim_{\numbersample\to\infty}-\frac1{\numbersample}\log\varepsilon_{\numbersample}(\bpi)=I(\bpi)
    \label{eq:rate-limit}
\end{equation}
and, for every $\numbersample\ge1$,
\begin{equation}
    \varepsilon_{\numbersample}(\bpi)\le\kappa(\bpi)\,e^{-\numbersample I(\bpi)}.
    \label{eq:rate-upper-bound}
\end{equation}
For an easy question, $\kappa=K$ and
\begin{equation}
    \begin{split}
    I_+(\bpi)&=-\log\bigl(1-\pi_0-q+2\sqrt{\pi_0q}\bigr)\\
    &=-\log\Bigl[1-\bigl(\sqrt{\pi_0}-\sqrt{q}\bigr)^2\Bigr].
    \end{split}
    \label{eq:easy-rate}
\end{equation}
For a hard question, $\kappa=1$ and
\begin{equation}
    I_-(\bpi)=\min_{u\in\mathcal C_0}D(u\|\bpi).
    \label{eq:hard-variational-rate}
\end{equation}
For a medium question, $\kappa=(K+1-r)/r$. With $s=\pi_0$ and $b=\max_{j\notin\mathcal T}\pi_j$,
\begin{equation}
    I_0(\bpi)=-\log\Bigl[1-rs-b+(r+1)\bigl(bs^{r}\bigr)^{1/(r+1)}\Bigr].
    \label{eq:medium-rate}
\end{equation}
If each answer is a population mode, then $g_{\numbersample}=1/r,\forall\,\numbersample\geq 1$.
\end{theorem}

On an easy question, voting fails only if some rival catches up with the correct answer, so the strongest rival with probability $q$ sets the rate. The easy rate $I_+$ is a Bhattacharyya-type exponent for the pairwise race between $\pi_0$ and $q$, and it recovers the modal error exponent of certified self-consistency~\cite{cordero2025certified}. On a hard question, the correct answer can be selected only if its vote count matches or exceeds that of every rival. This is most likely to happen when the correct answer rises and its strongest rivals fall until they meet at their geometric mean, while the weaker answers keep their relative proportions (Appendix~\ref*{app:geometry-proofs}). The hard rate $I_-$ therefore depends on all the rivals and not only on the strongest one. For example, $(0.10,0.20,0.20,0.20,0.20,0.05,0.05)$ and $(0.10,0.20,0.14,0.14,0.14,0.14,0.14)$ have the same Pass@1 and the same largest erroneous probability, but their hard rates are approximately $0.029892$ and $0.017306$. On a medium question, the deficit $1/r-g_{\numbersample}$ is governed by the probability that a nonmodal answer overtakes or reaches all $r$ modes, which gives $I_0$ in \eqref{eq:medium-rate}.

\subsubsection{For the Whole Dataset}\mbox{}\\
To describe the speed of a whole benchmark $\dataset$, which mixes easy, medium, and hard questions, we combine the limits of Theorem~\ref{thm:modal-alignment} with the rates of Theorem~\ref{thm:scaling-rates}. For $x\in\dataset$, write $p_x=g_1(x,\config)$ for the Pass@1, $L_x=g_\infty(x,\config)$ for the limit of Theorem~\ref{thm:modal-alignment}, and $I_x$ for the rate of Theorem~\ref{thm:scaling-rates}, with $I_x=0$ when $g_{\numbersample}$ is constant. The \emph{signed rate} $\rho_x=\operatorname{sgn}(L_x-p_x)\,I_x$ is positive when voting improves the question and negative when it erodes it. We approximate the curve of each question by an exponential that starts at its Pass@1 and approaches its limit at its rate $I_x$, $\tilde g_{\numbersample}(x)=L_x-(L_x-p_x)e^{-(\numbersample-1)I_x}$. Averaging over the benchmark gives the \emph{rate-based curve}
\begin{equation*}
\tilde\functionone_{\numbersample}=\functionone_\infty-\frac{1}{|\dataset|}\sum_{x\in\dataset}(L_x-p_x)\,e^{-(\numbersample-1)I_x},
\end{equation*}
whose slope at budget $\numbersample$ is
\begin{equation}
\sigma_{\numbersample}=\frac{d\tilde\functionone_{\numbersample}}{d\numbersample}=\frac{1}{|\dataset|}\sum_{x\in\dataset}|L_x-p_x|\,\rho_x\,e^{-(\numbersample-1)I_x}.
    \label{eq:local-slope}
\end{equation}
For $\numbersample>1$, its average over the budgets from $1$ to $\numbersample$ is the \emph{dataset slope}
\begin{equation}
    \bar\sigma_{\numbersample}=\frac{\tilde\functionone_{\numbersample}-\functionone_1}{\numbersample-1}
    =\frac{1}{|\dataset|}\sum_{x\in\dataset}(L_x-p_x)\,\frac{1-e^{-(\numbersample-1)I_x}}{\numbersample-1}.
    \label{eq:dataset-slope}
\end{equation}
Both slopes can be positive or negative.

\begin{proposition}[Dataset slope]
\label{prop:dataset-slope}
(i)~$\tilde\functionone_1=\functionone_1$ and $\tilde\functionone_{\numbersample}\to\functionone_\infty$, and the term of each question $x$ approaches its limit at the rate $I_x$ of Theorem~\ref{thm:scaling-rates}. (ii)~The slope $\sigma_{\numbersample}$ is a weighted sum of the signed rates $\rho_x$ with weights $|L_x-p_x|e^{-(\numbersample-1)I_x}/|\dataset|$, and these weights shift toward the slowest questions as $\numbersample$ grows. Let $I_\star$ be the lowest rate among the questions with $L_x\neq p_x$, and let $A_\star=\sum_{x:I_x=I_\star}(L_x-p_x)$ be the net change these questions can still undergo. If $A_\star\neq0$, then $\sigma_{\numbersample}$ eventually takes the sign of $A_\star$. (iii)~Consider two configurations $\mathbf{c}^{(1)}$ and $\mathbf{c}^{(2)}$ with $F_1^{(1)}>F_1^{(2)}$. For any $N>1$, under the rate-based approximation, the initial lead of the first configuration decreases, \ie, $\widetilde{F}_N^{(1)}-\widetilde{F}_N^{(2)} < F_1^{(1)}-F_1^{(2)}$, if and only if $\bar{\sigma}_N^{(2)}>\bar{\sigma}_N^{(1)}$. This inequality is therefore necessary for the second configuration to match or exceed the first at budget $N$ under the approximation. If $F_\infty^{(1)}<F_\infty^{(2)}$, then both $\widetilde{F}_N^{(2)}>\widetilde{F}_N^{(1)}$ and $F_N^{(2)}>F_N^{(1)}$ hold for all sufficiently large $N$.
\end{proposition}

By \eqref{eq:dataset-slope}, $(\numbersample-1)\bar\sigma_{\numbersample}=\tilde\functionone_{\numbersample}-\functionone_1$ is the part of the total change $\functionone_\infty-\functionone_1$ that has been realized at budget $\numbersample$. Each question contributes $L_x-p_x$. At small budgets, this contribution is weighted by the rate $I_x$. Easy questions with a low Pass@1 can contribute substantially to the initial slope when their convergence rates are sufficiently large. Many hard questions with a sizable Pass@1 give a flat or negative one. A configuration with a high Pass@1 and a low ceiling has little left to gain. Its slope therefore tends to be small. Part (iii) shows that a larger average slope reduces the initial lead of the competing configuration and is necessary for overtaking under the rate-based approximation. A higher ceiling guarantees eventual overtaking at sufficiently large budgets.

\subsection{Dispersion of Erroneous Answers} 
\label{subsec:error-majorization}
Furthermore, to isolate the effect of the erroneous answers at every finite budget, we fix $\pi_0=p$ and write $\bq=(\pi_1,\ldots,\pi_K)$ with $\sum_j q_j=1-p$. Let $g_{\numbersample}(p,\bq)$ denote the corresponding voting accuracy. For vectors with equal sums, $\bq\succeq\bq'$ denotes majorization: after sorting both vectors in decreasing order, every partial sum of $\bq$ is at least the corresponding partial sum of $\bq'$. Intuitively, $\bq'$ spreads the erroneous mass more evenly than $\bq$.

\begin{theorem}[Error dispersion monotonicity]
\label{thm:schur_concavity}
Fix $p\in[0,1]$, $K\ge1$, and $\numbersample\ge1$. Under independent categorical sampling with uniform tie-breaking, $g_{\numbersample}(p,\bq)$ is Schur-concave in $\bq$. Consequently,
\begin{equation*}
    \bq\succeq\bq'\quad\Longrightarrow\quad g_{\numbersample}(p,\bq)\le g_{\numbersample}(p,\bq'),
\end{equation*}
and the uniform vector $\bq^{\mathrm u}=\frac{1-p}{K}\boldsymbol 1_K$ and the concentrated vector $\bq^{\mathrm c}=(1-p,0,\ldots,0)$ bound the accuracy at every budget:
\begin{equation}
    g_{\numbersample}(p,\bq^{\mathrm c})\le g_{\numbersample}(p,\bq)\le g_{\numbersample}(p,\bq^{\mathrm u}).
    \label{eq:uniform_error_optimality}
\end{equation}
\end{theorem}

The proof uses the fact that any majorization comparison can be realized by finitely many transfers, each of which balances two erroneous probabilities while keeping their sum~\cite{marshall2011majorization}. So it suffices to show that a single transfer cannot lower accuracy. Given the other counts, the split between the two answers is binomial and the payoff is symmetric and unimodal in it~\cite{nevius1977schur}, as shown in Appendix~\ref*{app:shape-proofs}.

Theorem~\ref{thm:schur_concavity} contains the three-answer calculation of the conference version as a special case. For $\bpi=(p,a,b)$ with $a+b=1-p$, the exact formulas
\begin{align}
    g_3(p,a,b)&=3p^2-2p^3+2pab,\notag\\
    g_5(p,a,b)&=10p^3-15p^4+6p^5+15p^2ab(a+b)
    \label{eq:three-answer-small-budgets}
\end{align}
are non-decreasing in $ab$ at fixed $p$ and are maximized at $a=b$. These are the values displayed in Fig.~\ref{fig analysis2}. The two distributions in that figure also have easy rates $I_+$ of approximately $0.05284$ and $0.11337$, so balancing the erroneous mass improves fixed-budget accuracy and more than doubles the convergence rate.

The two extreme vectors of Theorem~\ref{thm:schur_concavity} also characterize the fastest convergence at a fixed Pass@1. Convergence can become arbitrarily slow as the probability of the strongest rival approaches that of the correct answer from either side.

\begin{corollary}[Extremal convergence rates]
\label{cor:extreme-rates}
Fix $p\in(0,1)$ and $K\ge1$. (i)~If $p>(1-p)/K$, then $(p,\bq^{\mathrm u})$ is easy and has the largest rate $I_+$ among all easy $(p,\bq)$. (ii)~If $p<1/2$, then $(p,\bq^{\mathrm c})$ is hard and has the largest rate $I_-$ among all hard $(p,\bq)$, equal to $-\frac12\log[4p(1-p)]$. (iii)~With $q=\max_j q_j$, the rates satisfy $I_+\to0$ as $q\uparrow p$ ($q$ approaches $p$ from below), and $I_-\le(K+1)(q-p)^2/p$ as $q\downarrow p$. 
\end{corollary}

Evenly spread errors make an easy question improve fastest, and errors concentrated on one erroneous answer make a hard question decline fastest. As the strongest rival approaches the correct answer from either side, the curve becomes flatter, and when all answers tie, it stays constant. The corresponding convergence rates can become arbitrarily small near the boundary between easy and hard questions.

\subsection{Direction Changes in Dataset-Level Performance Curves}
\label{subsec:direction-changes}

By Theorem~\ref{thm:modal-alignment}, easy and medium questions improve monotonically to 1 and $1/r$, and hard questions tend to 0. We group easy and medium questions together as improving questions and consider hard questions as deteriorating questions separately. The dataset-level performance curve can change direction several times, because improving and deteriorating questions contribute unequally across scales. Here we use binary questions to give an example, \ie, $K=1$. For $\pi_0=p$, uniform tie-breaking gives $g_{2m}=g_{2m-1}$, so only odd budgets matter, and adding two samples to an odd budget changes the single-question accuracy by
\begin{equation}
    g_{2m+3}(p)-g_{2m+1}(p)=\binom{2m+1}{m}(2p-1)\,\bigl[p(1-p)\bigr]^{m+1}.
    \label{eq:binary-increment}
\end{equation}
Each question thus has a direction and a speed. The direction is given by the sign of $2p-1$, so the question improves if $p>1/2$ and deteriorates if $p<1/2$. For $0<p<1$ with $p\ne1/2$, the rates of Theorem~\ref{thm:scaling-rates} reduce to
\begin{equation*}
    I(p)=-\tfrac12\log\bigl[4p(1-p)\bigr],
\end{equation*}
and since $\binom{2m+1}{m}$ grows like $4^m/\sqrt m$, the increment in \eqref{eq:binary-increment} shrinks like $e^{-\numbersample I(p)}/\sqrt{\numbersample}$ with $\numbersample=2m+1$. A question with $p$ far from $1/2$ converges quickly and changes mainly at small budgets, whereas one with $p$ near $1/2$ converges slowly and keeps changing at large budgets.

Consider a benchmark of $M$ binary questions with correct-answer probabilities $p_1,\ldots,p_M$ and accuracy $\functionone_{\numbersample}=M^{-1}\sum_{i=1}^{M}g_{\numbersample}(p_i)$ as in \eqref{eq:dataset_accuracy_decomposition}. Questions with $p_i\in\{0,1/2,1\}$ have constant accuracy and are left out. For questions with the same rate, we summarize them as a group by
\begin{equation*}
    a(I)=\sum_{i:\,I(p_i)=I}(2p_i-1).
\end{equation*}
Its sign is the net direction of the group. Since questions with $p_i=p$ and $p_i=1-p$ have the same rate $I(p_i)$, the gain of an improving question and the loss of a deteriorating one in the same group can exactly offset each other. If $a(I)=0$, the group adds only a constant to the accuracy and does not affect the shape of the curve.

\begin{proposition}[Direction changes of a mixture]
\label{prop:mixture-direction}
Order the rates of the groups with $a(I)\neq0$ from the fastest to the slowest, $I_1>\cdots>I_L$, and write $a_\ell=a(I_\ell)$. (i)~Along any increasing sequence of budgets, $\functionone_{\numbersample}$ switches between rising and falling at most as many times as the sequence $(a_1,\ldots,a_L)$ changes sign. (ii)~If $L\ge1$, the increment $\functionone_{2m+3}-\functionone_{2m+1}$ has the sign of $a_L$ for all sufficiently large $m$, so the curve eventually rises if the slowest group improves and eventually falls if it deteriorates. If $L=0$, $\functionone_{\numbersample}$ is constant.
\end{proposition}

Since $p(1-p)=e^{-2I(p)}/4$, \eqref{eq:binary-increment} shows that the increment $\functionone_{2m+3}-\functionone_{2m+1}$ is a positive multiple of $\sum_\ell a_\ell e^{-2(m+1)I_\ell}$. Each term $a_\ell e^{-2(m+1)I_\ell}$ is the contribution of the $\ell$-th group to the increment. Its sign depends on the sign of $a_\ell$, and its magnitude decays exponentially with the budget at rate $I_\ell$. As the budget grows, the faster groups approach their limits first, and their contributions vanish, so the increment is increasingly determined by the slower groups. The curve therefore rises while improving groups ($a_\ell>0$) dominate the sum and falls while deteriorating groups ($a_\ell<0$) dominate. It can change direction only when dominance passes to a slower group of the opposite sign. Formally, by the generalized Descartes rule of signs, a sum of exponentials has at most as many sign changes as its coefficient sequence $(a_1,\ldots,a_L)$, which gives the bound in part~(i) (Appendix~\ref*{app:geometry-proofs}). Eventually, only the slowest group remains, so the sign of $a_L$ sets the final direction, as stated in part~(ii).

\subsection{Illustrative Examples}
\label{subsec:worked-example}
\begin{figure*}[!t]
    \centering
    \includegraphics[width=0.85\textwidth]{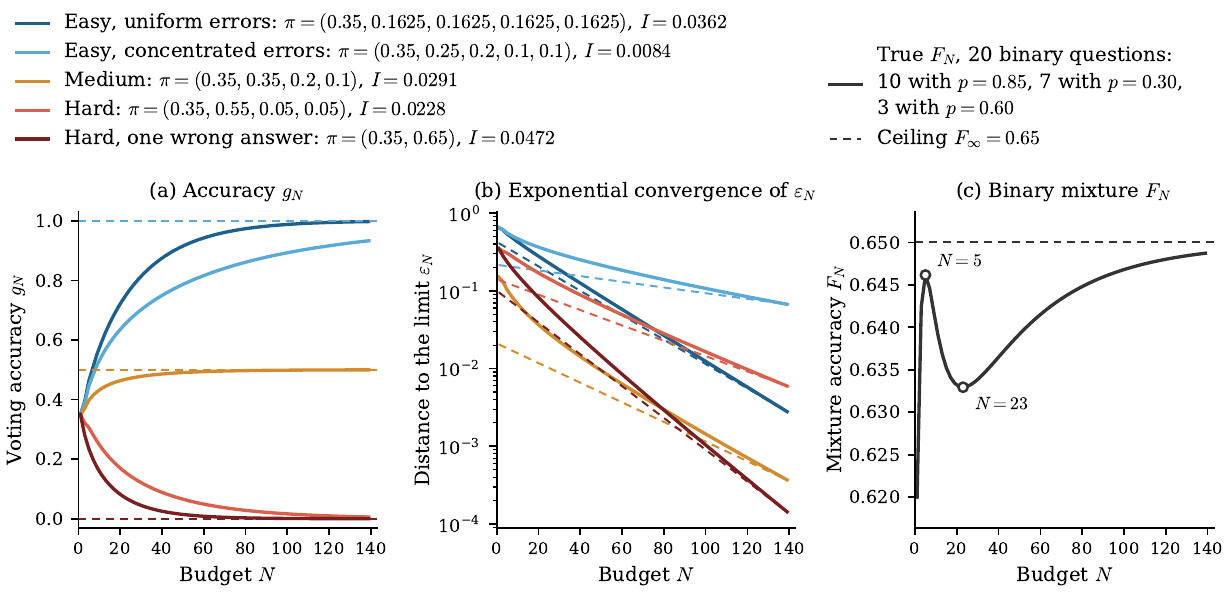}
    \caption{Numerical illustration of the theoretical results. The legends give the answer distributions. (a) Exact voting accuracy $g_{\numbersample}$ of five distributions sharing the same Pass@1 ($\pi_0=0.35$) alongside their limiting accuracies from Theorem~\ref{thm:modal-alignment} (dashed lines). (b) Log-scale distance to the limit $\varepsilon_{\numbersample}$ in \eqref{eq:distance-to-limit} alongside dashed reference lines with exponential decay rates $I$ from Theorem~\ref{thm:scaling-rates}. (c)~Accuracy $\functionone_{\numbersample}$ of a mixture of binary questions. The dashed line indicates the ceiling $\functionone_\infty$ and the circles mark the two direction changes bounded by Proposition~\ref{prop:mixture-direction}.}
    \label{fig:theory-examples}
\end{figure*}

Fig.~\ref{fig:theory-examples}(a,~b) applies Theorems~\ref{thm:modal-alignment}--\ref{thm:schur_concavity} and Corollary~\ref{cor:extreme-rates} to five distributions with the same correct-answer probability $\pi_0=0.35$, including 2 easy questions, 1 medium question and 2 hard questions. Theorem~\ref{thm:modal-alignment} points out the scaling direction and limiting accuracy of each question. In panel~(a), the two easy curves rise monotonically to $1$, the medium curve rises monotonically to $1/2$, and the two hard curves fall to $0$. 

Theorem~\ref{thm:scaling-rates} characterizes how fast the curves approach these limits, and Theorem~\ref{thm:schur_concavity} identifies which distribution has the highest or lowest accuracy. In panel~(b), the distances $\varepsilon_{\numbersample}$ decay exponentially with $\numbersample$ and appear asymptotically linear on the logarithmic scale, approaching the reference slopes set by the rates $0.0362$, $0.0084$, $0.0291$, $0.0228$, and $0.0472$ in legend order. Both easy questions have $K=4$ erroneous answer categories and a total erroneous probability mass of $0.65$. The easy question with uniform errors has the fastest increasing speed with $I=0.0362>0.0084$ and a steeper slope, as predicted by Corollary~\ref{cor:extreme-rates}(i). At the opposite extreme, the hard question with $\bpi=(0.35,0.65)$ places all erroneous probability mass on a single wrong answer. It has the lowest voting accuracy at every budget by Theorem~\ref{thm:schur_concavity} and the fastest decay by Corollary~\ref{cor:extreme-rates}(ii).

Fig.~\ref{fig:theory-examples}(c) illustrates an example for Proposition~\ref{prop:mixture-direction}. Consider a benchmark of $20$ binary questions, comprising $10$ with $p=0.85$, $7$ with $p=0.30$, and $3$ with $p=0.60$. These three groups converge at rates $0.337$, $0.087$, and $0.020$ and have group sums $a=7$, $-2.8$, and $0.6$, which change sign twice. Its accuracy rises from $0.620$ to $0.646$ at $\numbersample=5$, falls to $0.633$ at $\numbersample=23$, and then rises toward the ceiling $0.65$, reaching $0.649$ at $\numbersample=139$. The questions with $p=0.85$ drive the first rise, and those with $p=0.30$ drive the decline. The three questions with $p=0.60$ converge most slowly and produce the final recovery.

\section{Connecting Theorems to the Experiments}
\label{sec:why-optimal-changes}
We now use the theory of Section~\ref{sec:analysis} to explain the experiments of Section~\ref{sec:experiments}. Section~\ref{subsec:why-optimal} deals with the first phenomenon, the change of the optimal configuration. Section~\ref{sec:why-nonmonotone} deals with the second one, the non-monotonic curve of a fixed configuration. We estimate the answer distribution $\bpi(x,\config)$ of each question by the answer frequencies observed in our experiments to obtain empirical estimates such as the estimated ceiling $\widehat{\functionone}_\infty$. To improve the precision of the estimates, we use only experiments with $\numbersample \geq 2^6$.

We explain the first phenomenon in two steps. We first show that the configuration that leads at small budgets has a lower ceiling, so another configuration must overtake it at some budget. We then show that the configuration with the higher Pass@1 grows more slowly, which describes how the gap closes before the ceiling is reached.

\begin{table*}[!t]
\caption{Difficulty Composition and Voting Ceilings of the Configuration Pairs in Section~\ref{sec:experiments}\protect\\[2pt]{\normalfont The Figure column gives the panel in which each pair appears. The comparison is restricted to the two configurations in each pair. In each pair, the first configuration leads at small budgets and the second leads at the listed budget $\numbersample$. Easy, Medium, and Hard give the proportions of questions in each difficulty class, $\widehat{\functionone}_\infty$ is the estimated ceiling of \eqref{eq:configuration_limit}, and Accuracy is the majority voting accuracy at $\numbersample$. All values except $\numbersample$ and $(T,p)$ are percentages.}}
\label{tab:pair-diagnostics}
\centering
\footnotesize
\setlength{\tabcolsep}{5pt}
\setlength{\aboverulesep}{0.5pt}
\setlength{\belowrulesep}{0.5pt}
\renewcommand{\arraystretch}{1.02}
\begin{tabular}{c l c c l | c c c c c}
\toprule
\textbf{Modality} & \textbf{Benchmark} & \textbf{Figure} & $\numbersample$ & \textbf{Compared configurations} & \textbf{Easy} & \textbf{Medium} & \textbf{Hard}~$\downarrow$ & $\widehat{\functionone}_\infty$ & \textbf{Accuracy} \\
\midrule
\rowcolor{headgray}\multicolumn{10}{c}{\textit{Dynamic Optimal Model $\model^{*}$}} \\
\midrule
\multirow{4}{*}{LLM}& \multirow{2}{*}{GSM-Hard} & \multirow{2}{*}{Fig.~\ref{fig:llm model comparison}(c)} & \multirow{2}{*}{128}
& $\model_1$: LLaMA-3.2-3B-Instruct & 32.45 & 0.08 & 67.48 & 32.49 & 31.98 \\
& & & & $\model_2$: GLM-4-9B-Chat & \textbf{34.42} & \textbf{0.91} & \textbf{64.67} & \textbf{34.83} & \textbf{34.56} \\
\cmidrule{2-10}
& \multirow{2}{*}{GSM8K} & \multirow{2}{*}{Fig.~\ref{fig:llm model comparison}(d)} & \multirow{2}{*}{128}
& $\model_1$: Phi-3.5-mini-Instruct & 90.14 & 0.08 & 9.78 & 90.18 & 90.16 \\
& & & & $\model_2$: GLM-4-9B-Chat & \textbf{90.30} & 0.08 & \textbf{9.63} & \textbf{90.33} & \textbf{90.36} \\
\midrule
\multirow{8}{*}{MLLM}& \multirow{2}{*}{MathVerse} & \multirow{2}{*}{Fig.~\ref{fig:mllm model comparison}(a)} & \multirow{2}{*}{128}
& $\model_1$: Gemma-4-E2B-IT & 43.20 & 0.30 & 56.50 & 43.35 & 42.94 \\
& & & & $\model_2$: InternVL3.5-2B-Instruct & \textbf{46.40} & 0.30 & \textbf{53.30} & \textbf{46.55} & \textbf{46.34} \\
\cmidrule{2-10}
& \multirow{2}{*}{MathVision} & \multirow{2}{*}{Fig.~\ref{fig:mllm model comparison}(b)} & \multirow{2}{*}{128}
& $\model_1$: Qwen2.5-VL-3B-Instruct & 23.68 & 1.97 & 74.34 & 24.67 & 23.55 \\
& & & & $\model_2$: InternVL3.5-2B-Instruct & \textbf{28.62} & \textbf{1.97} & \textbf{69.41} & \textbf{29.61} & \textbf{24.61} \\
\cmidrule{2-10}
& \multirow{2}{*}{MathVista} & \multirow{2}{*}{Fig.~\ref{fig:mllm model comparison}(c)} & \multirow{2}{*}{128}
& $\model_1$: Qwen3.5-2B & 15.60 & 0.00 & 84.40 & 15.60 & 15.50 \\
& & & & $\model_2$: LLaVA-OneVision-Qwen2-0.5B & \textbf{18.90} & \textbf{0.40} & \textbf{80.70} & \textbf{19.06} & \textbf{18.76} \\
\cmidrule{2-10}
& \multirow{2}{*}{ScienceQA} & \multirow{2}{*}{Fig.~\ref{fig:mllm model comparison}(d)} & \multirow{2}{*}{128}
& $\model_1$: InternVL3.5-2B-Instruct & 74.81 & 0.40 & 24.79 & 75.01 & 75.02 \\
& & & & $\model_2$: Qwen2.5-VL-3B-Instruct & \textbf{76.60} & \textbf{0.45} & \textbf{22.95} & \textbf{76.82} & \textbf{76.79} \\
\midrule
\rowcolor{headgray}\multicolumn{10}{c}{\textit{Dynamic Optimal Prompting Strategy $\prompt^{*}$}} \\
\midrule
\multirow{6}{*}{LLM}& \multirow{2}{*}{GSM-Hard} & \multirow{2}{*}{Fig.~\ref{fig:llm prompt comparison}(a)} & \multirow{2}{*}{128}
& $\prompt_1$: CoT & 15.77 & \textbf{0.45} & 83.78 & 15.89 & 15.66 \\
& & & & $\prompt_2$: AnP & \textbf{16.98} & 0.38 & \textbf{82.64} & \textbf{17.17} & \textbf{17.09} \\
\cmidrule{2-10}
& \multirow{2}{*}{MMLU-Physics} & \multirow{2}{*}{Fig.~\ref{fig:llm prompt comparison}(b)} & \multirow{2}{*}{128}
& $\prompt_1$: CoT & 75.50 & 0.00 & 24.50 & 75.50 & 75.50 \\
& & & & $\prompt_2$: L2M & \textbf{75.50} & \textbf{0.66} & \textbf{23.84} & \textbf{75.83} & \textbf{76.03} \\
\cmidrule{2-10}
& \multirow{2}{*}{MMLU-Biology} & \multirow{2}{*}{Fig.~\ref{fig:llm prompt comparison}(d)} & \multirow{2}{*}{256}
& $\prompt_1$: DiP & 80.32 & 0.00 & 19.68 & 80.32 & 80.32 \\
& & & & $\prompt_2$: CoT & \textbf{83.87} & \textbf{0.00} & \textbf{16.13} & \textbf{83.87} & \textbf{83.87} \\
\midrule
\multirow{8}{*}{MLLM}& \multirow{2}{*}{MathVista} & \multirow{2}{*}{Fig.~\ref{fig:mllm prompt comparison}(a)} & \multirow{2}{*}{128}
& $\prompt_1$: CoT & 36.90 & 0.50 & 62.60 & 37.15 & 36.94 \\
& & & & $\prompt_2$: L2M & \textbf{40.40} & \textbf{0.40} & \textbf{59.20} & \textbf{40.60} & \textbf{40.60} \\
\cmidrule{2-10}
& \multirow{2}{*}{MathVerse} & \multirow{2}{*}{Fig.~\ref{fig:mllm prompt comparison}(b)} & \multirow{2}{*}{128}
& $\prompt_1$: DiP & \textbf{19.80} & 2.50 & 77.70 & 20.36 & 18.48 \\
& & & & $\prompt_2$: AnP & 19.60 & \textbf{3.40} & \textbf{77.00} & \textbf{20.49} & \textbf{19.36} \\
\cmidrule{2-10}
& \multirow{2}{*}{MathVision} & \multirow{2}{*}{Fig.~\ref{fig:mllm prompt comparison}(c)} & \multirow{2}{*}{128}
& $\prompt_1$: DiP & 29.93 & 0.99 & 69.08 & 30.43 & 17.76 \\
& & & & $\prompt_2$: AnP & \textbf{30.59} & \textbf{3.62} & \textbf{65.79} & \textbf{30.86} & \textbf{20.86} \\
\cmidrule{2-10}
& \multirow{2}{*}{ScienceQA} & \multirow{2}{*}{Fig.~\ref{fig:mllm prompt comparison}(d)} & \multirow{2}{*}{128}
& $\prompt_1$: DiP & 78.98 & 0.25 & 20.77 & 79.10 & 79.10 \\
& & & & $\prompt_2$: L2M & \textbf{79.03} & \textbf{0.40} & \textbf{20.58} & \textbf{79.22} & \textbf{79.21} \\
\midrule
\rowcolor{headgray}\multicolumn{10}{c}{\textit{Dynamic Optimal Sampling Parameters $\parm^{*}$}} \\
\midrule
\multirow{4}{*}{LLM}& \multirow{2}{*}{GSM8K} & \multirow{2}{*}{Fig.~\ref{fig:llm parms comparison}(a)} & \multirow{2}{*}{64}
& $\parm_1$: $(0.7,0.8)$ & 94.62 & 0.00 & 5.38 & 94.62 & 94.72 \\
& & & & $\parm_2$: $(1.0,0.9)$ & \textbf{94.92} & 0.00 & \textbf{5.08} & \textbf{94.92} & \textbf{94.83} \\
\cmidrule{2-10}
& \multirow{2}{*}{MATH-500} & \multirow{2}{*}{Fig.~\ref{fig:llm parms comparison}(b)} & \multirow{2}{*}{64}
& $\parm_1$: $(0.3,0.9)$ & 90.00 & 0.00 & 10.00 & 90.00 & 90.16 \\
& & & & $\parm_2$: $(0.7,0.9)$ & \textbf{90.80} & 0.00 & \textbf{9.20} & \textbf{90.80} & \textbf{90.56} \\
\midrule
\multirow{4}{*}{MLLM}& \multirow{2}{*}{MathVista} & \multirow{2}{*}{Fig.~\ref{fig:mllm parms comparison}(a)} & \multirow{2}{*}{64}
& $\parm_1$: $(0.7,0.7)$ & 29.90 & 0.00 & 70.10 & 29.90 & 30.04 \\
& & & & $\parm_2$: $(0.5,0.9)$ & \textbf{30.00} & \textbf{0.40} & \textbf{69.60} & \textbf{30.20} & \textbf{30.24} \\
\cmidrule{2-10}
& \multirow{2}{*}{MathVista} & \multirow{2}{*}{Fig.~\ref{fig:mllm parms comparison}(b)} & \multirow{2}{*}{64}
& $\parm_1$: $(0.7,0.7)$ & 33.70 & 0.30 & 66.00 & 33.85 & 34.04 \\
& & & & $\parm_2$: $(0.5,0.9)$ & \textbf{34.50} & 0.30 & \textbf{65.20} & \textbf{34.65} & \textbf{34.58} \\
\bottomrule
\end{tabular}
\end{table*}

\subsection{Why the Optimal Configuration Changes}
\label{subsec:why-optimal}
\subsubsection{The Early Leader Has a Lower Ceiling}
\label{subsec:ceiling}
By Theorem~\ref{thm:modal-alignment}, the curve of every configuration converges to its ceiling $\functionone_\infty(\config)$ in \eqref{eq:configuration_limit}. If a configuration leads at small budgets but has a lower ceiling than another one, the other configuration must catch up and overtake it once the budget is large enough. Table~\ref{tab:pair-diagnostics} checks this for 17 pairs from Section~\ref{sec:experiments}: six pairs for the dynamic optimal model $\model^{*}$, seven for the dynamic optimal prompting strategy $\prompt^{*}$, and four for the dynamic optimal sampling parameters $\parm^{*}$. The Figure column of the table gives the panel in which each pair appears. In every pair, the first configuration leads at small budgets and the second one leads at the listed large budget. In all pairs, the first configuration has the lower ceiling $\widehat{\functionone}_\infty$.

Across the three parts in Table~\ref{tab:pair-diagnostics}, ceiling gaps follow a clear hierarchy. Switching models or prompts substantially shifts question difficulty, changing $\widehat{\functionone}_\infty$ by up to $4.9$ and $3.6$ points, whereas tuning $(T,p)$ mainly rescales the same underlying distribution and alters $\widehat{\functionone}_\infty$ by only $0.3$--$0.8$ points, though still enough to flip the large-budget winner.

Even so, ceilings only govern the asymptotic limit. At finite budgets, accuracies can remain far below $\widehat{\functionone}_\infty$ (\eg, $18\%$--$21\%$ at $\numbersample=128$ versus ceilings near $30\%$ on MathVision). Therefore, explaining how overtaking unfolds in practice also requires comparing convergence speeds.

\subsubsection{The Pass@1 Leader Grows More Slowly}
\label{subsec:slope}
Proposition~\ref{prop:dataset-slope} measures this speed by the dataset slope $\bar\sigma_{\numbersample}$ in \eqref{eq:dataset-slope}. By part~(iii), under the rate-based approximation, the initial gap narrows between budgets $1$ and $\numbersample$ if and only if the configuration with the lower Pass@1 has the larger average slope, which is in particular necessary for it to catch up. We compute the slope of each configuration by substituting the empirical answer frequencies into $L_x$, $p_x$, and $I_x$.

\begin{figure*}[!t]
    \centering
    \includegraphics[width=0.86\textwidth]{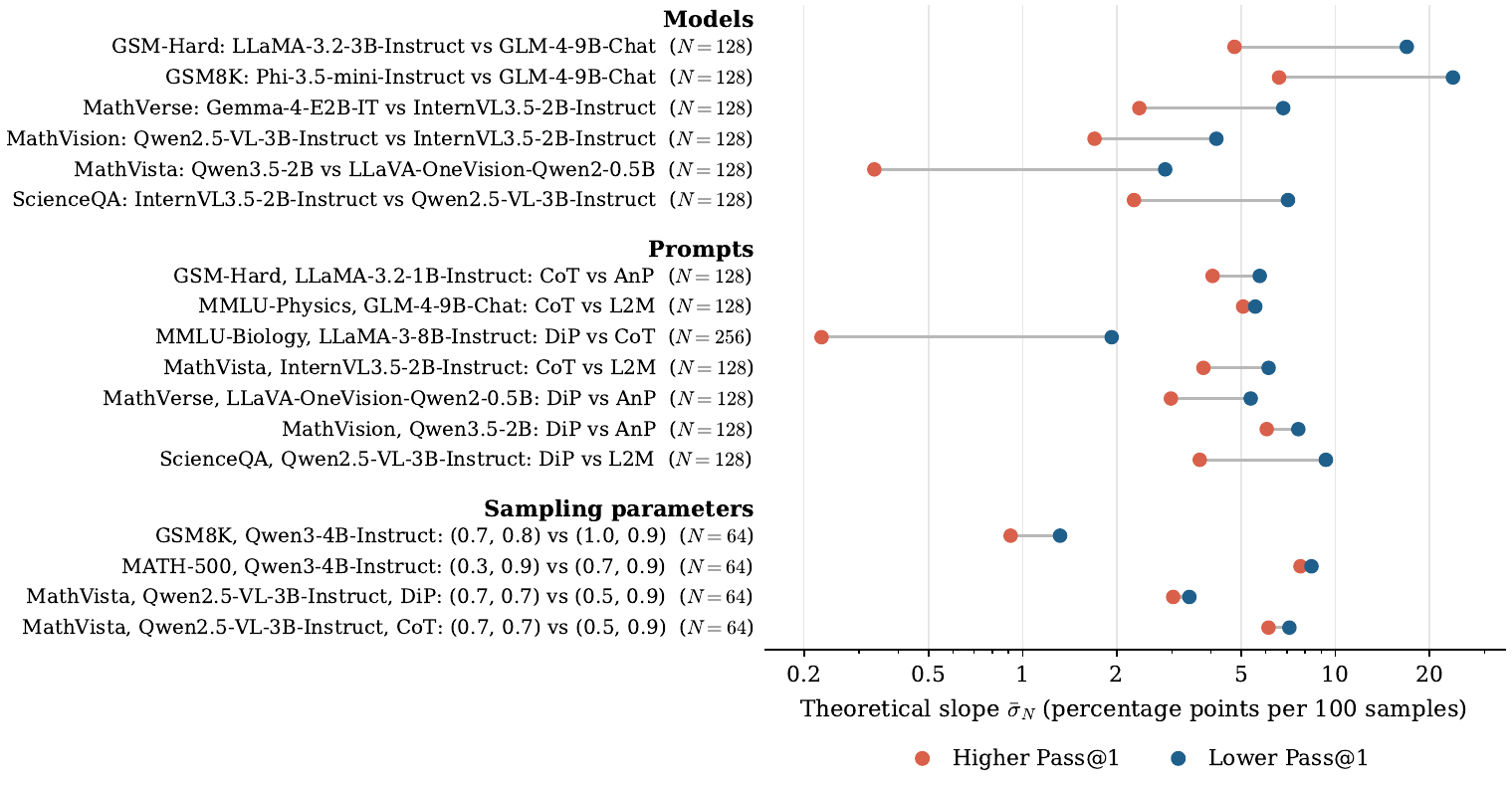}
    \caption{Theoretical dataset slopes $\bar\sigma_{\numbersample}$ of \eqref{eq:dataset-slope} for the configuration pairs of Table~\ref{tab:pair-diagnostics} plotted on a logarithmic axis. Values are reported in percentage points per $100$ samples, \ie, the
    average accuracy gain in percentage points per $100$ additional samples ($10^4\bar\sigma_{\numbersample}$). Each row lists the two configurations in the order of the table and gives the budget $\numbersample$ listed there. In every pair, the configuration with lower Pass@1 has a larger average slope, indicating faster growth in dataset-level voting accuracy.}
    \label{fig:dataset-slopes}
\end{figure*}

Fig.~\ref{fig:dataset-slopes} shows both slopes for every pair at the listed budget in Table~\ref{tab:pair-diagnostics}. In all 17 pairs, the configuration with the higher Pass@1 has the smaller slope, and the larger slope is 1.08 to 8.5 times the smaller one. This is consistent with the ceilings above. A configuration with a higher Pass@1 and a lower ceiling has a smaller remaining gain, and the slope shows that it also achieves this gain more slowly.

For the model pairs, the model that leads at the larger budget has a slope 2.5 to 8.5 times that of the other model, because the correct answer is the most probable answer on more questions that still have much to gain at $\numbersample=1$. For the prompt pairs, the prompt with the lower Pass@1 always has the larger slope. The two slopes are close when the two prompts have similar difficulty compositions, as for CoT and L2M on MMLU-Physics. For the sampling-parameter pairs, the setting with the lower Pass@1 also has the larger slope, and the two slopes differ by at most 44\%, in line with the nearly equal Pass@1 values of these pairs.

Together, ceilings and slopes explain why the optimal configuration shifts with scale: an early leader with higher Pass@1 often faces a lower ceiling $\functionone_\infty$ and gains less per additional sample, allowing a configuration with lower Pass@1 but a higher ceiling and steeper slope to overtake it. Therefore, comparing different configurations solely by their performance at small sample budgets is insufficient, and the intended budget must also be taken into account.

\subsection{Why Dataset Accuracy Can Fall with More Samples}
\label{sec:why-nonmonotone}
\begin{figure}[!t]
    \centering
    \setlength{\tabcolsep}{2pt}
    \renewcommand{\arraystretch}{1.0}
    \begin{tabular}{c|c}
        \begin{tabular}{@{}c@{}}
            \includegraphics[width=0.45\columnwidth]{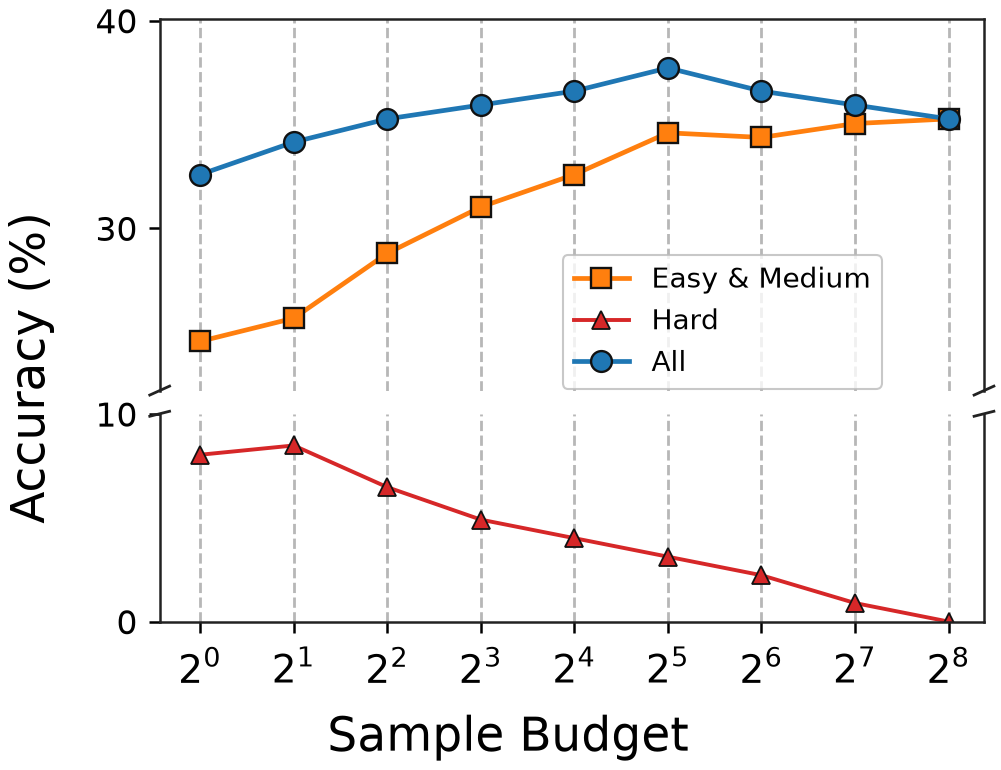}\\[-2mm]
            {\scriptsize Qwen2.5-7B-Instruct on GPQA}
        \end{tabular}
        &
        \begin{tabular}{@{}c@{}}
            \includegraphics[width=0.45\columnwidth]{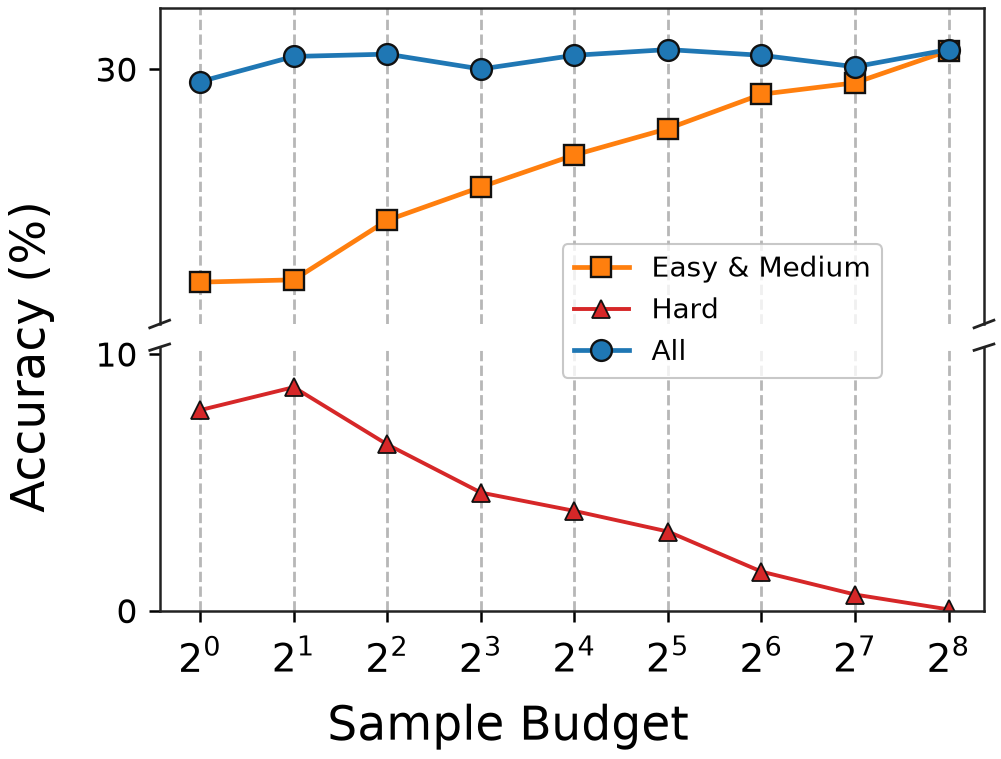}\\[-2mm]
            {\scriptsize LLaMA-3-8B-Instruct on GPQA}
        \end{tabular}
        \\\hline
        \begin{tabular}{@{}c@{}}
            \includegraphics[width=0.45\columnwidth]{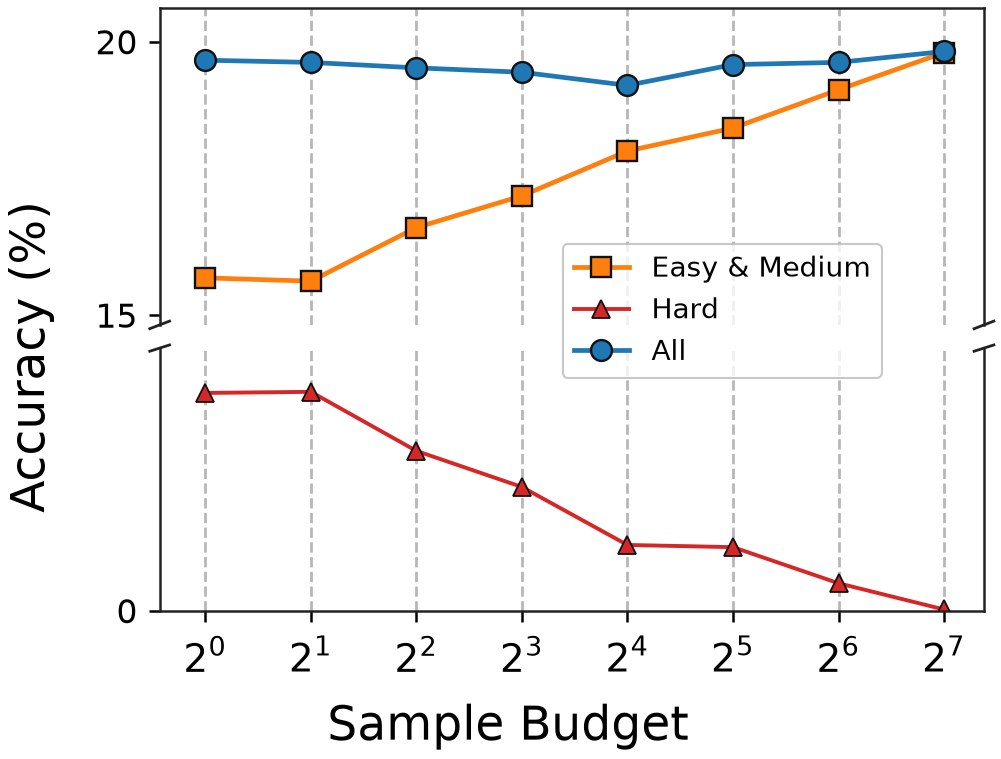}\\[-2mm]
            {\scriptsize Phi-3.5-Vision-Instruct on MathVerse}
        \end{tabular}
        &
        \begin{tabular}{@{}c@{}}
            \includegraphics[width=0.45\columnwidth]{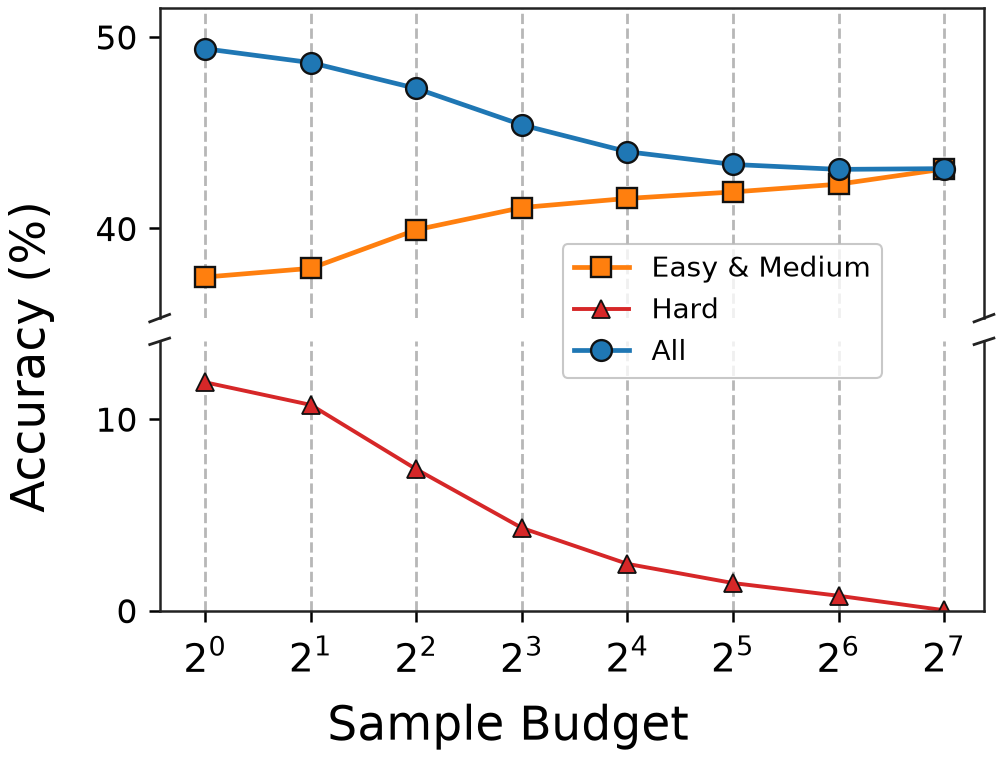}\\[-2mm]
            {\scriptsize InternVL3.5-2B-Instruct on ScienceQA}
        \end{tabular}
    \end{tabular}
    \caption{Accuracy curves of the easy/medium and hard subsets for the configurations in panels (d, e, i, j) of Fig.~\ref{fig:fig1}. Both subset contributions are normalized by the total number of questions in the benchmark. The dataset-level performance is the sum of the two parts, which change at different speeds and produce the non-monotonic overall curves.}
    \label{fig: different difficulty curves}
\end{figure}

For the second phenomenon, the dataset-level accuracy of a fixed configuration can rise or fall as the budget grows. This happens because a benchmark mixes questions of different difficulty. By Theorem~\ref{thm:modal-alignment}, easy and medium questions improve monotonically toward their limits, while hard questions converge to zero despite possible increases at finite budgets. Whether the curve rises or falls depends on which difficulty group contributes the larger change at a given budget. According to \eqref{eq:local-slope}, the local slope $\sigma_{\numbersample}$ is a weighted sum of the signed convergence rates of individual questions. As the budget grows, fast-converging questions quickly saturate ($e^{-(\numbersample-1)I_x}\to 0$) and drop out of the local slope $\sigma_{\numbersample}$, leaving slower questions to govern its sign and potentially reverse the curve's direction.

Fig.~\ref{fig: different difficulty curves} splits four of the curves in Fig.~\ref{fig:fig1} into the contributions of their easy-and-medium and hard subsets. For Qwen2.5-7B-Instruct on GPQA, the easy and medium questions gain quickly up to $\numbersample=32$ and then level off. However, the hard questions keep losing accuracy, so the total rises first and falls later. For LLaMA-3-8B-Instruct on GPQA, the gains of the easy and medium questions and the losses of the hard questions are of similar size, so the total stays around 30\% and moves up and down. For Phi-3.5-Vision-Instruct on MathVerse, the losses on hard questions slightly outweigh the gains on easy ones up to $\numbersample=16$, and the total recovers after the hard contribution has mostly disappeared. For InternVL3.5-2B-Instruct on ScienceQA, the losses on hard questions outweigh the gains on easy and medium questions, so the overall accuracy declines.

Proposition~\ref{prop:mixture-direction} formalizes this mechanism for binary questions. It shows that sign changes across rate-ordered groups bound the number of direction reversals while the slowest-converging group governs the eventual trend. More broadly, overall accuracy increases when the gains on easy and medium questions outweigh the net losses on hard questions. Consequently, if a configuration answers many hard questions correctly at small budgets, majority voting eventually drives their accuracy toward zero and can lower overall performance even as easy questions continue to improve.

\section{Predicting Scaling Performance}
\label{sec:predicting-scaling-performance}

\subsection{Background}
Evaluating majority voting test-time scaling can be prohibitively expensive, especially at large sample budgets $\numbersample$. In pretraining, scaling laws make it possible to forecast large-scale behavior from a series of cheaper runs~\cite{scaling_law}. A similar idea also works for majority voting. A small pilot run gives an estimate of the answer distribution, and the analysis above shows how to turn this estimate into the accuracy at a much larger budget.

However, existing pilot-based predictor studies have two limitations. First, some methods directly use empirical frequencies to estimate the underlying answer distribution. With a small pilot, these estimates can be noisy and assign zero probability to answers that remain unobserved. Second, several methods prioritize closed-form simplified evaluation to avoid Monte Carlo simulation. However, this speedup is often negligible in practice. For example, a closed-form estimator may reduce the time for predicting Majority@1024 on MATH-500 from 1.24 seconds to 0.012 seconds, but the absolute saving is only about 1.2 seconds. Such a small computational gain does not justify a loss in predictive accuracy. To address these two limitations, DirIP smooths the estimated distribution with Dirichlet pseudo-counts and reserves mass for unseen answers. It then computes the voting accuracy by multinomial Monte Carlo simulation, which handles ties exactly and uses the joint distribution of the counts without approximation.

\subsection{Method}
\label{subsec:pilot-estimation}
We propose \textbf{Dir}ichlet-\textbf{I}nferred \textbf{P}rediction (\textbf{DirIP}) to address these issues.
For each question $x$ and configuration $\config$, draw $\numbersample_p$ independent pilot outputs. Let $n_0$ be the count of the correct answer and $n_j$ the count of each observed erroneous answer. The target is to predict the Majority@$\numbersample$ accuracy using the small sample budget $\numbersample_p < \numbersample$. Our estimator depends on whether the answer space is known and finite.

\subsubsection{Known Finite Answer Space}
When the alphabet of $K+1$ candidates is known in advance, \eg, multiple-choice questions, the pilot observations are summarized by the count vector $\cnt=(n_0,\ldots,n_K)$. The Dirichlet distribution is the conjugate prior of the multinomial likelihood~\cite{diaconis1979conjugate}. A symmetric Dirichlet prior with parameter $\alpha>0$ yields posterior parameters $n_j+\alpha$ and posterior mean
\begin{equation}
    \hat\pi_j=\frac{n_j+\alpha}{\numbersample_p+\alpha(K+1)},\qquad j=0,\ldots,K,
    \label{eq:known-dirichlet}
\end{equation}
where $n_j=0$ for any category not observed in the pilot. The pseudo-count $\alpha$ prevents degenerate estimates $\hat{\answerprob}_j\in\{0,1\}$ when the pilot budget is small. We use $\alpha=1/2$ by default and examine its sensitivity in Section~\ref{subsec:dirip-ablation}.

\subsubsection{Unknown Answer Alphabet}
For free-form generation tasks (\eg, arithmetic or symbolic reasoning), the candidate set is not known in advance, and a small pilot may typically miss some incorrect answers that appear under further sampling. Suppose the pilot produces $m$ distinct erroneous answers. Alongside the correct answer and these $m$ observed errors, DirIP adds a single category for all unseen erroneous answers:
\begin{equation}
    \begin{aligned}
        d&=\numbersample_p+\alpha+2\theta,\\
        \hat\pi_0&=\frac{n_0+\alpha+\theta}{d},\\
        \hat\pi_j&=\frac{n_j+\theta/(m+1)}{d},\qquad 1\le j\le m,\\
        \hat\pi_{\mathrm{unseen}}&=\frac{\theta/(m+1)}{d}.
    \end{aligned}
    \label{eq:open-dirichlet}
\end{equation}
Here $\alpha$ goes entirely to the correct answer and nudges the estimate toward it. Meanwhile, $\theta$ is added to the correct answer and an equal total $\theta$ is shared evenly across the $m+1$ erroneous categories. This reserves probability mass for errors missed by the pilot without tilting the balance between correct and erroneous pseudo-counts. We study the joint effect of $\alpha$ and $\theta$ in
Section~\ref{subsec:dirip-ablation}.

\subsubsection{Accuracy Prediction}
Given the estimate $\hat{\bpi}$, draw independent count vectors $\bz^{(t)}\sim\Mult(\numbersample,\hat{\bpi})$ for $t=1,\ldots,T$ and compute
\begin{equation}
    \hat g(x,\config,\numbersample)=\frac1T\sum_{t=1}^{T}\frac{\ind\{0\in\mathcal W(\bz^{(t)})\}}{|\mathcal W(\bz^{(t)})|},
    \label{eq:mc-predictor}
\end{equation}
with $\mathcal W$ as in \eqref{equation: M(z)}. The dataset-level accuracy prediction is
\begin{equation*}
    \hat{\functionone}(\config,\numbersample)=\frac1{|\dataset|}\sum_{x\in\dataset}\hat g(x,\config,\numbersample).
\end{equation*}
When multiple answers tie for the most votes, a naive simulator picks one tied answer at random and scores $1$ or $0$. Instead of randomly drawing a winner, \eqref{eq:mc-predictor} directly records the average score $1/|\mathcal W(\bz^{(t)})|$ whenever the correct answer is among the tied winners. Taking this exact average removes random tie-breaking noise without changing the expected accuracy, acting as a Rao--Blackwellization of naive random tie resolution~\cite{blackwell1947conditional}. Given $\hat{\bpi}$, $\hat g$ is therefore an unbiased estimate of $g_{\numbersample}(\hat{\bpi})$ with variance no larger than that of the estimator using random tie-breaking and bounded above by $1/(4T)$ (Appendix~\ref*{app:dirip-foundations}). Overall, the pilot size $\numbersample_p$ controls how accurately $\hat{\bpi}$ is estimated, while the simulation count $T$ controls the Monte Carlo error.

\subsection{Experiments}
\subsubsection{Evaluation Settings}
We evaluate DirIP on GSM8K, MATH-500, MathVision, and ScienceQA, which together cover text-only and multimodal reasoning. We use Qwen2.5-7B-Instruct for text-only tasks and Gemma-4-E2B-IT for multimodal tasks. For each model, we evaluate the five prompting strategies in Section~\ref{subsubsec:prompting-strategies} with $\text{temperature}=0.7$ and $\text{top-}p=0.9$. We set $\alpha=0.5$, $\theta=0.3$, and $T=1000$, and keep these values fixed across all benchmarks, configurations, and pilot budgets.

For each question and configuration, we draw a pilot of $\numbersample_p\in\{8,16,32,64\}$ samples and predict the voting accuracy at each target budget $\numbersample\in\{16,32,\ldots,1024\}$ with $\numbersample>\numbersample_p$, so that every prediction extrapolates from a smaller pilot to a larger budget. The reference value for each $(\numbersample_p,\numbersample)$ pair is the actual Majority@$\numbersample$ accuracy averaged over $R=5$ independent trials. We report the mean absolute error (MAE) in percentage points and the mean squared error (MSE) in squared percentage points.

\subsubsection{Baselines}
We compare DirIP with four baselines.
\begin{itemize}
    \item \textbf{Rethink}~\cite{liu2025rethinking} is the estimator of our conference version. It estimates the answer distribution from the pilot and applies a Gaussian approximation to the race between the correct answer and its strongest competitor.
    \item \textbf{Margin}~\cite{feng2026optimalsc} uses the margin between the two largest answer probabilities to describe how the voting error decays with the number of samples.
    \item \textbf{Ana}~\cite{mckechniecompute} is an analytical estimator based on Gaussian approximations to pairwise comparisons.
    \item \textbf{MC}~\cite{mckechniecompute} uses the same distribution estimate as Ana but evaluates the voting probability by Monte Carlo simulation.
\end{itemize}

\begin{figure*}[!t]
    \centering
    \subfloat[MAE gain $G_{\mathrm{MAE}}$]{\includegraphics[width=0.40\textwidth]{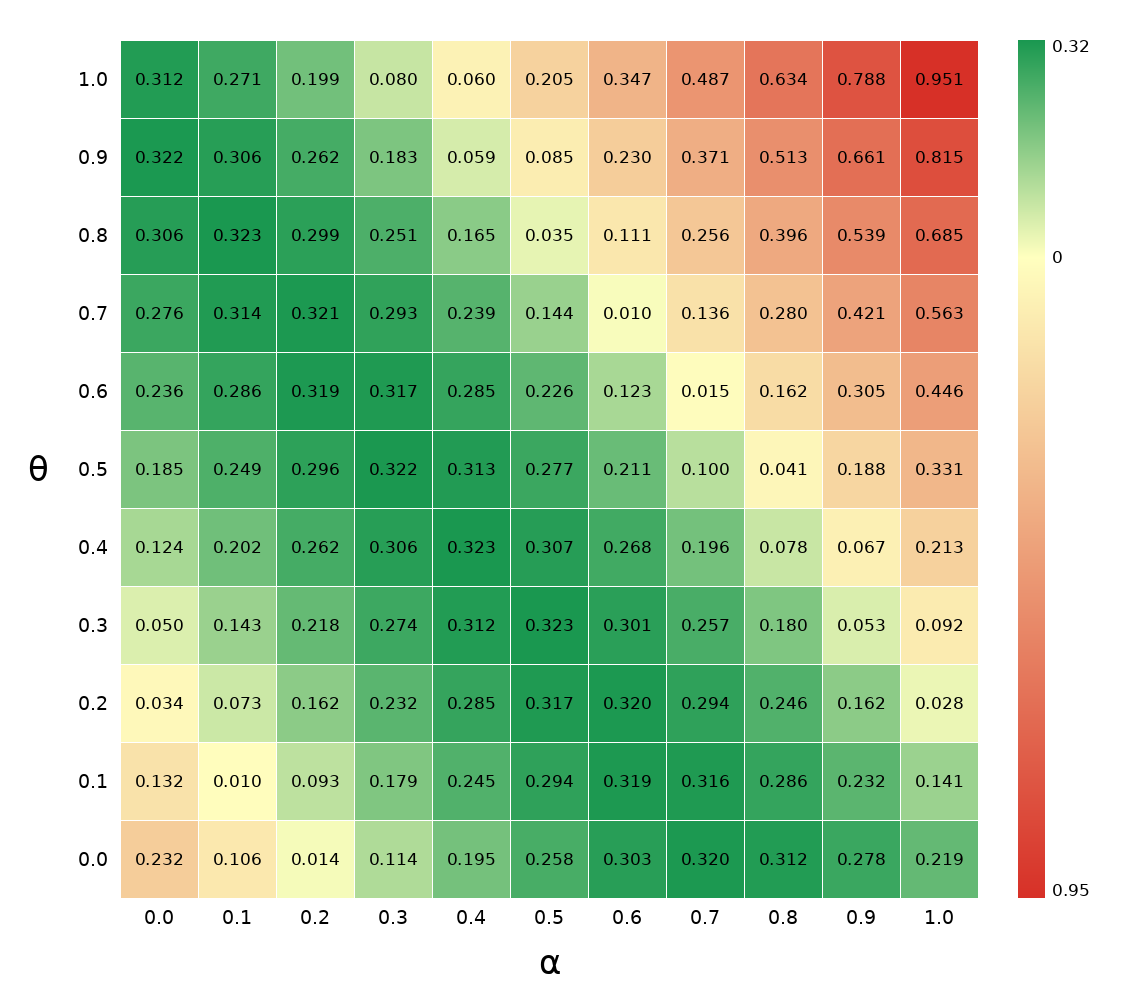}\label{fig:ablation-mae}}
    \hfil
    \subfloat[MSE gain $G_{\mathrm{MSE}}$]{\includegraphics[width=0.40\textwidth]{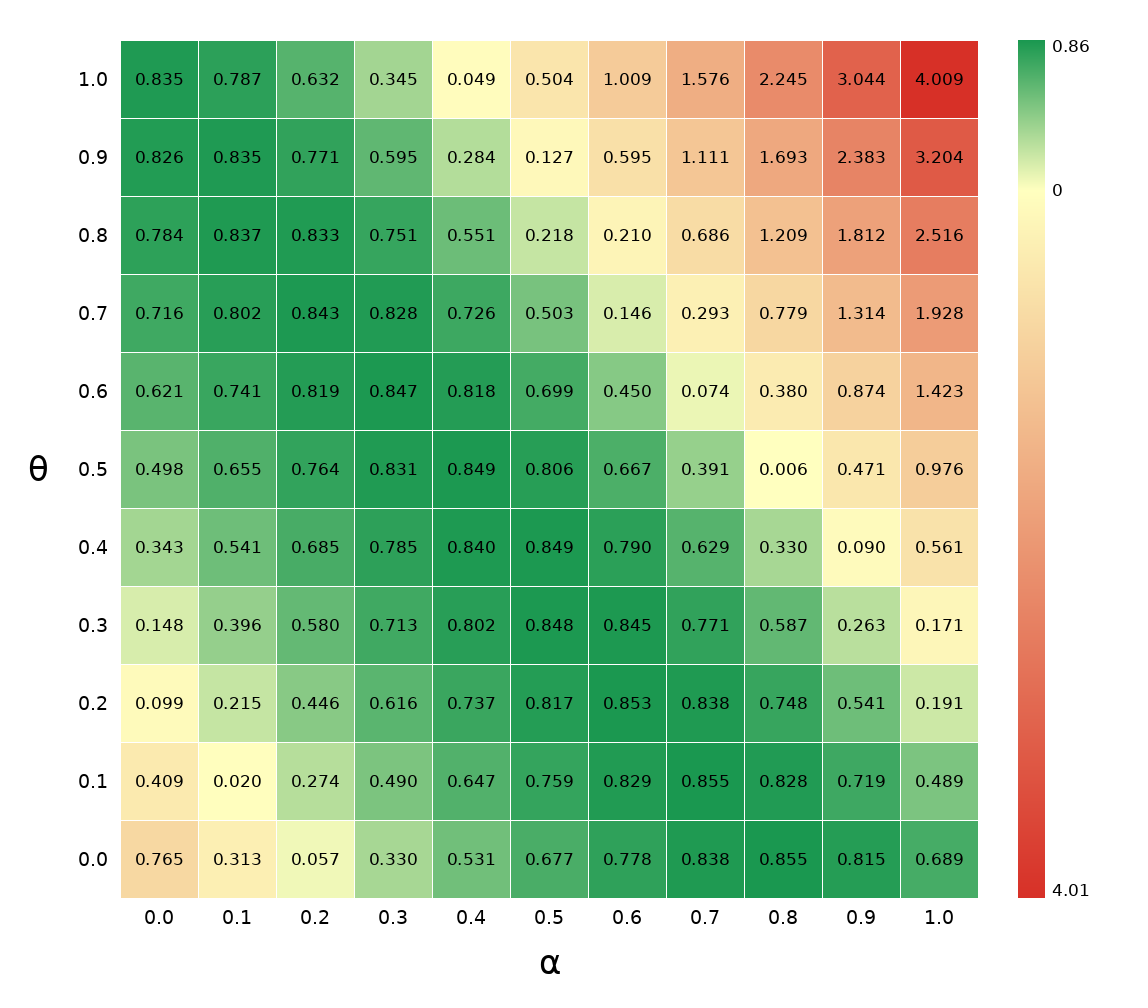}\label{fig:ablation-mse}}
    \caption{Joint sensitivity of DirIP to the smoothing parameters $\alpha$ and $\theta$. Each cell reports the gain of DirIP over the strongest baseline: (a)~$G_{\mathrm{MAE}}=0.713-\mathrm{MAE}$ in percentage points and (b)~$G_{\mathrm{MSE}}=1.147-\mathrm{MSE}$ in squared percentage points, where $0.713$ and $1.147$ are the errors of the strongest baseline. Green and red indicate positive and negative gains, respectively, while cell annotations and colorbar ticks show their absolute values.}
    \label{fig:ablation}
\end{figure*}

\subsubsection{Results}
\begin{table}[!t]
\caption{Prediction MAE (Percentage Points) for Pilot Budgets $\numbersample_p\in\{8,16,32,64\}$, Aggregated Across Four Benchmarks and All Target Budgets $\numbersample>\numbersample_p$ on the Grid $\{16,\ldots,1024\}$}
\label{tab:predict-accuracy}
\centering
\footnotesize
\setlength{\tabcolsep}{4pt}
\renewcommand{\arraystretch}{1.03}
\begin{tabular}{lccccc}
\toprule
$\numbersample_p$ & \textbf{Rethink} & \textbf{Margin} & \textbf{Ana} & \textbf{MC} & \textbf{DirIP} \\
\midrule
8  & 1.236 & 5.078 & 1.944 & 1.728 & \textbf{0.520} \\
16 & 0.655 & 4.011 & 0.989 & 0.847 & \textbf{0.384} \\
32 & 0.416 & 3.589 & 0.598 & 0.502 & \textbf{0.336} \\
64 & 0.256 & 3.235 & 0.310 & 0.276 & \textbf{0.238} \\
\midrule
\textbf{Average} & 0.713 & 4.113 & 1.080 & 0.945 & \textbf{0.390} \\
\bottomrule
\end{tabular}
\end{table}

\begin{table}[!t]
\caption{Prediction MAE (Percentage Points) per Benchmark, Combining All Pilot Budgets $\numbersample_p\in\{8,16,32,64\}$}
\label{tab:predict-accuracy-per-dataset}
\centering
\footnotesize
\setlength{\tabcolsep}{4pt}
\renewcommand{\arraystretch}{1.03}
\begin{tabular}{lccccc}
\toprule
& \textbf{Rethink} & \textbf{Margin} & \textbf{Ana} & \textbf{MC} & \textbf{DirIP} \\
\midrule
GSM8K      & 1.294 & 0.707  & 1.699 & 1.612 & \textbf{0.472} \\
MATH-500   & 0.731 & 2.765  & 1.074 & 0.978 & \textbf{0.348} \\
MathVision & 0.695 & 12.555 & 1.419 & 1.056 & \textbf{0.604} \\
ScienceQA  & 0.132 & 0.427  & \textbf{0.130} & 0.133 & 0.135 \\
\bottomrule
\end{tabular}
\end{table}

Table~\ref{tab:predict-accuracy} reports the prediction error aggregated over benchmarks and target budgets. The overall average is computed over all valid pilot–target budget pairs with $\numbersample>\numbersample_p$. DirIP has the lowest MAE at every pilot budget and reduces the average MAE from $0.713$ to $0.390$ compared with the strongest baseline. The gain is largest for the smallest pilot, where the MAE drops from $1.236$ to $0.520$ at $\numbersample_p=8$. With a small pilot, sparse counts distort the estimated voting accuracy most, and the Dirichlet smoothing corrects the empirical frequencies of the pilot instead of using them directly. As the pilot grows, all methods improve and the margins narrow, but DirIP remains the best. Table~\ref{tab:predict-accuracy-per-dataset} breaks the results down by benchmark. DirIP has the lowest MAE on GSM8K, MATH-500, and MathVision. On ScienceQA, where all methods are accurate, Ana reaches $0.130$ and DirIP reaches $0.135$. The Margin method does reasonably well on GSM8K, where the answer distribution is often dominated by a few frequent candidates, so the margin between the top two answers summarizes the vote well. This assumption breaks down on MathVision, where erroneous answers form a long tail and much of the probability is spread over rare or unseen candidates. By ignoring this tail, the Margin method becomes overconfident, and its error grows to $12.555$. DirIP avoids this problem by keeping an explicit category for unseen answers and simulating the vote directly.

\subsection{Ablation Studies}
\label{subsec:dirip-ablation}

We vary $\alpha$ and $\theta$ jointly over the grid $\{0,0.1,\ldots,1.0\}^2$ with the same benchmarks, configurations, and pilot budgets. Zero pseudo-counts are included as limiting cases of the estimators. Fig.~\ref{fig:ablation} shows the gains relative to the strongest baseline MAE of $0.713$ and MSE of $1.147$, where each gain is the baseline error minus the DirIP error.

Both heatmaps show a broad diagonal band of strong performance in which a larger $\alpha$ pairs with a smaller $\theta$. The default $(\alpha,\theta)=(0.5,0.3)$ lies inside this band. It reduces MAE by $0.323$ and MSE by $0.848$. Its MAE gain equals the largest value on the grid, and its MSE gain is close to the grid maximum of $0.855$. Several neighboring settings achieve similar gains, so the performance of DirIP does not depend on a finely tuned choice of the two coefficients.

The diagonal band appears because the two smoothing terms can partly replace each other. In the open-alphabet estimator in \eqref{eq:open-dirichlet}, the total pseudo-count mass is $\alpha+2\theta$, and the relative sizes of $\alpha$ and $2\theta$ determine the shrinkage target. The $\alpha$ term favors the correct answer, and the $\theta$ term favors equal total correct and erroneous mass spread over the represented erroneous answers. Some boundary settings also perform well. For example, $(0.7,0)$ gives MAE and MSE gains of $0.320$ and $0.838$, and $(0,0.9)$ gives $0.322$ and $0.826$. When one coefficient changes, the useful range of the other shifts accordingly. Too little or too much smoothing hurts the prediction. At $(0,0)$, the MAE and MSE exceed their baselines by $0.232$ and $0.765$. At $(1,1)$, the excess grows to $0.951$ and $4.009$. The two coefficients should thus be chosen together. These results confirm the effectiveness and hyperparameter robustness of our method, which achieves strong performance without meticulous tuning.

\section{Conclusion}
\label{sec:conclusion}
In this paper, we studied the majority voting scaling dynamics across models, prompting strategies, and sampling parameters on text-only and multimodal reasoning tasks. Our experiments reveal two counterintuitive phenomena. First, the optimal configuration can change as the sample budget grows, so a configuration favored by Pass@1 or a small-budget vote may become suboptimal at larger budgets. Second, more samples do not necessarily bring higher accuracy, and can even lower it. To explain these phenomena, we analyzed majority voting with probability theory. Whether the correct answer is the most probable answer decides the limiting accuracy and the direction of change, and the erroneous answers decide how fast the limit is reached. In our MVSD experiments, the configuration that leads at small budgets consistently has the lower ceiling, and the one with the higher Pass@1 has the smaller dataset slope, which explains why it is eventually overtaken. A fixed configuration can rise, fall, or reverse direction because its benchmark mixes questions that improve and questions that deteriorate at different speeds. Building on this analysis, we proposed DirIP, which estimates answer distributions from a small pilot and predicts large-budget voting accuracy more accurately than existing methods.

\bibliographystyle{IEEEtran}
\bibliography{custom_my}

\appendices

\section{Proofs for Limiting Accuracy and Convergence Rates}
\label{app:geometry-proofs}
Throughout, $\bZ\sim\Mult(\numbersample,\bpi)$, $\widehat\pi_{\numbersample}=\bZ/\numbersample$, and $h$ and $\mathcal W$ are as in Equation~\eqref{equation: M(z)}, so that $g_{\numbersample}(\bpi)=\E_{\bpi}[h(\bZ)]$. Let $\mathcal E_0=\{u\in\simplex:u_j\ge u_0\ \text{for some}\ j\ge1\}$ be the failure region. The uniform tie rule gives the sandwich bounds
\begin{align}
    \frac{\Prob_{\bpi}(\widehat\pi_{\numbersample}\in\mathcal C_0)}{K+1}
    &\le g_{\numbersample}(\bpi)\le\Prob_{\bpi}(\widehat\pi_{\numbersample}\in\mathcal C_0),
    \label{eq:success-sandwich}\\
    \frac12\Prob_{\bpi}(\widehat\pi_{\numbersample}\in\mathcal E_0)
    &\le1-g_{\numbersample}(\bpi)\le\Prob_{\bpi}(\widehat\pi_{\numbersample}\in\mathcal E_0),
    \label{eq:failure-sandwich}
\end{align}
because a tied correct answer is selected with probability at least $1/(K+1)$, and a correct answer tied with a rival fails with probability at least $1/2$. These constant factors do not affect logarithmic decay rates.

\subsection{Proof of Lemma~\ref{lem:increment}}
\begin{IEEEproof}
Write $n=\numbersample+1$ and let $\mathbf Y\sim\Mult(n,\bpi)$. Delete one of the $n$ observations uniformly at random. Conditional on $\mathbf Y=\mathbf y$, the deleted label is $j$ with probability $y_j/n$, and the remaining count vector has the unconditional law $\Mult(\numbersample,\bpi)$. Hence
\begin{equation}
    \begin{split}
    g_{\numbersample+1}-g_{\numbersample}&=\sum_{|\mathbf y|=n}P_n(\mathbf y)\,d(\mathbf y),\\
    d(\mathbf y)&=h(\mathbf y)-\sum_{j:\,y_j>0}\frac{y_j}{n}h(\mathbf y-e_j),
    \end{split}
    \label{eq:deletion-increment}
\end{equation}
where $P_n$ is the multinomial mass function and $e_j$ is the $j$-th coordinate vector.

Suppose first that the maximum count of $\mathbf y$ is shared by at least two labels. If the correct answer is among the $r\ge2$ maximizers, which have height $k$, three kinds of deletion are possible. Deleting a correct observation leaves correctness probability zero, deleting one of the other $r-1$ maximizers leaves $1/(r-1)$, and deleting any lower-count label leaves $1/r$. The weighted average is $k/n+(n-rk)/(nr)=1/r=h(\mathbf y)$, so $d(\mathbf y)=0$. If the correct answer is not among the maximizers, every deletion leaves at least one strictly larger count, and both terms of $d(\mathbf y)$ vanish.

Now suppose $\mathbf y$ has a unique maximizer $i$ of height $k$. Let $S=\{j\ne i:y_j=k-1\}$ and $s=|S|$. A deletion can change the winner only if it removes label $i$ and $S$ is nonempty, in which case it creates a uniform tie among $S\cup\{i\}$. Therefore
\begin{equation*}
    d(\mathbf y)=\frac{k}{n(s+1)}\bigl(s\,\ind\{i=0\}-\ind\{0\in S\}\bigr),
\end{equation*}
which also gives zero when $S$ is empty.

Group the nonzero terms by $\bz=\mathbf y-e_i$, the vector left after deleting the unique winner. Its maximum is attained on $T=S\cup\{i\}$, with $0\in T$ and $r=|T|\ge2$, and every $\bz$ with these properties generates the group $\{\bz+e_j:j\in T\}$. If the common maximum of $\bz$ is $m$, the multinomial formula gives, for every $j\in T$,
\begin{equation*}
    P_n(\bz+e_j)=\frac{n\pi_j}{m+1}P_{\numbersample}(\bz),
\end{equation*}
which remains valid when some probabilities vanish. The group's contribution to Equation~\eqref{eq:deletion-increment} is therefore
\begin{equation}
    \begin{split}
    &\frac{m+1}{nr}\Bigl[(r-1)P_n(\bz+e_0)-\sum_{j\in T\setminus\{0\}}P_n(\bz+e_j)\Bigr]\\
    &\qquad=\frac{P_{\numbersample}(\bz)}{r}\sum_{j\in T\setminus\{0\}}(\pi_0-\pi_j).
    \end{split}
    \label{eq:increment-group-contribution}
\end{equation}
Each nonzero term belongs to exactly one group, and vectors with a unique maximizer contribute an empty sum. Summing Equation~\eqref{eq:increment-group-contribution} over $\bz$ gives Equation~\eqref{eq:general-increment}.
\end{IEEEproof}

\subsection{Proof of Theorem~\ref{thm:modal-alignment}}
\begin{IEEEproof}
If $0\in\mathcal T$, then $\pi_0-\pi_j\ge0$ for every $j$, so every summand in Equation~\eqref{eq:general-increment} is nonnegative and $g_{\numbersample+1}(\bpi)\ge g_{\numbersample}(\bpi)$. If $K\ge1$ and $\pi_0\le\min_{j\ge1}\pi_j$, every gap in the same identity is nonpositive and $g_{\numbersample+1}(\bpi)\le g_{\numbersample}(\bpi)$.

For the limit, realize all budgets on one infinite sequence of \textit{i.i.d.} draws. By the strong law of large numbers, $Z_j/\numbersample\to\pi_j$ almost surely and simultaneously for the finitely many categories. If nonmodal categories exist, put $s=\max_j\pi_j$ and $b=\max_{j\notin\mathcal T}\pi_j<s$. Almost surely, all empirical frequencies are eventually within $(s-b)/3$ of their population values, and from that point on every population mode has a strictly larger count than every nonmode. The selected label therefore belongs to $\mathcal T$ with probability tending to one, and if all categories are modes, this membership holds trivially at every budget.

For a hard question, $0\notin\mathcal T$, so the probability of selecting the correct answer tends to zero. For an easy or medium question, the multinomial law and the uniform tie rule are invariant under every permutation of the $r$ modal labels, so each modal label has the same selection probability. This gives the exact identity
\begin{equation*}
    g_{\numbersample}(\bpi)=\frac1r\Prob_{\bpi}\{\text{selected label}\in\mathcal T\}\longrightarrow\frac1r.
\end{equation*}
The case $K=0$ gives $r=1$ and $g_{\numbersample}=1$ directly.
\end{IEEEproof}

\subsection{A Local Increase on a Hard Question}
For a three-answer distribution $\bpi=(p,a,b)$, the only count vector at $\numbersample=3$ that contributes to Equation~\eqref{eq:general-increment} is $(1,1,1)$, which has probability $6pab$ and tie size three. Hence
\begin{equation}
    g_4(p,a,b)-g_3(p,a,b)=\frac{6pab}{3}\bigl((p-a)+(p-b)\bigr)=2pab(3p-1).
    \label{eq:ternary-local-increase}
\end{equation}
For $(p,a,b)=(0.35,0.45,0.20)$, the rival with probability $0.45$ makes the question hard, while the sum of the tied-rival gaps is positive. Equation~\eqref{eq:three-answer-small-budgets} gives $g_3=0.34475$, and Equation~\eqref{eq:ternary-local-increase} gives $g_4=0.34790$.

\subsection{Proof of Proposition~\ref{prop:mixture-direction}}
\begin{IEEEproof}
Let $S\sim\Bin(2m+1,p)$ and add two independent Bernoulli$(p)$ observations. An incorrect majority becomes correct only when $S=m$ and both new observations are correct, and a correct majority becomes incorrect only when $S=m+1$ and both are incorrect. Hence
\begin{equation*}
    \begin{split}
    g_{2m+3}(p)-&g_{2m+1}(p)\\
    &=\Prob(S=m)p^2-\Prob(S=m+1)(1-p)^2\\
    &=\binom{2m+1}{m}(2p-1)[p(1-p)]^{m+1},
    \end{split}
\end{equation*}
which is Equation~\eqref{eq:binary-increment}. For the parity identity, add one observation to $S'\sim\Bin(2m-1,p)$. A tie then arises with probability $p\Prob(S'=m-1)+(1-p)\Prob(S'=m)$, and the expected gain $p\Prob(S'=m-1)/2$ equals the expected loss $(1-p)\Prob(S'=m)/2$, so $g_{2m}=g_{2m-1}$.

Questions with $p_i\in\{0,1/2,1\}$ and groups with $a(I)=0$ contribute no increment. For the questions in group $\ell$, put $\tau_\ell=p_i(1-p_i)=e^{-2I_\ell}/4$, so that $\tau_1<\cdots<\tau_L$. Hence, $\beta_m=F_{2m+3}-F_{2m+1}=M^{-1}\binom{2m+1}{m}\phi(m)$ with $\phi(x)=\sum_{\ell=1}^{L}a_\ell\tau_\ell^{x+1}$ for real $x$. If $L=0$, every increment vanishes and the parity identity makes $F_{\numbersample}$ constant.

Let $V(\boldsymbol a)$ be the number of sign changes of $(a_1,\ldots,a_L)$. We show by induction on $V(\boldsymbol a)$ that $\phi$ has at most $V(\boldsymbol a)$ real zeros, for any such combination with nonzero coefficients and distinct positive bases. If $V(\boldsymbol a)=0$, all terms share one sign and $\phi$ never vanishes. Otherwise choose $\ell^\star$ with $a_{\ell^\star}a_{\ell^\star+1}<0$ and $c$ with $\tau_{\ell^\star}<c<\tau_{\ell^\star+1}$. The function $\psi(x)=c^{-x-1}\phi(x)$ has the same zeros as $\phi$, and
\begin{equation*}
    \psi'(x)=\sum_{\ell=1}^{L}a_\ell\log\frac{\tau_\ell}{c}\Bigl(\frac{\tau_\ell}{c}\Bigr)^{x+1}.
\end{equation*}
The factor $\log(\tau_\ell/c)$ is negative for $\ell\le\ell^\star$ and positive for $\ell>\ell^\star$, so the coefficients of $\psi'$ have $V(\boldsymbol a)-1$ sign changes. By Rolle's theorem, $\psi$ has at most one more zero than $\psi'$, which completes the induction. This is the generalized Descartes rule of signs~\cite{karlin1968,choi2017ordinal}.

If the sequence $(\beta_m)$ changes sign between two indices, the intermediate value theorem places a zero of $\phi$ strictly between them. These intervals are disjoint, so any subsequence of $(\beta_m)$ has at most $V(\boldsymbol a)$ sign changes. For an increasing budget sequence $\numbersample_0<\numbersample_1<\cdots$, let $m_j=\lfloor(\numbersample_j-1)/2\rfloor$. The parity identity gives $F_{\numbersample_{j+1}}-F_{\numbersample_j}=\sum_{m=m_j}^{m_{j+1}-1}\beta_m$. The blocks are disjoint and ordered, and each nonzero block sum contains a summand of its own sign. Choosing one such summand from every nonzero block gives a subsequence of $(\beta_m)$ with the signs of the budget increments, which proves the bound on sign changes. Finally, $\phi(m)/\tau_L^{m+1}=a_L+\sum_{\ell<L}a_\ell(\tau_\ell/\tau_L)^{m+1}\to a_L$, so $\beta_m$ eventually has the sign of $a_L$.
\end{IEEEproof}

\subsection{A Large-Deviation Lower Bound}
The proofs of Theorem~\ref{thm:scaling-rates} use the following elementary consequence of the method of types~\cite{dembo1998,cover2006elements}.

\begin{lemma}[Large-deviation lower bound]
\label{lem:sanov}
Assume $\pi_j>0$ for every $j$. If $A\subseteq\simplex$ contains a neighborhood in the simplex of a point $v$, then
\begin{equation}
    \liminf_{\numbersample\to\infty}\frac1{\numbersample}\log\Prob_{\bpi}(\widehat\pi_{\numbersample}\in A)\ge-D(v\|\bpi).
    \label{eq:type-open-lower}
\end{equation}
\end{lemma}

\begin{IEEEproof}
For a type $u=\bz/\numbersample$ with $\sum_jz_j=\numbersample$, the likelihood ratio gives
\begin{equation*}
    \Prob_{\bpi}(\widehat\pi_{\numbersample}=u)=\Prob_{u}(\widehat\pi_{\numbersample}=u)\,e^{-\numbersample D(u\|\bpi)}.
\end{equation*}
The first factor is at most one. For a lower bound, factor the multinomial probability under parameter $u$ into $K$ successive conditional binomial probabilities. Each conditional binomial has an integer mean equal to its specified count, which is therefore a mode of that binomial and has probability at least $1/(\numbersample+1)$, while a degenerate conditional binomial contributes one. Hence
\begin{equation}
    (\numbersample+1)^{-K}e^{-\numbersample D(u\|\bpi)}\le\Prob_{\bpi}(\widehat\pi_{\numbersample}=u)\le e^{-\numbersample D(u\|\bpi)}.
    \label{eq:two-sided-type-bound}
\end{equation}
Summing the upper bound over the at most $(\numbersample+1)^K$ types would give the upper half of Sanov's theorem, which we do not need because the Chernoff bounds below have better constants. If $v\in A$ has a simplex neighborhood contained in $A$, choose types $u_{\numbersample}\to v$, and they lie in $A$ for all large $\numbersample$. Since all $\pi_j>0$, $D(\cdot\|\bpi)$ is continuous, and the lower bound in Equation~\eqref{eq:two-sided-type-bound} gives Equation~\eqref{eq:type-open-lower}~\cite{dembo1998,cover2006elements}.
\end{IEEEproof}

\subsection{Easy Case of Theorem~\ref{thm:scaling-rates}}
\begin{IEEEproof}
For a fixed rival $j\ge1$, let $\mathcal H_j=\{u\in\simplex:u_j\ge u_0\}$ and
\begin{equation*}
    \zeta_j=1-\pi_0-\pi_j+2\sqrt{\pi_0\pi_j},\qquad t_j=\tfrac12\log(\pi_0/\pi_j)>0.
\end{equation*}
The distribution $v^{(j)}$ with $v^{(j)}_0=v^{(j)}_j=\sqrt{\pi_0\pi_j}/\zeta_j$ and $v^{(j)}_\ell=\pi_\ell/\zeta_j$ for $\ell\notin\{0,j\}$ satisfies, for every $u\in\simplex$,
\begin{equation*}
    D(u\|\bpi)=D(u\|v^{(j)})-\log\zeta_j+t_j(u_j-u_0).
\end{equation*}
On $\mathcal H_j$, the last term is nonnegative, so $\inf_{u\in\mathcal H_j}D(u\|\bpi)=-\log\zeta_j$, attained at $v^{(j)}$. The same infimum holds over the open set $\{u_j>u_0\}$: perturb $v^{(j)}$ slightly toward an interior point satisfying the strict inequality and use continuity of $D(\cdot\|\bpi)$. Lemma~\ref{lem:sanov} therefore gives the lower half of the following limit, and the exponential Markov bound at the end of this proof gives the upper half:
\begin{equation*}
    \lim_{\numbersample\to\infty}-\frac1{\numbersample}\log\Prob_{\bpi}(Z_j\ge Z_0)=-\log\zeta_j.
\end{equation*}
Since $\mathcal E_0=\bigcup_{j=1}^K\mathcal H_j$ is a finite union, its rate is the smallest of these. For $0<\pi_j<\pi_0$ the quantity $\zeta_j$ is increasing in $\pi_j$, so the minimum rate is attained at $\pi_j=q$, and Equation~\eqref{eq:failure-sandwich} transfers the rate to $1-g_{\numbersample}$. This proves the easy case of Equation~\eqref{eq:rate-limit}, and the second form in Equation~\eqref{eq:easy-rate} follows from $1-\pi_0-q+2\sqrt{\pi_0q}=1-(\sqrt{\pi_0}-\sqrt q)^2$.

For the nonasymptotic bound, the exponential Markov inequality at $t_j$ gives
\begin{equation*}
    \begin{split}
    \Prob_{\bpi}(Z_j\ge Z_0)&\le\E_{\bpi}e^{t_j(Z_j-Z_0)}\\
    &=\bigl(\pi_0e^{-t_j}+\pi_je^{t_j}+1-\pi_0-\pi_j\bigr)^{\numbersample}\\
    &=\zeta_j^{\numbersample}\le e^{-\numbersample I_+(\bpi)}.
    \end{split}
\end{equation*}
A union bound over the $K$ rivals and Equation~\eqref{eq:failure-sandwich} give $1-g_{\numbersample}\le Ke^{-\numbersample I_+(\bpi)}$.
\end{IEEEproof}

\subsection{Hard Case of Theorem~\ref{thm:scaling-rates}}
The hard rate in Equation~\eqref{eq:hard-variational-rate} has a closed form. Sort the erroneous probabilities as $e_1\ge\cdots\ge e_K$ with indices $j_1,\ldots,j_K$, set $e_{K+1}=0$, and let $m$ be the first index satisfying
\begin{equation*}
    \gamma_m=\Bigl(\pi_0\prod_{\ell=1}^{m}e_\ell\Bigr)^{1/(m+1)}\ge e_{m+1}.
\end{equation*}
With $B=\{0,j_1,\ldots,j_m\}$, $\gamma=\gamma_m$, and
\begin{equation*}
    Z_B=(m+1)\gamma+\sum_{j\notin B}\pi_j,
\end{equation*}
the unique minimizer and the rate are
\begin{equation}
    u_j^\star=
    \begin{cases}
        \gamma/Z_B, & j\in B,\\
        \pi_j/Z_B, & j\notin B,
    \end{cases}
    \qquad
    I_-(\bpi)=-\log Z_B.
    \label{eq:hard-closed-form}
\end{equation}
The projection pools the correct answer with the $m$ strongest rivals at their geometric mean $\gamma$, which is at least as large as every remaining rival, and rescales the remaining answers by $1/Z_B$. Substituting $u^\star$ into the relative entropy gives $D(u^\star\|\bpi)=-\log Z_B$, because the terms in $B$ contribute $(\gamma/Z_B)\sum_{j\in B}\log(\gamma/\pi_j)=0$. The proof below shows that $u^\star$ is optimal and derives the nonasymptotic bound with the same multipliers.

\begin{IEEEproof}
We first verify the pooling construction. Because $e_1>\pi_0$, we have $\gamma_1=\sqrt{\pi_0e_1}<e_1$. Whenever $e_{m+1}>\gamma_m$, the updated geometric mean $\gamma_{m+1}=(\gamma_m^{m+1}e_{m+1})^{1/(m+2)}$ lies strictly between $\gamma_m$ and $e_{m+1}$. At the first stopping index, we therefore have $e_m>\gamma_m\ge e_{m+1}$, and the procedure terminates by $m=K$ because $e_{K+1}=0$. In particular, $u^\star$ in Equation~\eqref{eq:hard-closed-form} belongs to $\mathcal C_0$.

For $j\in B\setminus\{0\}$, set $\lambda_j=\log(\pi_j/\gamma)>0$. The geometric-mean identity $\gamma^{m+1}=\pi_0\prod_{j\in B\setminus\{0\}}\pi_j$ gives
\begin{equation*}
    \sum_{j\in B\setminus\{0\}}\lambda_j=\log(\gamma/\pi_0).
\end{equation*}
Direct substitution of $u^\star$ now yields, for every $u\in\simplex$,
\begin{equation*}
    \begin{split}
    D(u\|\bpi)={}&D(u\|u^\star)-\log Z_B\\
    &+\sum_{j\in B\setminus\{0\}}\lambda_j(u_0-u_j).
    \end{split}
\end{equation*}
At $u=u^\star$, the last sum vanishes and $D(u^\star\|\bpi)=-\log Z_B$. For every $u\in\mathcal C_0$ the constraint gaps $u_0-u_j$ are nonnegative, so
\begin{equation*}
    D(u\|\bpi)\ge D(u\|u^\star)+D(u^\star\|\bpi),
\end{equation*}
which is Csisz\'ar's Pythagorean inequality for the information projection onto $\mathcal C_0$~\cite{csiszar1975} and proves optimality. Strict convexity of $D(\cdot\|\bpi)$ makes the minimizer unique. The arithmetic--geometric mean inequality is strict on $B$ because $\pi_0<e_1$, so $(m+1)\gamma<\sum_{j\in B}\pi_j$ and $0<Z_B<1$. Hence $I_-(\bpi)=-\log Z_B>0$.

On the event $\widehat\pi_{\numbersample}\in\mathcal C_0$, every active contrast satisfies $Z_0-Z_j\ge0$, and the multipliers are nonnegative, so the exponential Markov inequality gives
\begin{equation}
    \begin{split}
    &\Prob_{\bpi}(\widehat\pi_{\numbersample}\in\mathcal C_0)
    \le\E_{\bpi}\exp\Bigl[\sum_{j\in B\setminus\{0\}}\lambda_j(Z_0-Z_j)\Bigr]\\
    &\quad=\Bigl[\pi_0e^{\sum_{j\in B\setminus\{0\}}\lambda_j}+\sum_{j\in B\setminus\{0\}}\pi_je^{-\lambda_j}+\sum_{j\notin B}\pi_j\Bigr]^{\numbersample}\\
    &\quad=Z_B^{\numbersample}.
    \end{split}
    \label{eq:multivariate-chernoff-proof}
\end{equation}
Combined with Equation~\eqref{eq:success-sandwich}, this proves $g_{\numbersample}\le e^{-\numbersample I_-(\bpi)}$.

Finally, $\mathcal C_0$ is closed in the simplex and its relative interior contains the points with $u_0>u_j$ for all $j\ge1$. Mixing $u^\star$ with any strictly positive point satisfying these inequalities approximates $u^\star$ from inside this open set, and continuity of $D(\cdot\|\bpi)$ shows that the infimum over the open set equals the minimum $I_-(\bpi)$ over $\mathcal C_0$. Lemma~\ref{lem:sanov} therefore bounds the logarithmic rate of $\Prob_{\bpi}(\widehat\pi_{\numbersample}\in\mathcal C_0)$ from below by $-I_-(\bpi)$, the Chernoff bound in Equation~\eqref{eq:multivariate-chernoff-proof} gives the matching upper bound, and Equation~\eqref{eq:success-sandwich} transfers the rate to $g_{\numbersample}(\bpi)$.
\end{IEEEproof}

\subsection{Medium Case of Theorem~\ref{thm:scaling-rates}}
\begin{IEEEproof}
Let $W_{\numbersample}$ be the answer selected after uniform tie-breaking and $w_j(\numbersample)=\Prob_{\bpi}\{W_{\numbersample}=j\}$. Permutation symmetry among the $r$ population modes gives $w_j(\numbersample)=g_{\numbersample}(\bpi)$ for every $j\in\mathcal T$, and since exactly one answer is selected,
\begin{equation}
    \frac1r-g_{\numbersample}(\bpi)=\frac1r\Prob_{\bpi}\{W_{\numbersample}\notin\mathcal T\}=\frac1r\sum_{j\notin\mathcal T}w_j(\numbersample).
    \label{eq:medium-deficit-identity}
\end{equation}
If no positive-probability nonmodal answer exists, the right-hand side vanishes for every $\numbersample\ge1$, which proves the constant case.

Otherwise, choose $j^\star\notin\mathcal T$ with $\pi_{j^\star}=b>0$ and regard $j^\star$ as the distinguished answer in the hard case. From its point of view, the strongest rivals are the $r$ modes with probability $s$, and the pooling construction stops after absorbing all of them, since the geometric mean $\gamma=(bs^r)^{1/(r+1)}$ satisfies $b<\gamma<s$ and every other category has probability at most $b$. The normalizer is $1-rs-b+(r+1)\gamma$, and the hard case gives
\begin{equation}
    \lim_{\numbersample\to\infty}-\frac1{\numbersample}\log w_{j^\star}(\numbersample)=I_0(\bpi).
    \label{eq:medium-largest-nonmodal-rate}
\end{equation}
The strict arithmetic--geometric mean inequality gives $rs+b>(r+1)\gamma$, so the normalizer lies strictly between zero and one and $I_0(\bpi)>0$.

For any nonmodal answer $j$ with probability $c>0$, selection of $j$ requires $Z_j\ge Z_i$ for every $i\in\mathcal T$ and hence $rZ_j-\sum_{i\in\mathcal T}Z_i\ge0$. The exponential Markov inequality with $t=(r+1)^{-1}\log(s/c)>0$ gives
\begin{equation}
    \begin{split}
    w_j(\numbersample)&\le\E_{\bpi}\exp\Bigl[t\Bigl(rZ_j-\sum_{i\in\mathcal T}Z_i\Bigr)\Bigr]\\
    &=\Bigl[1-rs-c+(r+1)(cs^r)^{1/(r+1)}\Bigr]^{\numbersample}.
    \end{split}
    \label{eq:medium-nonmodal-chernoff}
\end{equation}
The bracket has derivative $-1+(s/c)^{r/(r+1)}>0$ in $c$ for $0<c<s$, so for $c\le b$ it is at most $e^{-I_0(\bpi)}$. Summing Equation~\eqref{eq:medium-nonmodal-chernoff} over the at most $K+1-r$ nonmodal answers in Equation~\eqref{eq:medium-deficit-identity} proves the medium case of Equation~\eqref{eq:rate-upper-bound}. The same identity bounds the deficit from below by $w_{j^\star}(\numbersample)/r$, which together with Equation~\eqref{eq:medium-largest-nonmodal-rate} proves the medium case of Equation~\eqref{eq:rate-limit}.
\end{IEEEproof}

\subsection{Proof of Proposition~\ref{prop:dataset-slope}}
\begin{IEEEproof}
(i)~At $\numbersample=1$ every exponential equals one, so $\tilde\functionone_1=\functionone_\infty-|\dataset|^{-1}\sum_x(L_x-p_x)=|\dataset|^{-1}\sum_x p_x=\functionone_1$. A term with $I_x>0$ tends to zero, and a term with $I_x=0$ has $L_x=p_x$ because $g_{\numbersample}$ is then constant, so $\tilde\functionone_{\numbersample}\to\functionone_\infty$. The distance of the term of $x$ to its limit is $|L_x-p_x|e^{-(\numbersample-1)I_x}$, whose exponential rate is $I_x$.

(ii)~Differentiating the rate-based curve gives Equation~\eqref{eq:local-slope}, since $(L_x-p_x)I_x=|L_x-p_x|\rho_x$. Let $I_\star$ be the smallest positive rate among the questions with $L_x\neq p_x$ and $A_\star=\sum_{x:I_x=I_\star}(L_x-p_x)$. Then $|\dataset|\,e^{(\numbersample-1)I_\star}\sigma_{\numbersample}=I_\star A_\star+\sum_{x:I_x>I_\star}(L_x-p_x)I_xe^{-(\numbersample-1)(I_x-I_\star)}$, and the sum tends to zero, so $\sigma_{\numbersample}$ has the sign of $A_\star$ for large $\numbersample$.

(iii)~By Equation~\eqref{eq:dataset-slope}, $\tilde\functionone_{\numbersample}^{(s)}=\functionone_1^{(s)}+(\numbersample-1)\bar\sigma_{\numbersample}^{(s)}$ for $s\in\{1,2\}$. Subtracting gives $(\tilde\functionone_{\numbersample}^{(1)}-\tilde\functionone_{\numbersample}^{(2)})-(\functionone_1^{(1)}-\functionone_1^{(2)})=-(\numbersample-1)(\bar\sigma_{\numbersample}^{(2)}-\bar\sigma_{\numbersample}^{(1)})$. Since $\numbersample>1$, the gap narrows if and only if $\bar\sigma_{\numbersample}^{(2)}>\bar\sigma_{\numbersample}^{(1)}$. Moreover, if $\tilde\functionone_{\numbersample}^{(2)}\ge\tilde\functionone_{\numbersample}^{(1)}$, then $\tilde\functionone_{\numbersample}^{(1)}-\tilde\functionone_{\numbersample}^{(2)}\le0<\functionone_1^{(1)}-\functionone_1^{(2)}$, so $\bar\sigma_{\numbersample}^{(2)}>\bar\sigma_{\numbersample}^{(1)}$ necessarily holds. Finally, if $\functionone_\infty^{(1)}<\functionone_\infty^{(2)}$, part~(i) and Theorem~\ref{thm:modal-alignment} (Equation~\eqref{eq:configuration_limit}) give both $\tilde\functionone_{\numbersample}^{(2)}-\tilde\functionone_{\numbersample}^{(1)}\to\functionone_\infty^{(2)}-\functionone_\infty^{(1)}>0$ and $\functionone_{\numbersample}^{(2)}-\functionone_{\numbersample}^{(1)}\to\functionone_\infty^{(2)}-\functionone_\infty^{(1)}>0$, hence both $\tilde\functionone_{\numbersample}^{(2)}>\tilde\functionone_{\numbersample}^{(1)}$ and $\functionone_{\numbersample}^{(2)}>\functionone_{\numbersample}^{(1)}$ hold for all sufficiently large $\numbersample$.
\end{IEEEproof}

\section{Proofs for Error Dispersion}
\label{app:shape-proofs}

\subsection{Derivation of Equation~\eqref{eq:three-answer-small-budgets}}
Write $\bpi=(p,a,b)$ with $a+b=1-p$. At $\numbersample=3$, the correct answer wins outright whenever it occurs at least twice. If it occurs once, it can win only at the count vector $(1,1,1)$, which has probability $6pab$ and tie payoff $1/3$. Thus
\begin{equation*}
    g_3(p,a,b)=p^3+3p^2(1-p)+\tfrac13(6pab)=3p^2-2p^3+2pab.
\end{equation*}
At $\numbersample=5$, every count $Z_0\ge3$ gives a strict correct majority. When $Z_0=2$ the correct answer wins with probability $1/2$ at $(2,2,1)$ and $(2,1,2)$, which have probabilities $30p^2a^2b$ and $30p^2ab^2$, and when $Z_0\le1$ some erroneous count is strictly larger. Consequently
\begin{equation*}
    \begin{split}
    g_5(p,a,b)&=p^5+5p^4(1-p)+10p^3(1-p)^2+15p^2ab(a+b)\\
    &=10p^3-15p^4+6p^5+15p^2ab(a+b).
    \end{split}
\end{equation*}
For fixed $p$, both formulas are non-decreasing in $ab$, and $ab\le(a+b)^2/4=(1-p)^2/4$ with equality at $a=b$. These formulas recover the three-answer calculation of the conference version~\cite{liu2025rethinking} and are explicit instances of Theorem~\ref{thm:schur_concavity}.

\subsection{Proof of Theorem~\ref{thm:schur_concavity}}
\begin{IEEEproof}
The cases $p=0$ and $p=1$ are immediate, so assume $0<p<1$. Conditional on $Z_0=k$, the remaining $n=\numbersample-k$ observations are multinomial with erroneous-category probabilities $\bq/(1-p)$, and the conditional payoff is zero when $k=0$. Fix $k\ge1$ and two erroneous categories $i,j$. Condition further on all other erroneous counts and on the combined count $s=Z_i+Z_j$. These conditioning variables have the same joint distribution whenever $q_i+q_j$ is held fixed, and for $q_i+q_j>0$ the allocation within the pair is
\begin{equation*}
    B:=Z_i\mid s\sim\Bin(s,u),\qquad u=\frac{q_i}{q_i+q_j},\qquad Z_j=s-B.
\end{equation*}
If some outside count exceeds $k$, the payoff is identically zero. Otherwise let $b_0$ be the number of outside erroneous categories tied at $k$ and write $\iota_k(\cdot)=\ind\{\cdot=k\}$. As a function of $B=b$, the payoff is
\begin{equation*}
    v(b)=\frac{\ind\{\max(b,s-b)\le k\}}{1+b_0+\iota_k(b)+\iota_k(s-b)}.
\end{equation*}
This function is symmetric, $v(b)=v(s-b)$, and non-decreasing as $b$ moves from $0$ to $\lfloor s/2\rfloor$: moving toward the center first removes any count exceeding $k$ and then removes a tie at $k$. If $s=2k$, only the central allocation can have nonzero payoff, namely $1/(b_0+3)$, and if $s>2k$, every payoff is zero. Both cases retain the stated symmetry and monotonicity.

Every such function is a nonnegative combination of central-interval indicators plus a constant:
\begin{equation*}
    v(b)=v(0)+\sum_{\ell=1}^{\lfloor s/2\rfloor}\bigl(v(\ell)-v(\ell-1)\bigr)\ind\{\ell\le b\le s-\ell\}.
\end{equation*}
For $B\sim\Bin(s,u)$, put $H_\ell(u)=\Prob(\ell\le B\le s-\ell)$, which is symmetric about $u=1/2$. For $0<u<1$, differentiating a binomial mass gives
\begin{equation*}
    \frac{d}{du}\Prob(B=b)=s\bigl[\Prob(B'=b-1)-\Prob(B'=b)\bigr],
\end{equation*}
where $B'\sim\Bin(s-1,u)$ and probabilities outside its support are zero. For $1\le\ell\le\lfloor s/2\rfloor$, summing over $b=\ell,\ldots,s-\ell$ telescopes to
\begin{equation*}
    H_\ell'(u)=s\bigl[\Prob(B'=\ell-1)-\Prob(B'=s-\ell)\bigr].
\end{equation*}
The two binomial coefficients coincide, and the ratio of the second probability to the first is $[u/(1-u)]^{s-2\ell+1}$, which is at least one when $u\ge1/2$. Hence $H_\ell$ is nonincreasing on $[1/2,1]$, the boundary cases following by continuity, and $\E[v(B)]$ increases as $u$ moves toward $1/2$.

Balancing any two erroneous probabilities while preserving their sum therefore cannot decrease the conditional voting accuracy, and the same holds after averaging over the outside counts, $s$, and $Z_0$. If both selected probabilities are zero, there is nothing to balance. The accuracy is also invariant under permutations of the erroneous labels. By the Hardy--Littlewood--P\'olya theorem, every majorization comparison is realized by finitely many $T$-transforms $T_\lambda=\lambda I+(1-\lambda)P_{ij}$ with $0\le\lambda\le1$, where $P_{ij}$ interchanges two coordinates~\cite{marshall2011majorization}. Each step preserves the sum of the two coordinates and contracts their absolute difference by the factor $|2\lambda-1|$, which moves $u$ toward $1/2$. The conditional comparison and permutation symmetry thus establish Schur-concavity along the whole sequence. Finally, every nonnegative vector of length $K$ with sum $1-p$ majorizes $\bq^{\mathrm u}$ and is majorized by $\bq^{\mathrm c}$, which gives Equation~\eqref{eq:uniform_error_optimality}.
\end{IEEEproof}

\subsection{Proof of Corollary~\ref{cor:extreme-rates}}
\begin{IEEEproof}
(i)~The strongest rival of $\bq^{\mathrm u}$ is $(1-p)/K<p$, and every $\bq$ with sum $1-p$ has $q\ge(1-p)/K$. The easy rate in Equation~\eqref{eq:easy-rate} decreases in $q$ on $(0,p)$, so $I_+(p,\bq)\le I_+(p,\bq^{\mathrm u})$.

(ii)~For $p<1/2$, the only wrong answer of $\bq^{\mathrm c}$ has probability $1-p>p$. For any hard $\bq$, Equation~\eqref{eq:uniform_error_optimality} gives $0<g_{\numbersample}(p,\bq^{\mathrm c})\le g_{\numbersample}(p,\bq)$ at every budget. Taking $-\numbersample^{-1}\log$ and the limit of Equation~\eqref{eq:rate-limit} gives $I_-(p,\bq^{\mathrm c})\ge I_-(p,\bq)$. After the zero entries are removed, $\bq^{\mathrm c}$ is binary, and Equation~\eqref{eq:hard-closed-form} with $m=1$ gives $\gamma=\sqrt{p(1-p)}$, $Z_B=2\gamma$, and $I_-=-\frac12\log[4p(1-p)]$.

(iii)~For an easy $\bq$, $I_+=-\log[1-(\sqrt p-\sqrt q)^2]\to0$ as $q\uparrow p$. For a hard $\bq$, let $S$ contain the correct answer and every wrong answer with probability at least $p$, let $\bar m$ be the average of $\pi_j$ over $S$, and let $v$ equal $\bar m$ on $S$ and $\bpi$ elsewhere. Then $v_0=\bar m$ is at least every other coordinate, so $v\in\mathcal C_0$. Since $\log x\le x-1$ and $\sum_{j\in S}(\bar m-\pi_j)=0$,
\begin{equation*}
\begin{split}
    I_-\le D(v\|\bpi)\le\sum_{j\in S}\frac{\bar m(\bar m-\pi_j)}{\pi_j}&=\sum_{j\in S}\frac{(\bar m-\pi_j)^2}{\pi_j}\\
    &\le\frac{(K+1)(q-p)^2}{p},
\end{split}
\end{equation*}
because every $\pi_j$ with $j\in S$ lies in $[p,q]$. Finally, Theorem~\ref{thm:scaling-rates} gives a positive rate in every nonconstant case, and its last statement gives $g_{\numbersample}=1/r$ when every answer is a mode.
\end{IEEEproof}

\section{Variance of the Tie-Aware Estimator}
\label{app:dirip-foundations}
All expectations and variances in the tie-aware evaluation are conditional on the pilot. Let $Y$ indicate correctness after a winner is selected uniformly among tied answers, so that $h(\bZ)=\E[Y\mid\bZ]$. The tower property gives $\E[h(\bZ)]=\E[Y]=g_{\numbersample}(\hat{\bpi})$, and the law of total variance gives $\Var(h(\bZ))=\Var(Y)-\E[\Var(Y\mid\bZ)]\le\Var(Y)$. Averaging $T$ independent replicates divides the variance by $T$, and since $0\le h\le1$, the resulting variance is at most $1/(4T)$.

\section{Prompt Templates}
\label{app:prompts}
This appendix lists the prompts of the five strategies in Section~\ref{subsubsec:prompting-strategies}. The templates below are those used for GSM8K. In each template, \texttt{\{question\}} is replaced by the problem statement, and in the second stage of SBP \texttt{\{principles\}} is replaced by the principles generated in the first stage. Every template contains an instruction on the format of the final answer, which allows the answer to be extracted automatically.

\subsection{Templates for GSM8K}
\subsubsection{Direct Prompting (DiP)}\mbox{}
\promptbox{\{question\} Your final answer should be a single numerical number, in the form \textbackslash{}boxed\{answer\}, at the end of your response.}
\subsubsection{Chain-of-Thought (CoT)}\mbox{}
\promptbox{Please answer the given question. Your final answer should be a single numerical number, in the form \textbackslash{}boxed\{answer\}, at the end of your response.\newline
\mbox{}\newline
Question: \{question\} Let\textquotesingle{}s think step by step.\newline
Answer:}
\subsubsection{Least-to-Most (L2M)}
On GSM8K and GSM-Hard, L2M uses one demonstration of the decomposition.
\promptbox{Please answer the given question. Your final answer should be a single numerical number, in the form \textbackslash{}boxed\{answer\}, at the end of your response.\newline
\mbox{}\newline
Question: Elsa has 5 apples. Anna has 2 more apples than Elsa. How many apples do they have together?\newline
Answer: Let\textquotesingle{}s break down this problem: 1. How many apples does Anna have? 2. How many apples do they have together?\newline
1. Anna has 2 more apples than Elsa. So Anna has 2 + 5 = 7 apples.\newline
2. Elsa and Anna have 5 + 7 = 12 apples together.\newline
The answer is: \textbackslash{}boxed\{12\}.\newline
\mbox{}\newline
Question: \{question\}\newline
Answer:\newline
\mbox{}}
\subsubsection{Step-Back Prompting (SBP)}
SBP makes two calls. The first extracts the principles, and the second solves the problem with them.
\promptbox{You are an expert at mathematics. Your task is to extract the mathematics concepts and principles involved in solving the problem.\newline
Question:\newline
\{question\}\newline
\mbox{}\newline
Principles involved:\newline
\mbox{}}
\promptbox{You are an expert at mathematics. You are given a mathematics problem and a set of principles involved in solving the problem. Solve the problem step by step by following the principles. Your final answer should be a single numerical number, in the form \textbackslash{}boxed\{answer\}, at the end of your response.\newline
Question:\newline
\{question\}\newline
\mbox{}\newline
Principles:\newline
\{principles\}\newline
\mbox{}\newline
Answer:\newline
\mbox{}}
\subsubsection{Analogous Prompting (AnP)}
AnP asks the model to recall one relevant example before solving the problem.
\promptbox{Your task is to tackle mathematical problems. When presented with a math problem, recall relevant problems as examples. Afterward, proceed to solve the initial problem.\newline
\mbox{}\newline
\# Initial Problem:\newline
\{question\}\newline
\mbox{}\newline
\# Instructions:\newline
\#\# Relevant Problems:\newline
Recall an example of the math problem that is relevant to the initial problem. Your problem should be distinct from the initial problem (e.g., involving different numbers and names). For the example problem:\newline
- After \textquotedbl{}Q: \textquotedbl{}, describe the problem.\newline
- After \textquotedbl{}A: \textquotedbl{}, explain the solution and enclose the ultimate answer in \textbackslash{}boxed\{\}.\newline
\mbox{}\newline
\#\# Solve the Initial Problem:\newline
Q: Copy and paste the initial problem here.\newline
A: Explain the solution and enclose the ultimate answer in \textbackslash{}boxed\{\} here.\newline
\mbox{}}
\subsection{Adaptations to Other Benchmarks}
The other benchmarks use the same five strategies with the following changes.

\textit{GSM-Hard.} The numbers in GSM-Hard are often large or unusual, so every template adds the sentence below before the answer-format instruction, and the L2M demonstration uses large numbers in the same worked example.
\promptbox{The given information may not conform to common sense and the result may be a nonsense decimal or negative number, it\textquotesingle{}s okay, output it instead of considering it is unreasonable.}
\textit{MATH-500 and AIME.} The answer-format instruction becomes the sentence below, and L2M replaces the demonstration with the zero-shot decomposition instruction that follows it.
\promptbox{Your final result should be in the form \textbackslash{}boxed\{answer\}, at the end of your response.}
\promptbox{In order to solve the question more conveniently and efficiently, break down the question into progressive sub-questions. Answer the sub-questions and get the final result according to sub-questions and their answers.}
\textit{GPQA and MMLU.} The question is followed by the four options labeled (A) to (D), and the answer-format instruction becomes the sentence below. L2M uses the zero-shot decomposition instruction above, and SBP and AnP name the subject of the question in place of mathematics.
\promptbox{Please choose the correct choice. Your last sentence should be \textquotedbl{}The correct answer is (insert answer here, which is only the letter of the choice)\textquotedbl{}.}
\textit{Multimodal benchmarks.} The image is passed to the model together with the question text, and the answer-format instruction asks for a boxed result on free-form questions and for the letter of an option on multiple-choice questions. CoT appends the step-by-step instruction of Kojima et al.~\cite{kojima2022zeroshot}, and L2M appends the zero-shot decomposition instruction. On MathVista, SBP uses the two-stage templates above, and AnP uses the one-example template with the solutions explained according to the hint that accompanies each MathVista question. On MathVerse, MathVision, and ScienceQA, SBP is carried out in a single call with the system prompt below, in which ScienceQA names the subject in place of mathematics.
\promptbox{You are an expert at mathematics. Given a problem, you should first extract the mathematics concepts and principles involved in solving the problem, and then solve the problem step by step by following the principles.}


\begin{IEEEbiography}[{\includegraphics[width=1in,height=1.25in,clip,keepaspectratio]{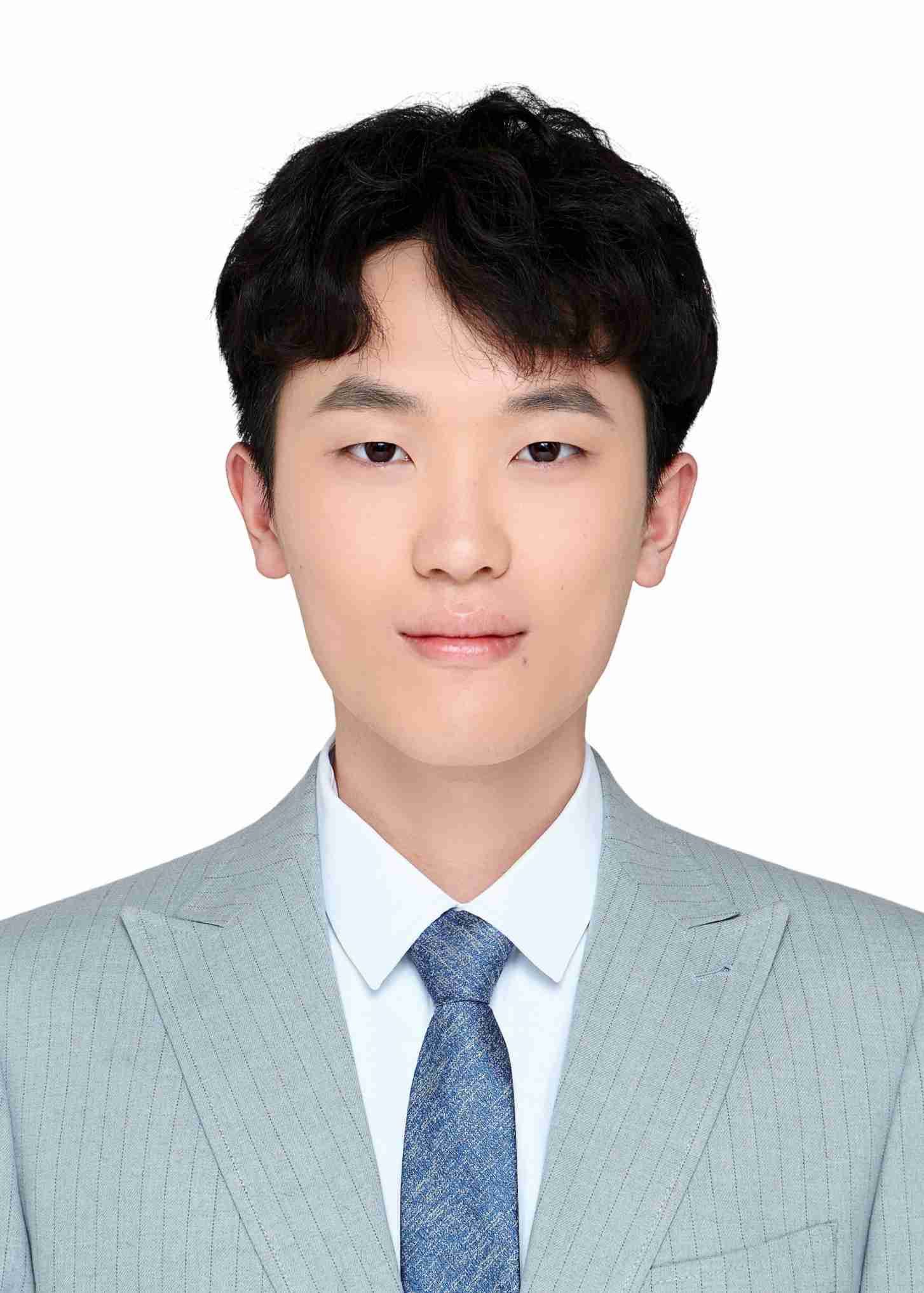}}]{Yexiang Liu}
 received the B.E. degree in electronic information engineering from Beijing Institute of Technology, Beijing, China, in 2023. He is currently working toward the PhD degree with the Institute of Automation, Chinese Academy of Sciences, Beijing. His research interests include multimodal large language models, reasoning, and post-training. He received the ACL Outstanding Paper Award as the first author in 2025.
\end{IEEEbiography}

\begin{IEEEbiography}[{\includegraphics[width=1in,height=1.25in,clip,keepaspectratio]{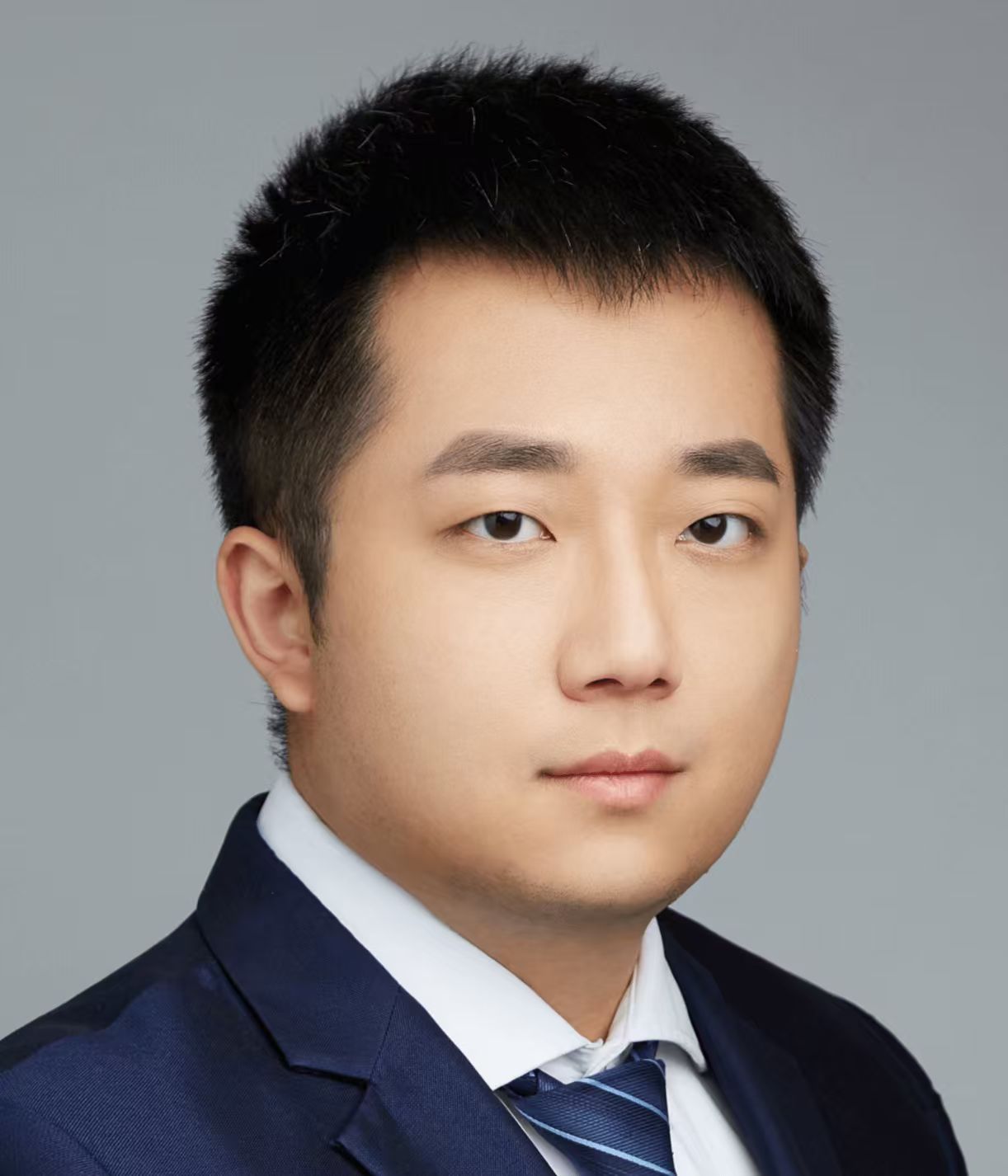}}]{Jie Cao}
(Member, IEEE) received the B.E. degree in automation from North China Electric Power University, Beijing, China, in 2016 and the Ph.D. degree with the Center for Research on Intelligent Perception and Computing, National Laboratory of Pattern Recognition, Institute of Automation, Chinese Academy of Sciences. His research interests focus on generative models, image forgery detection, and LLM reasoning. He served as an associate editor of IEEE Transactions on Information Forensics and Security.
\end{IEEEbiography}

\begin{IEEEbiography}[{\includegraphics[width=1in,height=1.25in,clip,keepaspectratio]{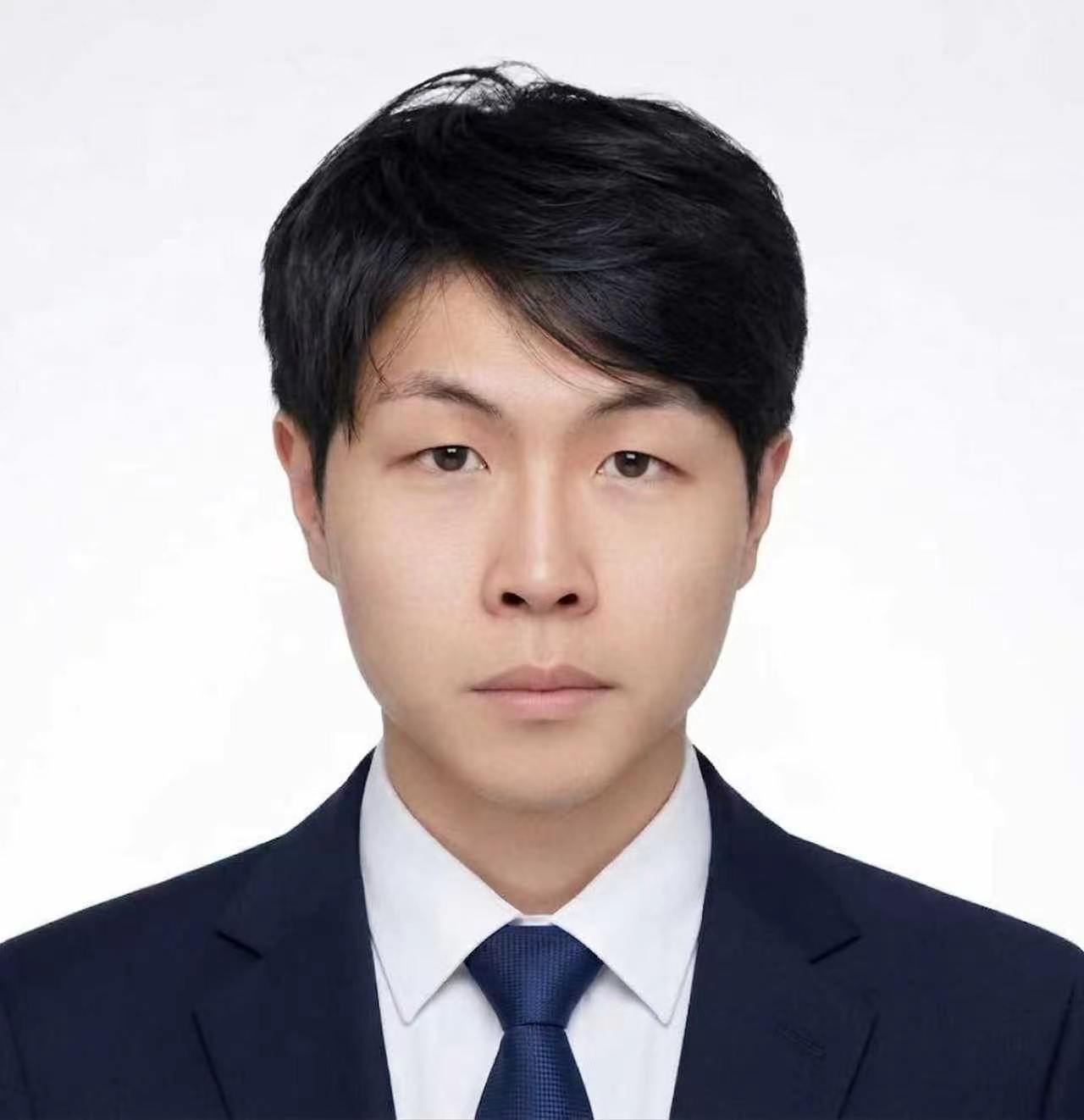}}]{Zekun Li}
received the B.S. and M.S. degrees from Shandong University and the University of Chinese Academy of Sciences in 2018 and 2021, respectively, and the Ph.D. degree in computer science from the University of California, Santa Barbara, in 2025. He is currently a Full Professor with the Institute of Artificial Intelligence, Minzu University of China, Beijing, China. Previously, he was a Research Scientist with Google DeepMind, where he worked on Gemini post-training and agentic reinforcement learning. His research interests include trustworthy large language models, agents, and content safety. He received the J.P. Morgan AI PhD Fellowship in 2024 and the ACL Outstanding Paper Award in 2025.
\end{IEEEbiography}

\begin{IEEEbiography}[{\includegraphics[width=1in,height=1.25in,clip,keepaspectratio]{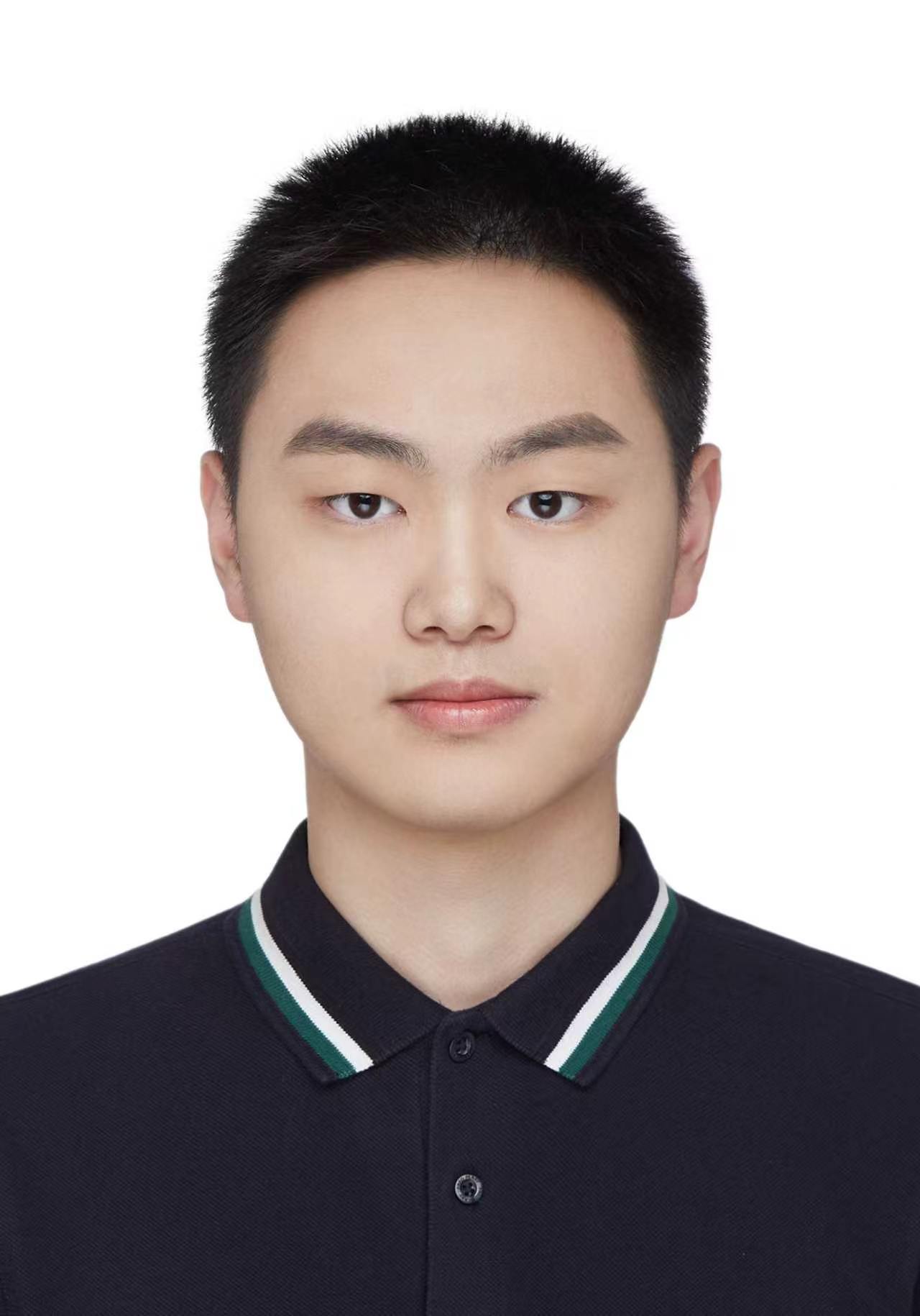}}]{Zhi Fang}
received the B.E. degree from Beihang University, Beijing, China, in 2023. He is currently working toward the PhD degree in the Institute of Automation, Chinese Academy of Sciences. His research interests focus on multimodal generation, particularly for 3D content generation.
\end{IEEEbiography}

\begin{IEEEbiography}[{\includegraphics[width=1in,height=1.25in,clip,keepaspectratio]{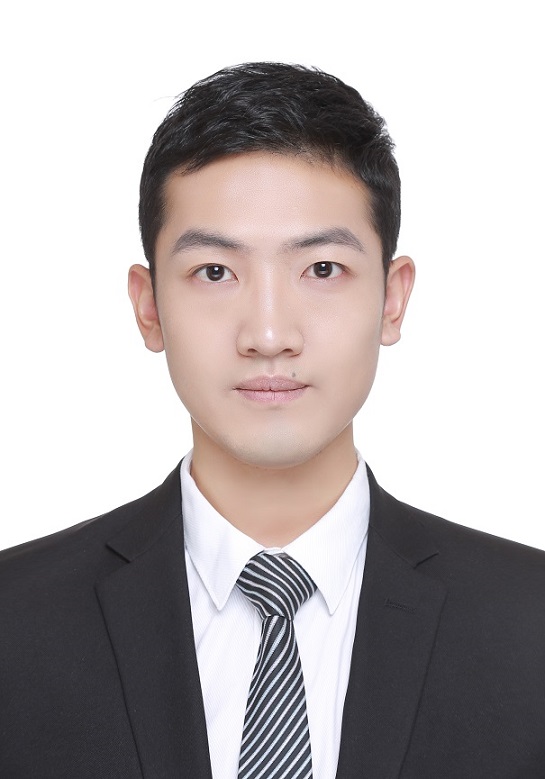}}]{Huaibo Huang}
 (Member, IEEE) received the BE degree in Measurement and Control Technology and Instruments from Xi’an Jiaotong University in 2012, the ME degree in optical engineering from Beihang University in 2016, and the PhD degree in Pattern Recognition and Intelligent Systems from CASIA in 2019. He is currently an associate professor in NLPR and MAIS at CASIA, China. His current research interests include computer vision and pattern recognition. He serves as the editor board member of IEEE T-IFS and IEEE T-BIOM.
\end{IEEEbiography}

\begin{IEEEbiography}[{\includegraphics[width=1in,height=1.25in,clip,keepaspectratio]{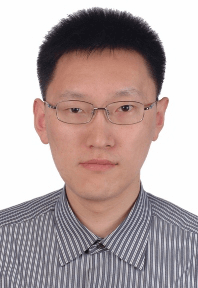}}]{Ran He}
(Fellow, IEEE and IAPR) received the B.E. degree in computer science from the Dalian University of Technology, the M.S. degree in computer science from the Dalian University of Technology, and the Ph.D. degree in pattern recognition and intelligent systems from CASIA, in 2001, 2004, and 2009, respectively. Since September 2010, he has joined NLPR, where he is currently a full professor. His research interests focus on information theoretic learning, pattern recognition, and computer vision. He served as an associate editor of \textit{IEEE Transactions on Image Processing} and \textit{IEEE Transactions on Biometrics, Behavior, and Identity Science} and as an area chair of CVPR/ECCV/NeurIPS.
\end{IEEEbiography}

\vfill

\end{document}